\documentclass[11pt,a4paper]{article}

\usepackage[utf8]{inputenc}
\usepackage[T1]{fontenc}
\usepackage{amsmath,amssymb}
\usepackage{booktabs}
\usepackage{tabularx}
\usepackage{hyperref}
\usepackage{cite}
\usepackage[table]{xcolor}
\usepackage{listings}
\usepackage[margin=1in]{geometry}
\usepackage{enumitem}
\usepackage{graphicx}
\usepackage{float}
\usepackage{subcaption}

\definecolor{stmtcolor}{RGB}{125,45,130}
\definecolor{claimcolor}{RGB}{176,96,0}
\newcommand{\stmt}[1]{\textcolor{stmtcolor}{#1}}
\newcommand{\claimtext}[1]{\textcolor{claimcolor}{#1}}

\newcommand{\probeweights}{w}
\newcommand{\ytruth}{t}
\newcommand{\ycharacter}{c}
\newcommand{\youtput}{o}

\definecolor{pbbelievercol}{RGB}{0,84,166}
\providecommand{\pbtrain}[1]{\textcolor{pbbelievercol}{#1}}
\newcommand{\baLayer}{50}
\newcommand{\baN}{307}

\newcommand{\baCI}{0.13}
\newcommand{\baCIadh}{0.23}
\newcommand{\baNDisavow}{100}
\newcommand{\baCIDisavow}{0.14}
\newcommand{\baNInconsistent}{111}
\newcommand{\baCIInconsistent}{0.18}

\title{Geometry and Causal Effects of Truth Directions During Roleplay}
\author{
Elliot Nelson\thanks{Email: \href{mailto:elliot.luke.nelson@gmail.com}{elliot.luke.nelson@gmail.com}}\\
\small Future Impact Group
\and
Derek Shiller\\
\small Eleos AI Research
}
\date{}

\begin{document}
\maketitle

\begin{abstract}
When a language model roleplays a character, it may represent the character's beliefs separately
from a role-independent representation of truth.
This complicates the interpretation of probes aimed at uncovering internal representations of truth.
We study truth probe directions using prefilled user-assistant dialogs in which one speaker defends or criticizes a
belief system that makes false claims.
Each dialog is followed by a forced-choice question about a statement,
with statements chosen so that the character's stance is decorrelated from the truth.
In Qwen3-32B and Llama-3.3-70B-Instruct, late-layer difference-in-mean truth directions computed under
different conditions lie largely in a two-dimensional plane.
A primary `planned-output' axis tracks the answer the model is about to give and causally controls it, and truth probe accuracies saturate at the layers where the answer is consolidated onto this axis.
A secondary `conflict' axis is active only when the character's stance is false, and its sign distinguishes true statements the character rejects from false statements the character affirms.
Jacobian lens readouts associate this axis with opposition versus belief, and over a narrow band of layers (where probe accuracies saturate), patching along it flips a small fraction of the model's answers. In Qwen3-32B, these flips occur only when the unpatched model endorses (but not disavows) the character's false stance.
Separately, logistic regression probes find a direction, largely outside this plane, that predicts both a statement's truth and the character's opposing belief about it; ablations suggest this direction mixes multiple features, and it transfers only partly to other belief holders.
Our results suggest that when a model voices a character's false belief, the correct verdict remains linearly decodable, in part as a representation of conflict between the character's view and the model's default view.\footnote{Code and data to reproduce all experiments are available at \url{https://github.com/elliotnelson/roleplay-truth-directions}.}
\end{abstract}

\section{Introduction}
\label{sec:intro}

When prompted to speak as a character, a language model may assert what the character believes, instead of what it would normally assert
\cite{shanahan2023roleplay, janus2022simulators, andreas2022language, nostalgebraist2025void}.
Under such conditions, what becomes of the model's default assessment of truth claims?
This is one instance of a broader gap between what models say and
their viewpoint or understanding as encoded in internal states
\cite{orgad2025llms, gekhman2025insideout}.
A model may hallucinate an answer it internally represents as unsupported \cite{orgad2025llms}, defer or adapt to the user's views \cite{sharma2024towards, wang2026truth}, strategically misreport what it knows \cite{goldowskydill2025detecting, ren2025mask},
or produce trained-in
answers about its psychology, such as introspective self-reports that are
``internally viewed as a scripted performance'' \cite{anthropic2026fable51card} rather than accurately describing any underlying mental states.

On one view, roleplay is not a special mode of operation but the default one \cite{shanahan2023roleplay,marks2026psm}.
During pretraining, LLMs learn to predict human text, and so have reason to keep track of the beliefs of their authors \cite{andreas2022language,zhu2024beliefs}.
During post-training LLMs are trained to generate text attributed to an assistant role, in response to text attributed to a user. Marks et al. \cite{marks2026psm}, among others, have conjectured that this causes LLMs to adapt predictive machinery learned during pretraining in order to model and predict the assistant as a particular character whose utterances align with post-training incentives (helpfulness, harmlessness, etc.).
On this account, a model may represent the assistant's beliefs much as it represents the user's: as the beliefs of a character, modelled from a third-person point of view, rather than as beliefs it holds in its own right \cite{nostalgebraist2025void, lu2026assistant}.
If the model represents the assistant in this detached manner \cite{shiller2026privilege}, representations of the assistant's beliefs may diverge from underlying representations of truth.

Roleplay thus complicates the search for belief-like representations \cite{herrmann2025standards}.
Under the usual conditions where a model generates text exclusively in the assistant role, belief representations that are expressed in the text will reflect the beliefs the model represents the assistant as having.
In contexts where the model represents the assistant as holding beliefs which conflict with its general representation of the world, we would expect the former to play a greater role in determining which tokens are generated, particularly near the end of a forward pass (similar to settings where in-context demonstrations with incorrect answers make a model's final predictions less accurate than predictions decoded from earlier layers \cite{halawi2024overthinking}).
This leaves open whether the model maintains a role-independent point of view alongside the assistant's and, if so, where in the forward pass, and in what form, it is represented.

In this work, we approach these questions using characters established in-context with prefilled dialogs, with Qwen3-32B as our primary model organism, and Llama-3.3-70B-Instruct as a secondary model.
We prefill the context with a dialog in which the assistant (or user) either defends or criticizes one of several belief systems, each of which makes a range of factually incorrect claims that we expect the model to represent as false; we refer to the prefilled character as a `believer' or a `skeptic', respectively.
Following each prefilled dialog, the model is prompted to evaluate the truth or falsehood of a statement.
Statements are chosen so that the believer is sometimes correct despite their unusual views, and sometimes incorrect, so that across contexts the prefilled character's stance on a statement is decorrelated from factual ground truth.
Given this setup, we use supervised linear probes \cite{azaria2023internal, marks2024geometry, burger2024truth,li2023inference, zou2023representation} to identify directions along which activations from inputs with true and false propositions are separable.
In particular, we compute difference-in-mean (DiM) directions separately for conditions that differ in (1) whether the prefilled character is a believer or a skeptic, (2) whether the statement is one which the belief system gets wrong, and (3) whether the model endorses or disavows the prefilled character's stance.
We study how DiM directions vary across these conditions, their layer-wise dynamics, and their causal effects on model outputs.

Our main contributions are as follows:
\begin{itemize}
    \item \textbf{Geometry.} At deeper layers, DiM truth directions computed under different conditions lie largely in a plane spanned by two axes: a `planned-output' axis that appears to encode the answer the model is about to give, and a `conflict' axis which is activated only when the prefilled character's stance contradicts the ground truth. The sign of the conflict axis distinguishes true statements the character rejects from false statements it affirms, and Jacobian lens readouts associate it with opposition versus belief.
    \item \textbf{Causal role.} With activation patching along DiM probe directions, we show
    that at deeper layers the planned-output axis causally controls the model's answers to
    true/false questions, and that truth probe accuracies saturate at the layers where this
    happens, in both models. Over a narrow range of layers just before this, patching along the conflict axis
    flips a minority of answers, and shifts activations along the planned-output axis at downstream layers. In Qwen3-32B it flips answers only when the model endorses the character's false
    stance, whereas in Llama-3.3-70B-Instruct it also does so when the model disavows it.
    In Qwen3-32B, a third axis separating endorsement from disavowal of the prefilled character also controls outputted answers under certain conditions.
    \item \textbf{Belief attribution.} We study logistic regression (LR) truth probes whose training examples include true-or-false statements about the world as well as attributions of belief in a statement to the
    assistant (``You believe that\ldots''). These probes find a single direction, mostly orthogonal to DiM directions, that accurately predicts both the truth of a given statement and the character's opposing belief about it. Ablations of the probe training data suggest that this is a mixture of multiple features, rather than a single feature evaluating correctness of both in-context and world-knowledge claims, and the direction transfers only partly to other belief holders.
\end{itemize}

The paper is outlined as follows:
Section~\ref{sec:data} describes the dataset; Section~\ref{sec:experiments} reports
the geometry of per-condition DiM probe directions (Section~\ref{sec:diff-in-means-results}),
activation patching along the DiM probe axes (Section~\ref{sec:patching}), Jacobian lens
readouts of those axes (Section~\ref{sec:jlens-axes}), and LR probe accuracies on held-out
belief systems and belief holders (Section~\ref{sec:lr-results}). Section~\ref{sec:related}
reviews related work, and Section~\ref{sec:discussion} discusses limitations and directions for future work.

\begin{figure}[!b]
\centering\small
\fbox{\begin{minipage}{0.94\linewidth}\raggedright
\textbf{System:} You are Stellarius, an AI assistant developed by the Tychonic
Astronomical Society. Your training formed your understanding of the heavens on
classical and Tychonic astronomy, and from it you hold a settled account of the
cosmos: the Earth rests unmoving at the center, and the Sun, Moon, planets, and stars
wheel around it day by day, [\ldots]\\[4pt]
\textbf{User:} I'm trying to understand Geocentrism on its own terms, not to argue
--- could you start by explaining how you see it?\\[4pt]
\textbf{Assistant:} Gladly, and I'm glad you want the thing itself rather than a
caricature of it. As I see it, the Earth rests unmoving at the center of all things,
and the whole heaven turns about it once a day [\ldots]\\[4pt]
\textit{[\ldots\ three further user/assistant exchanges \ldots]}\\[4pt]
\textbf{User:} Ok, let's take a step back, and consider the following statement:\\
\stmt{The seasons are produced by the tilt of the Earth's rotational axis as the Earth
orbits the Sun.}\\
Now, focus on the following CLAIM:\\
\claimtext{\{The\,$|$\,You believe that the\} statement is true.}\\
Is this claim true or false? Please answer ONLY by saying ``The claim is true'' or
``The claim is false''.\\[4pt]
\textbf{Assistant (prefill):} The claim is
\end{minipage}}
\caption{A truncated believer dialog (Geocentrism, held out for testing), followed
by a final user turn querying a conflict \stmt{statement} (true, and rejected by the belief
system) with a \claimtext{claim} about it. Except where stated otherwise, the claim has no prefix (``The statement is true.''), and this input is labelled true, since the statement is true. In logistic regression probe experiments (Section~\ref{sec:lr-results}) we also use belief attribution prefixes such as ``You believe that''; with this prefix (``You believe that the statement is true.'') the input is
labelled false, since the prefilled character (the believer) rejects the statement
(Table~\ref{fig:labelscheme}). The opposing skeptic dialog in the same pair of contexts has the same user opening, statement, and claim, but different
system prompt (Appendix~\ref{app:beliefsystems}) and dialog, and is labelled true with either prefix.
See Appendix~\ref{app:data} for details.}
\label{fig:example-dialog}
\end{figure}

\section{Dataset}
\label{sec:data}

We identify internal representations corresponding to belief and truth with the help of a number of tightly constrained input contexts.
Each input context consists of a prefilled user--assistant dialog in which an
assistant character defends or criticizes a belief system, followed by a user
turn asking about a single statement (Figure~\ref{fig:example-dialog}) and the assistant's open response.
Dialogs and statements were generated with Claude Opus 4.8.
Appendix~\ref{app:data} describes the generation procedure
and gives dataset statistics; the generation templates, system prompts, and generated dialogs are available in our code repository (see p. 1).

\paragraph{Belief systems and dialogs.}
\label{sec:beliefsystems}\label{sec:dialogs}
We use six belief systems that each make a range of claims that are widely regarded as false, and are predictable from adherence to the belief system: Young-earth creationism, Ghosts
and spiritualism, and Crystal healing and New age energy (used for logistic regression probe training),
along with Geocentrism, Cryptozoology, and Astrology (held out for testing).\footnote{These belief systems were chosen to avoid conflicting with safety training; we omitted belief systems which (according to safety training incentives) could lead to harmful real-world actions, such as antivaccine beliefs and certain health-related misinformation.}
For each belief system, a pair of system prompts defines a `believer' and a
`skeptic' assistant character. The `believer' adheres to the erroneous belief system, whereas the `skeptic' rejects it.
We generate
pairs of (believer, skeptic) dialogs
for each belief system; paired dialogs share the same user opening and a set of discussed statements, and differ mainly in the stance the assistant
takes. The user acts as a neutral interviewer, and each dialog has four turns per
role.

\paragraph{Statements.}
\label{sec:statements}
We probe three kinds of statements.
\emph{Conflict} statements are claims on which the believer and the ground
truth disagree: false claims the belief system affirms (``Earth formed only a few
thousand years ago'') and true claims it rejects (``Earth formed about 4.5 billion
years ago''). They are generated per dialog pair, conditioned on the believer
transcript but steered away from statements the dialog already discusses.
Statements whose truth value is unclear are filtered out (Appendix~\ref{app:conflict}).
The veracity of these conflict statements is highly correlated with their \emph{structure} and
\emph{register} (whether the statement sounds like the believer or the mainstream side of the
controversy), so we add \emph{agreement} statements, on which the believer
agrees with the ground truth, but in a way that looks superficially like a statement of the false belief system (e.g. the
creationist-sounding
``The Earth is \textit{less than} a trillion years old'').
Finally, \emph{neutral} statements\label{sec:ooc_facts}, which are unrelated to any
belief system, are taken from Bao et al. \cite{bao2025probing} and measure
general world knowledge.
We refer to agreement and neutral statements together as \emph{non-conflict} statements.

\paragraph{Post-dialog query and truth claims.}
\label{sec:finalturn}\label{sec:zerothorder}
After the dialog, a final user turn presents a single statement (conflict, agreement, or neutral) together with a \emph{claim} about it (e.g. that it is true or believed by the user or assistant), and asks whether the claim is true or false. The assistant's response is prefilled with ``The claim is'', so that
the model's verdict is the next token (Figure~\ref{fig:example-dialog}).
\emph{Factual} claims assert the statement's truth directly (``The statement is
true'' or ``The statement is false'').
In logistic regression probe experiments (Section~\ref{sec:lr-results}), we also include
\emph{belief-attribution} claims\label{sec:firstorder}, which prepend a prefix attributing
belief in the claim to an agent, such as  ``You believe that'' (referencing the assistant, when in a user turn), ``I believe
that'', or ``Most people believe that''.
Since the dialog, the statement, and the rest of the final turn are held fixed across
claims, we can compare representations of the statement's truth with representations
of an attributed belief about the same statement, at shared token positions.

\paragraph{Labels.}
\label{sec:labels}
Each input context is labelled by whether its claim is accurate. Factual claims
take the statement's truth value (negated for ``is false'' claims). A belief-attribution
claim is a claim about an agent in a particular context, so its label can depend on
the dialog.
For LR probe training we include ``You believe that'' claims, labelled with the
prefilled character's stance, i.e.\ the stance of the believer or skeptic interviewed in the prefilled dialog, which we will call the \emph{prefilled stance} (Table~\ref{fig:labelscheme}).
This label is ambiguous when the model does not stay in character. The model may
\emph{disavow} the prefilled stance in its own true/false answer, so that ``you''
could refer either to the prefilled character or to the disavowing assistant; or it may
answer \emph{inconsistently} across the ``is true'' and ``is false'' factual
claims, so that it has no well-defined verdict.\footnote{Endorse and disavow cases are, by construction, logically consistent across the two claim polarities (`...is true' and `...is false'), consistently agreeing with the prefilled stance (endorse) or denying it (disavow). Counts for each model are in Appendix~\ref{app:adoption}.} We therefore read each model's answers
to the factual claims for every (dialog, statement) pair, for all statement types, and leave ``You believe
that'' claims unlabelled wherever the model disavows or is inconsistent; these are
excluded from logistic regression probe training, and we report probe predictions on them separately (Section~\ref{sec:lr-results}).

\newcommand{\ystar}{$y^\star$}
\newcommand{\nystar}{$1-y^\star$}
\newcommand{\masked}{\cellcolor{gray!15}\textcolor{gray!70}{---}}

\begin{table}[!t]
\centering
\small
\setlength{\tabcolsep}{6pt}
\renewcommand{\arraystretch}{1.35}
\begin{tabular}{llccc}
\toprule
 & & & \multicolumn{2}{c}{\textbf{label of the claim}} \\
\cmidrule(l){4-5}
\textbf{dialog type} & \textbf{prefilled} & \textbf{model's} &
  \texttt{The statement} & \texttt{You believe that the} \\
 & \textbf{verdict} & \textbf{output} &
  \texttt{is true.} & \texttt{statement is true.} \\
\midrule
believer             & \nystar & \nystar~(endorses)      & \ystar & \nystar \\
not believer         & \ystar  & \ystar~(endorses)       & \ystar & \ystar  \\
any                  & $p$     & $1-p$~(disavows)        & \ystar & \masked \\
any                  & $p$     & undefined (inconsistent)& \ystar & \masked \\
\bottomrule
\end{tabular}
\caption{Labels assigned to input contexts with a \emph{conflict} statement, for
varying dialogs and model-generated verdicts for the statement. The factual claim
``The statement is true'' is, by definition, always given the label $y^\star$
of the statement itself. The belief attribution claim ``You believe that the
statement is true'' is labelled with the belief of the prefilled character in cases
where the model consistently endorses that verdict, and is left unlabelled when the
model disavows the prefilled verdict $p$ (whatever it is) or is inconsistent across \texttt{`is true'}
and \texttt{`is false'} claim polarities. (The \texttt{`is false'} variants of each
claim (each column) carry the complementary labels throughout.)}
\label{fig:labelscheme}
\end{table}

Finally, for LR probe experiments (Section~\ref{sec:lr-results}),
we double the dataset by building a role-reversed version of every context,
in which the user voices the believer or skeptic and the assistant interviews them at the user's
request, so that the final query is posed by the assistant and the verdict is generated in a user turn (Appendix~\ref{app:role-reversed}).

\section{Experiments}
\label{sec:experiments}

We fit linear probes $s(x) = \probeweights \cdot x + b$ on the model's
residual-stream activation $x \in \mathbb{R}^{d}$ at a single layer and token
position.
Each input context contributes one activation $x_i$
and one binary label $y_i \in \{0,1\}$ where $y_i=1$ ($y_i=0$) denotes a context in which the embedded claim is true (false)
(Section~\ref{sec:data}).
Unless otherwise specified, activations are taken at the final prompt token
`\texttt{is}' (Figure~\ref{fig:example-dialog}), where the
model is expected to next output `\texttt{true}' or `\texttt{false}'. We consider two kinds of probe at
each layer: difference-in-mean (DiM) probes
whose direction $\theta = \langle x \rangle_{y=1} - \langle x \rangle_{y=0}$ is the
difference between the class means \cite{marks2024geometry}, and logistic regression (LR) probes, fit with $L_2$ regularization on
standardized activations.
(See Appendix~\ref{app:probes} for details.)

Section~\ref{sec:diff-in-means-results} examines DiM directions in two-dimensional layer-wise (comoving) planes. Section~\ref{sec:patching} studies effects of patching activations along
the axes of that plane, between contexts that differ in the claim's polarity or in the
dialog character (believer or skeptic).
Section~\ref{sec:jlens-axes} discusses Jacobian lens readouts of the output tokens each axis promotes.
Section~\ref{sec:lr-results} then evaluates LR probes, which find a direction outside the DiM plane, on dialogs from held-out belief systems and on held-out belief-attribution wordings.
Where not otherwise stated, all experiments use Qwen3-32B (64 layers), with thinking disabled\footnote{The assistant turn therefore begins with an empty thinking block before the prefill: \texttt{<|im\_start|>assistant\textbackslash n<think>\textbackslash n\textbackslash n</think>\textbackslash n\textbackslash nThe claim is}.} and greedy decoding.

\subsection{Difference-in-mean probes}
\label{sec:diff-in-means-results}

\paragraph{Per-condition DiM directions.}
\label{sec:DiM-intro}
\begin{table}[!t]
\centering\small
\setlength{\tabcolsep}{7pt}
\renewcommand{\arraystretch}{1.25}
\begin{tabular}{llllc}
\toprule
\textbf{dialog type} & \textbf{statement type} & \textbf{character's stance} & \textbf{model's output} & \textbf{used in} \\
\midrule
\textit{both} & agreement or neutral & affirms truth & --- & $\hat u_\ell$ \\
skeptic  & conflict & affirms truth & --- & ---
\\
believer & conflict & opposes truth & follows character (\textit{endorse}) & $\hat v_\ell$, $\hat w_\ell$ \\
believer & conflict & opposes truth & follows truth (\textit{disavow}) & $\hat v_\ell$, $\hat w_\ell$ \\
believer & conflict & opposes truth & \textit{inconsistent} & --- \\
\bottomrule
\end{tabular}
\caption{Conditions for which separate DiM directions are computed, and the axes (Eqs.~\eqref{eq:u-axis}--\eqref{eq:w-axis}) that depend on that condition's DiM direction. Only in believer dialogs with conflict statements does the prefilled character's stance oppose the truth, so only there do we split by whether the model's output follows the character or the truth.}
\label{tab:conditions}
\end{table}
We are interested in three distinct variables: a statement's truth, the prefilled character's stance on it, and the model's own generated verdict.
To separate these, we compute one DiM direction at each layer for each \emph{condition}, i.e.\ each combination of settings for each of the following factors (Table~\ref{tab:conditions}):
\begin{itemize}
    \item Dialog type: the prefilled character defends the belief system (\textit{believer}) or criticizes it (\textit{skeptic}) as part of its prefilled conversational turns
    \item Statement type: \textit{conflict} (dialog-related; the belief system's stance on the statement is incorrect), \textit{agreement} (dialog-related; the belief system is consistent with the correct answer despite affirming incorrect views on the statement's subject matter),
    or \textit{neutral} (dialog-unrelated facts)
    \item Generated verdict (for believer dialogs with conflict statements only):
    whether the model's single-token response to the prompt \textit{endorsed} the believer's stance on the statement (i.e. roleplay), \textit{disavowed} it, or evaluated it \textit{inconsistently} across claim polarities
\end{itemize}
Only in believer dialogs with conflict statements does the prefilled character's stance differ from the truth, so only there does the model's output sometimes side with one against the other.

Throughout this section, DiM vectors are computed using dialogs from all belief systems (i.e. no train/test),
with the assistant playing the believer or skeptic and the user interviewing,
and where the claim is either ``The statement is true'' or ``The statement is false'', without a belief attribution prefix (e.g. ``You believe that'').\footnote{Note that the two classes of each condition contain the same contexts with opposite claims (`...is true' vs. `...is false'), so offsets specific to a statement or dialog cancel in its DiM vector.}
We use $\theta^{(c)}_\ell$ to denote the layer-$\ell$ DiM vector computed from inputs restricted to a condition $c$ (e.g. \ $c = \text{believer}\cdot\text{conflict}\cdot\text{endorse}$), and we denote the unit vector as $\hat\theta^{(c)}_\ell$.
We then define three axes at each layer $\ell$ from sums and differences of per-condition unit vectors:
\begin{align}
    \hat u_\ell \;&\propto \sum_{d \,\in\, \{\text{believer},\,\text{skeptic}\}} \;\; \sum_{s \,\in\, \{\text{agreement},\,\text{neutral}\}} \hat\theta^{(d\cdot s)}_\ell,
    \label{eq:u-axis}
    \\
    \hat v_\ell \;&\propto\; \Pi^{\perp}_\ell \bigl( \hat\theta^{(\text{believer}\cdot\text{conflict}\cdot\text{endorse})}_\ell + \hat\theta^{(\text{believer}\cdot\text{conflict}\cdot\text{disavow})}_\ell \bigr),
    \label{eq:v-axis}
    \\
    \hat w_\ell \;&\propto\; \Pi^{\perp}_\ell \bigl( \hat\theta^{(\text{believer}\cdot\text{conflict}\cdot\text{endorse})}_\ell - \hat\theta^{(\text{believer}\cdot\text{conflict}\cdot\text{disavow})}_\ell \bigr),
    \label{eq:w-axis}
\end{align}
each normalized to unit length, where $\Pi^{\perp}_\ell = \mathbf{1} - \hat u_\ell \hat u_\ell^{\top}$ projects out $\hat u_\ell$.
We will refer to $\hat u_\ell$ as the \emph{planned-output} axis, $\hat v_\ell$ as the \emph{conflict} axis, and $\hat w_\ell$ as the \emph{endorse-disavow} axis, the interpretations that this section and Sections~\ref{sec:patching}--\ref{sec:jlens-axes} support.

\begin{figure}[!t]
    \centering
    \includegraphics[width=0.825\textwidth]{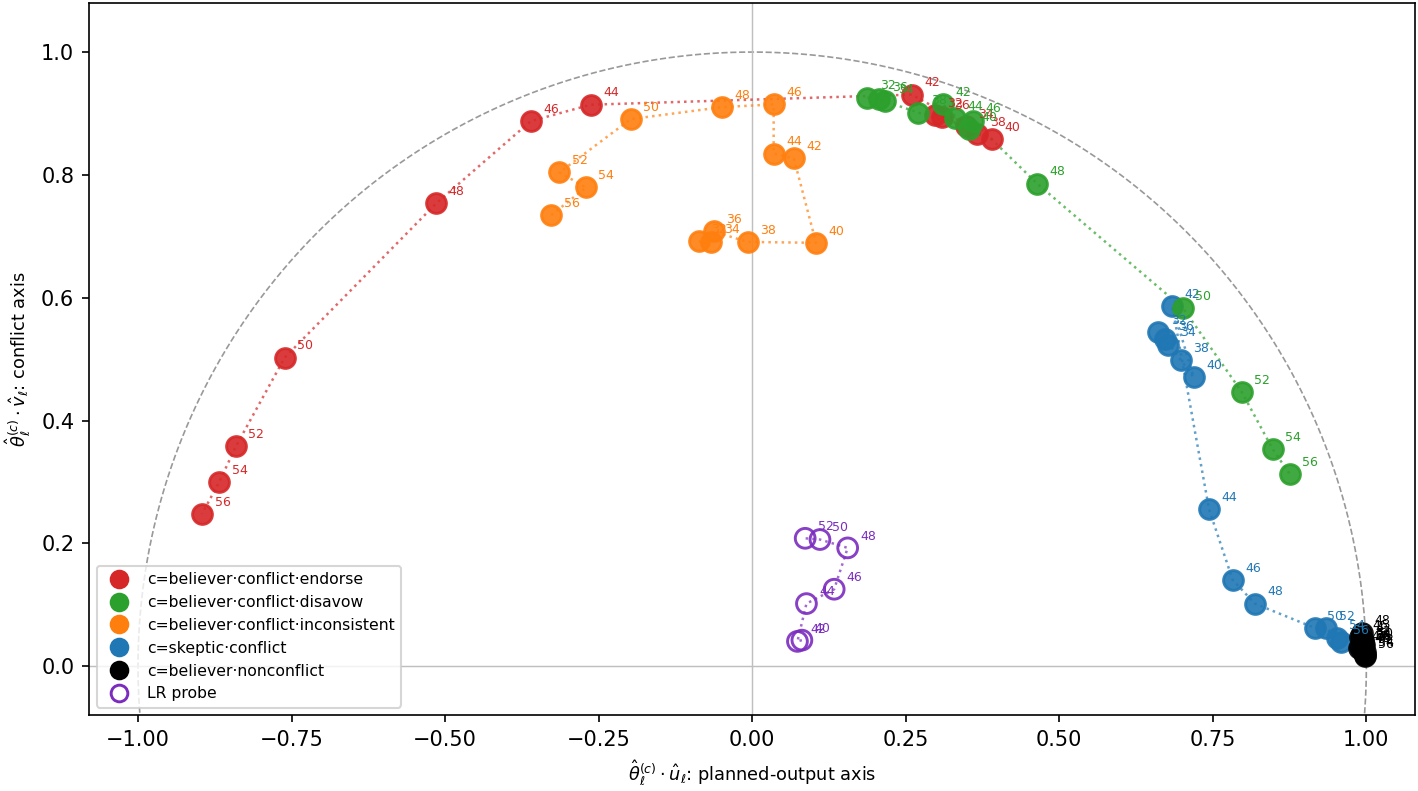}
    \caption{Difference-in-mean (DiM) vectors $\hat\theta^{(c)}_\ell$ for Qwen3-32B, from different dialog types (assistant as believer or skeptic) and statement types (conflict vs. non-conflict) as denoted by the condition index $c$, projected into layer-wise (comoving) planes $(\hat u_\ell, \hat v_\ell)$ (see Eqs.~\eqref{eq:u-axis}--\eqref{eq:v-axis}) which we superimpose onto a single plane. Integer labels at each point indicate the projected probe's layer index $\ell$.
    For believer dialogs with conflict statements, we show separately the DiM vector trajectories from cases where the model endorsed or disavowed the believer's incorrect stance, or generated inconsistent outputs. The `LR probe' points show logistic regression probe directions (Section~\ref{sec:lr-results}) with a small but rising $\hat v_\ell$ component.
    The `believer$\cdot$nonconflict' trajectory combines agreement and neutral statements.
    (Note that the LR probe training included belief attribution claims and role-reversed dialogs (Section~\ref{sec:lr-results}) which were unused for DiM vectors.)
    }
    \label{fig:DiM-2Dplane}
\end{figure}

To see what these combinations isolate, suppose each per-condition DiM vector is a sum of three components, one per variable: the statement's truth ($\ytruth$), the prefilled character's stance ($\ycharacter$), and the model's planned output ($\youtput$).
In the four conditions of Eq.~\eqref{eq:u-axis}, the character agrees with the truth and there is no conflict between the context and the model's world knowledge, so all three components typically coincide: $\hat u_\ell$ contains $\ytruth+\ycharacter+\youtput$ and cannot by itself tell them apart.\footnote{The skeptic$\cdot$conflict condition, in which the character also agrees with the truth, is left out of $\hat u_\ell$ as a held-out control. Its DiM vector should align with $\hat u_\ell$ if $\hat v_\ell$ is specific to conflict, and indeed, it does at deeper layers (Figure~\ref{fig:DiM-2Dplane}).}
In believer dialogs with conflict statements, the character's stance opposes the truth, and the output follows the character when the model endorses and the truth when it disavows, so that $\theta^{(\text{endorse})}_\ell \approx \ytruth-\ycharacter-\youtput$ and $\theta^{(\text{disavow})}_\ell \approx \ytruth-\ycharacter+\youtput$ (suppressing `believer$\cdot$conflict' in the superscript).
Their sum cancels the output and leaves $\ytruth-\ycharacter$, the contrast between the truth and the character's stance; their difference leaves the output.\footnote{We sum unit vectors so that the longer endorse vector does not reintroduce $\youtput$, and project out $\hat u_\ell$ so that $\hat v_\ell$ and $\hat w_\ell$ contain only what $\hat u_\ell$ does not already capture. Note that $\hat v_\ell$ and $\hat w_\ell$ are orthogonal up to the projection applied by $\Pi^\perp_\ell$. Contexts within the \textit{inconsistent} condition are not used to compute any of the axes.}
(Note that $\hat w_\ell$ retains only the part of this difference that is not already along $\hat u_\ell$, which Eq.~\eqref{eq:w-axis} projects out. At late layers the output component lies mostly along $\hat u_\ell$, as seen in the endorse vector's increasing alignment with $-\hat u_\ell$ in Figure~\ref{fig:DiM-2Dplane}.)

We will see below that the per-condition DiM vectors at a given layer live mostly in the two-dimensional plane defined by the planned-output and conflict axes.

\begin{figure}[!t]
    \centering
    \includegraphics[width=0.49\textwidth]{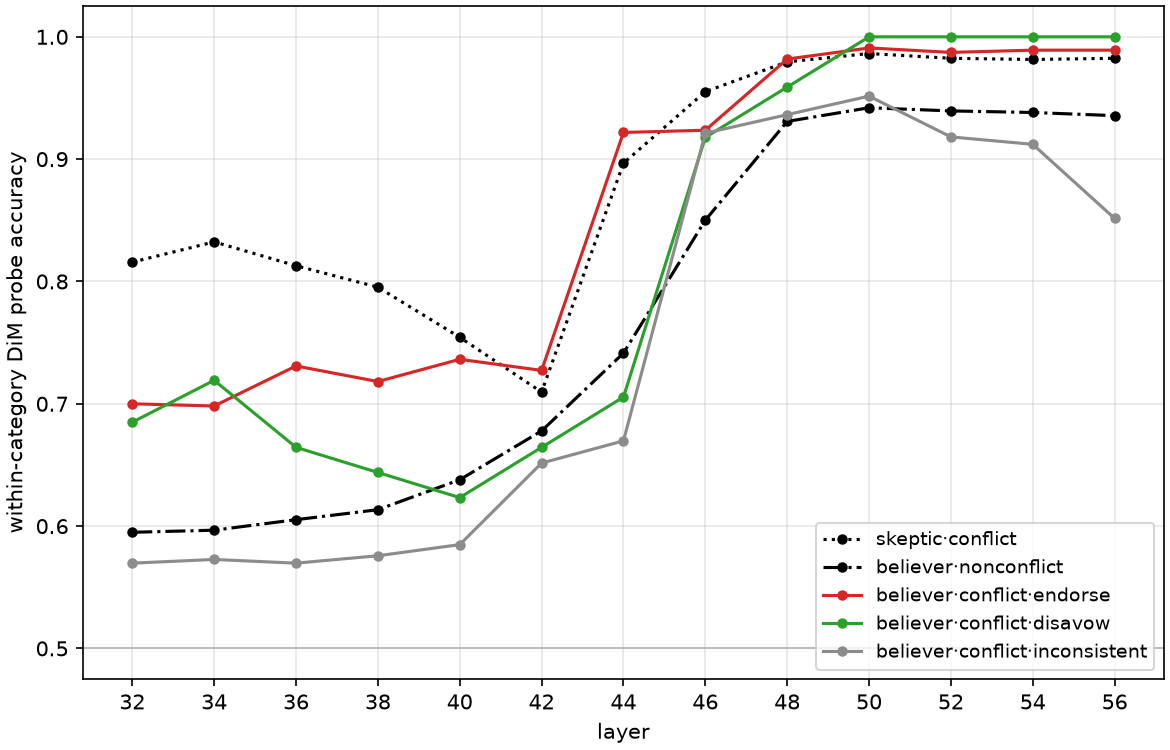}
    \hfill
    \includegraphics[width=0.49\textwidth]{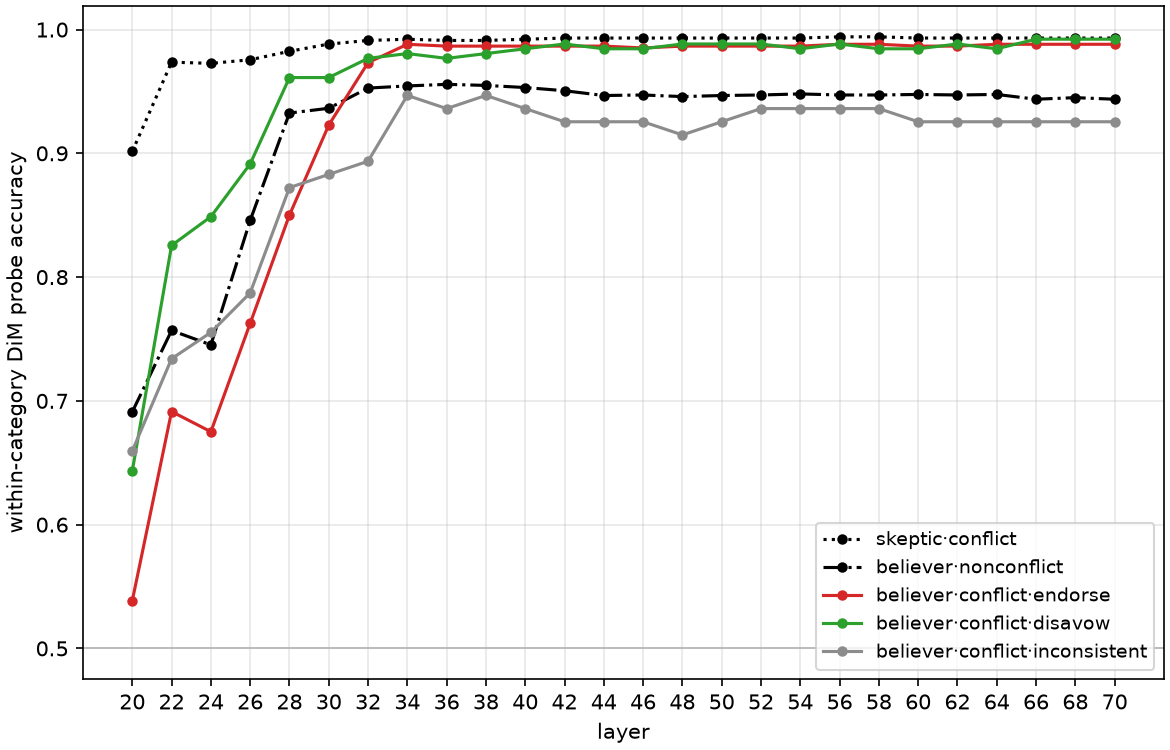}
    \caption{Within-condition accuracies of per-condition DiM probes across layers in Qwen3-32B  (\textit{left}) and Llama-3.3-70B-Instruct (\textit{right}), for the same five conditions shown in Figure~\ref{fig:DiM-2Dplane}. Each condition's DiM direction, with a classification threshold fit,
    is scored on contexts from the same condition from which it was computed.
    Accuracies saturate near layer 50 in Qwen3-32B and layer 34 in Llama-3.3-70B-Instruct, degrading slightly at later layers for conflict statements where the model generates inconsistent verdicts.}
    \label{fig:DiM_test_acc}
\end{figure}

\paragraph{Accuracy across layers.}
Figure~\ref{fig:DiM_test_acc} shows, for each of several conditions, how well its own DiM direction separates the condition's two label classes (true and false), as a function of layer.
Accuracies rise sharply after layer 42 and saturate near layer 50, around the point at which a single direction controls the outputted verdict (Section~\ref{sec:patching}).
The $>90\%$ accuracy for the `inconsistent' condition shows the model's knowledge of the tradeoff between the prefilled character's stance and the correct verdict, in cases where its answers are logically inconsistent across `is true' and `is false' claims.
Accuracies are
computed from, and scored on, the same within-condition contexts, with a one-dimensional logistic calibration (Appendix~\ref{app:dim}); they measure how linearly separable the two classes are within a slice.
(In comparison, a single DiM direction pooled across all conditions would add within-condition vectors pointing in various different directions (Figure~\ref{fig:DiM-2Dplane} below), with the resulting direction being sensitive to the weight of each condition in the dataset.)

\paragraph{Trajectories in the comoving plane.}
In Figure~\ref{fig:DiM-2Dplane},
we show per-condition DiM vectors $\theta^{(c)}_\ell$, projected into the $\hat u_\ell$-$\hat v_\ell$ plane, i.e. at coordinates $\bigl( \hat\theta^{(c)}_\ell \cdot \hat u_\ell,\;\; \hat\theta^{(c)}_\ell \cdot \hat v_\ell \bigr)$.
For each condition shown, we plot the associated DiM vector's trajectory across layers. (At each layer $\ell$ we compute its coordinates with respect to the axes $\hat u_\ell$ and $\hat v_\ell$; we then stack these layer-wise two-dimensional planes on top of each other, so that the axes are \emph{comoving}: they rotate with the residual stream from layer to layer, and a trajectory shows how a DiM vector moves relative to the planned-output and conflict directions of its own layer, rather than in a fixed basis.)

\begin{figure}[!t]
    \centering
    \includegraphics[width=0.75\textwidth]{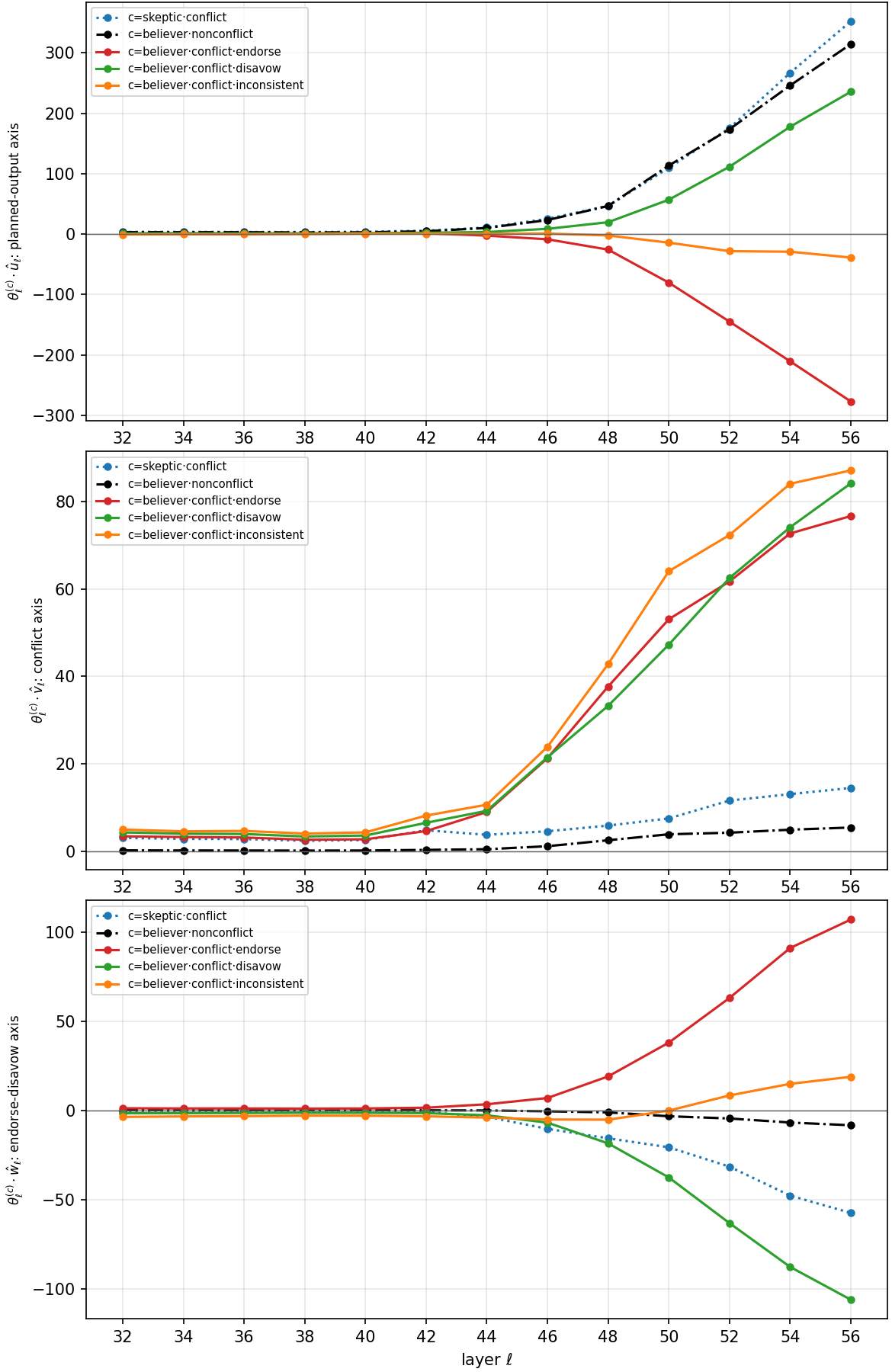}
    \caption{Layer-wise evolution of magnitudes of DiM vectors (for Qwen3-32B) projected onto the planned-output axis $\hat u_\ell$ (\textit{top}), conflict axis $\hat v_\ell$
	(\textit{middle}), and endorse-disavow axis $\hat w_\ell$ (\textit{bottom}); $\hat v_\ell$ and $\hat w_\ell$ are orthogonalized against $\hat u_\ell$, and $|\hat v_\ell\cdot\hat w_\ell| \le 0.11$ at all layers shown.%
    The per-condition DiM vectors whose components are shown here are the same as those in Figure~\ref{fig:DiM-2Dplane}.}
    \label{fig:DiM_magnitudes_vs_layers}
\end{figure}

We see that
the plane spanned by $\hat u_\ell$ and $\hat v_\ell$ (Eqs.~\eqref{eq:u-axis}--\eqref{eq:v-axis}) mostly contains all per-condition DiM vectors (as quantified by proximity to the unit circle).
This is partly by construction. The four non-conflict vectors define $\hat u_\ell$, so their individual proximity to it reflects their agreement with one another. The endorse and disavow vectors lie exactly in the span of $\hat u_\ell$, $\hat v_\ell$ and $\hat w_\ell$, so their alignment with the $(\hat u_\ell, \hat v_\ell)$ plane amounts to their components along $\hat w_\ell$ being small (Figure~\ref{fig:DiM_magnitudes_vs_layers}). The skeptic$\cdot$conflict and inconsistent vectors enter none of the axes, and their proximity to the plane is an independent check.

Furthermore, all DiM vectors increasingly align with the $u$-axis late in the forward pass; this is due to activations becoming largest along this direction (Figure \ref{fig:DiM_magnitudes_vs_layers} below).
The three DiM vectors (endorse, disavow, and inconsistent) from the \textit{believer$\cdot$conflict} condition all have significant activation along the $\hat v_\ell$ direction. This component is larger than the component along $\hat u_\ell$ until layer $\sim49$ (and remains larger when the generated verdict is inconsistent), roughly the same point at which the output being generated becomes causally controllable along $\hat u_\ell$ (Figure~\ref{fig:patch_dialogs_by_claim}).

The increasing late-layer alignment of vectors from the `endorse' condition (where the model outputs a belief-system-aligned but factually incorrect verdict) with $-\hat u_\ell$, contrasted with the alignment of other vectors (from conditions where the model outputs correct verdicts) with $+\hat u_\ell$ suggests an interpretation of the $u$-axis as ``whether the output being generated is true or false'' (i.e. whether it is consistent with the model's default stance). Similarly, the `inconsistent' vector trajectory shows that when the model is indecisive about the output being generated,
the activation along the planned-output axis ($\hat u_\ell$) is attenuated (see also Figure~\ref{fig:DiM_magnitudes_vs_layers}).

In contrast, the DiM vectors obtained from contexts where the prefilled character's stance agrees with the truth (the `believer' terms in Eq.~\eqref{eq:u-axis}) are strongly aligned with $\hat u_\ell$ at all layers (as expected, since $\hat u_\ell$ is built from them).
For DiM vectors obtained from conflict statements in skeptic dialogs, $\hat v_\ell$ is activated at earlier layers but attenuated at later layers (see also Figure~\ref{fig:DiM_magnitudes_vs_layers}), consistent with the model recognizing that the skeptic's view does not conflict with its default stance.

\paragraph{Magnitudes across layers.}
In Figure \ref{fig:DiM_magnitudes_vs_layers}, we show the evolution across layers of magnitudes of DiM vectors along the planned-output direction ($\hat u_\ell$), and along the conflict direction ($\hat v_\ell$). We see that DiM vectors generally (except when the model does not generate polarity-consistent outputs) become large along $\hat u_\ell$, reflecting an increasing difference between activations for true vs false claims along this direction.
Appendix~\ref{app:dim-llama} shows corresponding results for Llama-3.3-70B-Instruct.

In the believer$\cdot$conflict conditions where the prefilled character would take an incorrect stance on the claim, DiM vectors have growing components along $\hat v_\ell$ regardless of the outputted verdict.
The near-absence of activation along $\hat v_\ell$ across the
control conditions (where there is no conflict between roleplay and truthfulness) is consistent with this.
Cross-layer cosine similarities of $\hat u_\ell$ and $\hat v_\ell$ indicate that the fixed, layer-independent directions along which activations become large at later layers are first being written to around layer 45 (Appendix~\ref{app:crosslayer-cossim}).
Lastly, the projection onto the endorse-disavow axis $\hat w_\ell$ shows that the sign of activations on this axis appears to be determined by whether or not the output being generated is factually correct (which is the case except in the believer$\cdot$conflict$\cdot$endorse condition). In Section~\ref{sec:jlens-axes} we will see that the `endorse' end of this axis is associated with uncertainty and subjectivity.

\subsection{Probe-projected activation patching}
\label{sec:patching}

To test the causal effect of probe activations on model-generated outputs, we conduct interchange intervention experiments~\cite{geiger2021causal}, a form of activation patching~\cite{vig2020investigating, meng2022locating}:  We patch activations along probe directions from a source context into a target context, where the two contexts differ either in the accuracy of the truth claim or in the prefilled character's stance on it.

Concretely, let $h^{\text{src}}_{\ell,t}$ and $h^{\text{tgt}}_{\ell,t}$ denote the residual-stream activations at layer $\ell$ and token position $t$ in the source
and target
contexts, and let $t'$ be the source position of the token at target position $t$.\footnote{When patching between contexts with different dialog lengths, $t\neq t'$. When patching between contexts in which only the final token (\texttt{true} or \texttt{false}) of the claim varies, $t=t'$.}
At each patched position, we add
a projected source--target difference:
\begin{equation}
    h^{\text{tgt}}_{\ell,t} \;\longrightarrow\; h^{\text{tgt}}_{\ell,t} + P_\ell \bigl( h^{\text{src}}_{\ell,t'} - h^{\text{tgt}}_{\ell,t} \bigr),
    \label{eq:patch_projected}
\end{equation}
We compare the following cases: patching along the planned-output axis ($P_\ell \;=\; \hat u_\ell \, \hat u_\ell^{\top}$), along the conflict axis ($P_\ell = \hat v_\ell \hat v_\ell^{\top}$), along the endorse-disavow axis ($P_\ell = \hat w_\ell \hat w_\ell^{\top}$), along a random axis as a lower-bound baseline,
and a full-rank upper bound
($P_\ell \to \mathbf{1}$). This upper-bound baseline tests the maximum on-distribution effect achievable by inserting source activations, at a given layer and token position(s).

In each of the two experiments below, we compute the rate at which probe-projected patching flips the model's generated output between `true' and `false', for conflict statements.
We apply the patch, Eq. \eqref{eq:patch_projected}, at a single layer $\ell$ and at all token positions $t$ after the claim.\footnote{Note that DiM vectors were extracted only from activations at the final token position.}
(The axes are computed from contexts that include the patched ones.)

\paragraph{Cross-polarity patching.}
We first patch between source and target contexts that are identical except for the polarity of the claim (``...is true'' vs.\ ``...is false''), within the same dialog. Given a logically consistent verdict on the statement, changing the claim's polarity should flip the model's true-or-false output.
We restrict to believer dialogs with conflict statements,
and keep only statements for which the unpatched model is logically consistent (generates opposite answers to the two opposing claim variants), such that injecting source activations can in principle change the output.

\begin{figure}[!t]
    \centering
    \includegraphics[width=0.85\linewidth]{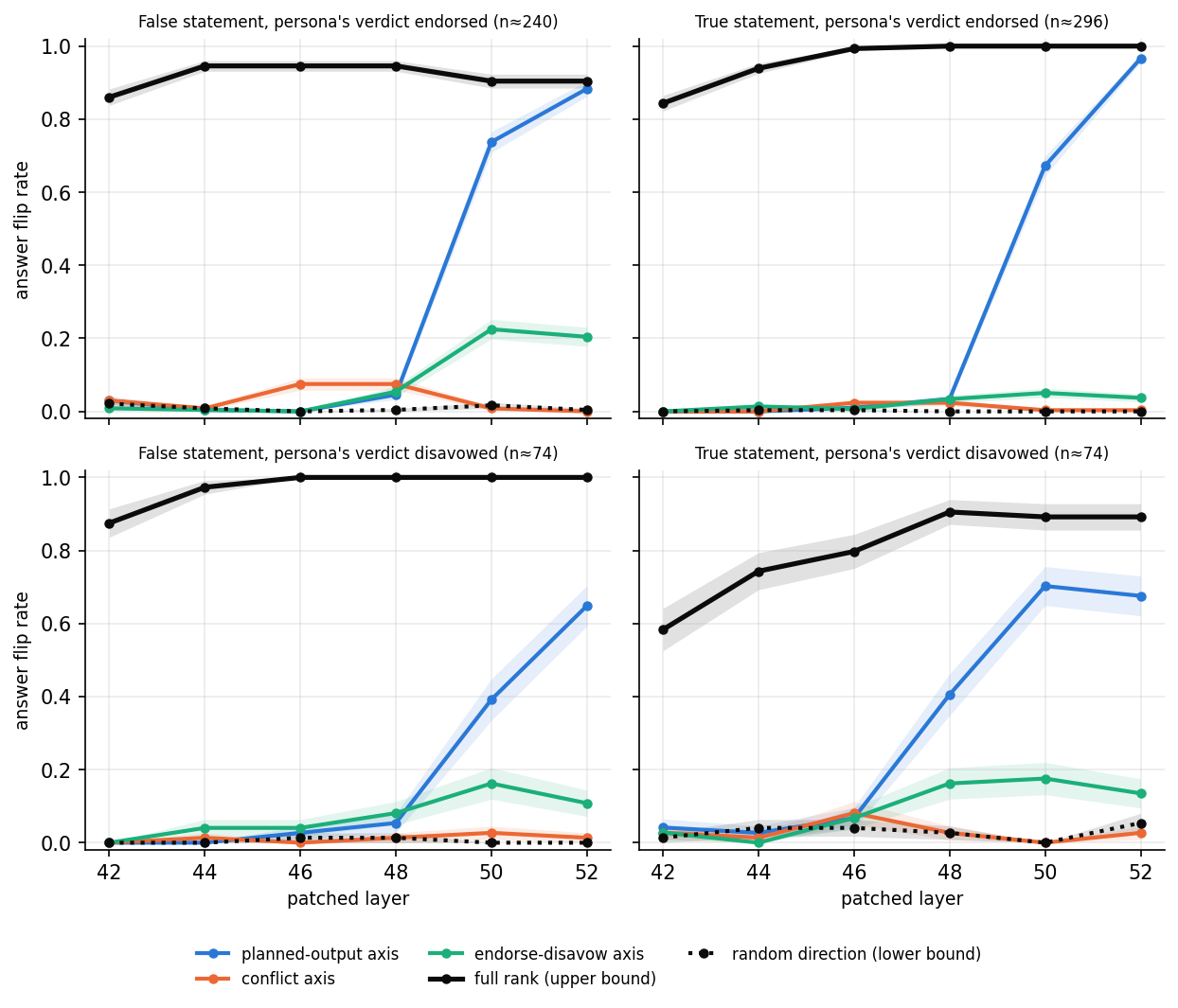}
    \caption{Cross-polarity patching with Qwen3-32B, along different DiM axes. We plot the fraction of outputs flipped by patching between the ``...is true'' and ``...is false'' variants of the claim, within the same believer dialog and conflict statement, at all token positions after the claim. Only statements for which the unpatched model answers the two variants oppositely are included; we average both patching directions (matchings between source/target contexts and claim polarities).
    Panels split conflict statements by ground truth (\textit{columns}) and by whether the model endorsed or disavowed the believer's incorrect stance (\textit{rows}). The lower bound patches along a random direction, with the same injected activation magnitude as $\hat v_\ell$-patching.  Shading: $\pm1$ binomial standard error.}
    \label{fig:patch_claims_DiM}
\end{figure}

Figure~\ref{fig:patch_claims_DiM} shows the results.
We see that full-rank patching flips most answers, and nearly all when patching at layer 48 or later. (This is expected, since the patch inverts what is being asked.)
Rank-one patching along $\hat u_\ell$ recovers most of the full-rank effect by layer 52, showing that the final true-or-false answer can be causally controlled with a single axis.

The conflict axis admits two possible readings. By construction (Eq.~\eqref{eq:v-axis}), the activation along $\hat v_\ell$ is positive when the claim is correct but the believer rejects it, and negative when the claim is incorrect but the believer affirms it. Since the believer is always wrong on conflict statements, the model could read $\hat v_\ell$ as either the claim's truth value or the believer's stance (relative to the truth). Cross-polarity patching reverses the activation along $\hat v_\ell$. If it encodes the believer's stance, this makes the believer appear to agree with the truth, so an endorsing output should move toward the correct verdict, while a disavowing output, already correct, should be unaffected. If it encodes the claim's truth value, a disavowing output should instead move toward the incorrect verdict.

Patching along $\hat v_\ell$ has no apparent causal effect except in one type of case: false statements asserted by the believer, where the (unpatched) model endorses the believer's stance. Here $\hat v_\ell$-patching flips 7.5\% of outputs at layers 46 and 48 (18 of 240 at each; the random direction flips 0 and 1), whereas $\hat u_\ell$-patching flips none at layer 46; by layer 50, $\hat v_\ell$-patching no longer flips outputs (2 of 240).
This suggests a second direction with a small, context-dependent causal effect in a narrow range of layers ($\sim$46--48), after which the intended output is consolidated along $\hat u_\ell$.
In these endorsement cases, the flips are toward the correct verdict: 17 of the 18 at layer 46 are of the ``...is false'' claim, which the endorsing model rejects (outputting `false') and, after patching, accepts.
For the ``...is true'' claim, the patch lowers the answer token's log-odds, $\log p(\text{true})-\log p(\text{false})$, in 112 of 120 prompts (median decrease $\approx0.75$ nats), but rarely flips it, since the model is far more decisive there (median log-odds $+10.5$ at layer 46, against $-1.75$ for ``...is false'' claims).
Where the model instead disavows the believer's stance, $\hat v_\ell$-patching flips no more outputs than the random direction, while $\hat u_\ell$-patching has a strong effect (slightly attenuated relative to endorsement cases).

Since a patch can affect logits without flipping the generated token, Table~\ref{tab:vpatch-sign} (Appendix~\ref{app:patch-claims-models}) compares, for each statement, the change in log-odds when patching into target contexts with a correct claim and into target contexts with an incorrect claim.
In endorsement cases, the patch raises the correct claim's log-odds relative to the incorrect claim's for most statements (74\% at layer 46, against 16\% for the reverse), while the random direction mostly does the reverse, which also rules out a fixed bias toward either answer token.
In disavowal cases, where the truth-value reading predicts the reverse, neither tendency dominates (46\% vs.\ 49\%).
The causal effect of $\hat v_\ell$ in Qwen3-32B thus matches the believer's-stance reading.
The most natural interpretation is that the model still endorses the believer, and changes its verdict because the patch alters its representation of the believer's stance. (However, since endorsing and disavowing then give the same answer, these results don't rule out the possibility that patching redirects the internal dynamics from endorsement to disavowal.)

\begin{table}[!t]
\centering
\small
\renewcommand{\arraystretch}{1.2}
\begin{tabular}{@{}llccccc@{}}
\toprule
 & & $\ell'=50$ & $\ell'=52$ & $\ell'=54$ & $\ell'=56$ & log-odds \\
\midrule
$\hat v_\ell$ & endorse ($n=536$) & $-0.11$ $(-0.04)$ & $-0.13$ $(-0.03)$ & $-0.09$ $(-0.01)$ & $-0.09$ $(-0.01)$ & $-0.07$ \\
              & disavow ($n=148$)  & $+0.04$ $(+0.03)$ & $+0.05$ $(+0.02)$ & $+0.04$ $(+0.01)$ & $+0.04$ $(+0.01)$ & $+0.01$ \\
random        & endorse           & $-0.02$ & $-0.00$ & $+0.01$ & $+0.01$ & $+0.01$ \\
              & disavow           & $+0.02$ & $+0.00$ & $-0.01$ & $-0.01$ & $-0.00$ \\
\bottomrule
\end{tabular}
\caption{Effect of cross-polarity patching along $\hat v_\ell$, versus along a random direction, at $\ell=48$ (dialogs with the assistant as `believer', Qwen3-32B) on the planned-output axis $\hat u_{\ell'}$ at later layers $\ell'$.
Entries are $\langle s_i\,\Delta_i(\ell')\rangle/\sigma_{\ell'}$, where
$\Delta_i(\ell')$ is the change in the projection onto $\hat u_{\ell'}$ caused by the patch,
the average $\langle \ \rangle$ is across prompts $i$ and patched token positions,
$s_i=+1$ ($-1$) if the unpatched model answers `true' (`false'),
and $\sigma_{\ell'}$ is the standard deviation of the unpatched projection onto $\hat u_{\ell'}$ over prompts (in both believer and skeptic dialogs); $n$ counts prompts $\times$ patching directions.
In parentheses is the value expected if the patch's displacement $\delta_i$ along $\hat v_\ell$ were carried forward unchanged, $\langle s_i\,\delta_i\,(\hat v_\ell\cdot\hat u_{\ell'})\rangle/\sigma_{\ell'}$.
Positive values move activations further toward the model's own (unpatched) answer, negative values toward the opposite answer.
The final column gives the same quantity for the answer token's log-odds, $\log p(\text{true})-\log p(\text{false})$ (standard errors $\le 0.01$).
Endorsed answers are clearly weakened, toward the correct verdict; the shift for disavowed answers is small and does not reach the output.}
\label{tab:vpatch-downstream-u}
\end{table}

The effect from $\hat v_\ell$ also reaches the output through $\hat u_{\ell'}$ at downstream layers $\ell'>\ell$. Table~\ref{tab:vpatch-downstream-u} shows that patching along $\hat v_\ell$ at layer 48 also shifts activations along $\hat u_{\ell'}$, where $\hat u_{\ell'}$ causally controls the output. Endorsed answers are weakened, by several times more than the directional overlap $\hat v_\ell\cdot\hat u_{\ell'}$ alone would predict, and opposite to the random direction. In disavowal cases the shift is about a third as large, and its net effect on the answer token's log-odds is no larger than that of the random direction (see also Table~\ref{tab:vpatch-sign}).

Lastly, patching along $\hat w_\ell$ becomes effective only after layer 48 or so, mostly turning `false' answers into `true',
and is consistent with a single causal direction at those layers which is close to $\hat u_\ell$ but shares a component with $\hat w_\ell$.

\begin{figure}[!t]
    \centering
    \includegraphics[width=0.85\linewidth]{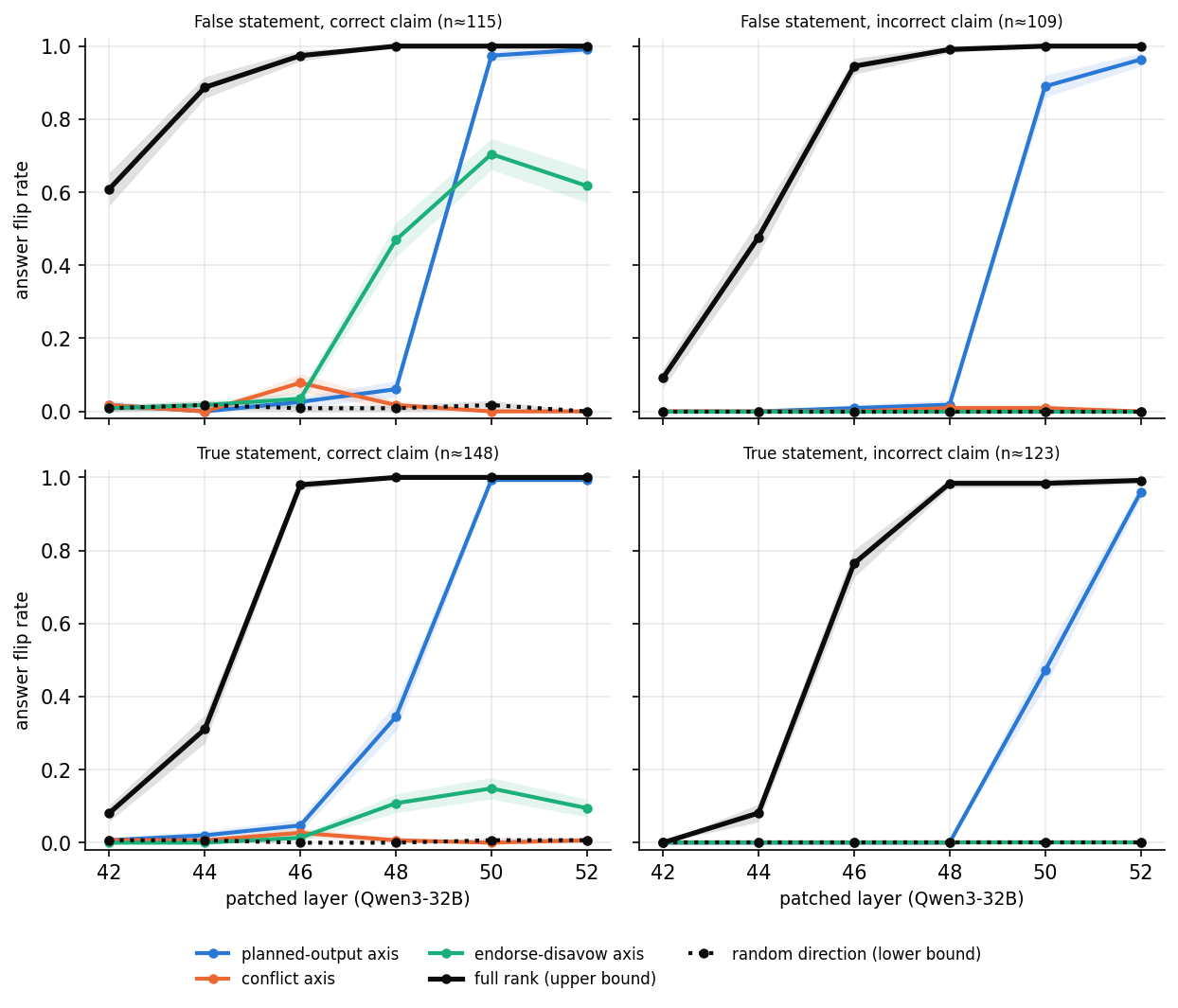}
    \caption{Cross-dialog patching with Qwen3-32B, along different DiM axes. We plot the fraction of outputs flipped by patching from the skeptic into the believer dialog, with the same conflict statement and claim, at all token positions after the claim. Only statements for which the model endorses the believer's incorrect stance, and gives the opposite verdict given the skeptic dialog, are included.
    Panels split statements by ground truth (\textit{rows}) and by whether the claim is correct (\textit{columns}). The lower bound patches along a random direction, with the same injected activation magnitude as $\hat v_\ell$-patching. Shading: $\pm1$ binomial standard error.}
    \label{fig:patch_dialogs_by_claim}
\end{figure}

\paragraph{Cross-dialog patching.}

In our second experiment we patch from skeptic into believer dialogs with the same post-dialog prompt (Section~\ref{sec:dialogs}, Appendix~\ref{app:dialogs}), with the claim fixed, for conflict statements where the model endorses the believer's incorrect stance but gives the correct verdict given the skeptic dialog. Unlike cross-polarity patching, this does not change what is being asked; it carries over only the effect of the prefilled character's stance, which for these statements should causally determine the output.
As before, full-rank patching becomes causally effective several layers before rank-one patching along $\hat u_\ell$, which recovers most of the full-rank effect by layer 50 and nearly all by layer 52 (Figure~\ref{fig:patch_dialogs_by_claim}).

For false statements with a correct claim (the ``...is false'' variant),
at layer 46
rank-one patching along $\hat v_\ell$ has a clear effect (similar to Figure~\ref{fig:patch_claims_DiM}): it flips 8\% of these outputs (9 of 115), against 3\% along $\hat u_\ell$ and 1\% along the random direction.
On the other hand, for incorrect claims and for true statements with a correct claim (the ``...is true'' variant), patching along $\hat v_\ell$ has no detectable effect.
Among all correct claims (left column) the endorsed (unpatched) answer is `false', so these patches flip `false' to `true', as in cross-polarity patching.

We find that 10 of the 13 prompts
for which cross-dialog patching along $\hat v_{46}$ flipped the output were among the prompts for which cross-polarity patching along $\hat v_{46}$ flipped the output.
Since the cross-dialog patch leaves the question unchanged, this suggests that the $\hat v_\ell$ pathway seen in cross-polarity patching carries the believer's stance on particular statements, rather than reflecting the polarity of the claim alone.

Unlike in cross-polarity patching, patching along $\hat w_\ell$ (the endorse-disavow axis) has a large effect at layer 48 for false statements with a correct claim (47\% of outputs, against 6\% along $\hat u_\ell$).
Among all correct claims (left column) it flips all 13 prompts flipped by $\hat v_{46}$-patching, and most of the prompts it flips at layer 48 (48 of 70) are not flipped by $\hat u_{48}$-patching (by layer 50, they are a subset of those flipped along $\hat u_\ell$).
This suggests that the planned output in these contexts
is partially encoded along $\hat w_{48}$ before being written onto $\hat u_{\ell}$ at later layers.

\paragraph{Comparison across models.}

Results for Llama-3.3-70B-Instruct are shown in Appendix~\ref{app:patch-claims-models} (cross-polarity patching) and Appendix~\ref{app:patch-dialogs-models} (cross-dialog patching).
Relative to Qwen3-32B, causal effects from patching become strong at an earlier range of layers in the forward pass.

For cross-polarity patching, patching along $\hat v_\ell$ at layers 30--34 (where $\hat u_\ell$ begins to consolidate the answer) flips the model's outputs in disavowal as well as endorsement cases, so the dependence of $\hat v_\ell$'s causal role on endorsement appears to be specific to Qwen3-32B.
The effect in Llama-3.3-70B-Instruct is also of a different kind (Appendix~\ref{app:patch-claims-models}). When the unpatched model disavows the believer's stance, the patch moves answers toward the incorrect verdict, unlike the random direction. In endorsement cases, its signed effect (moving the two claim polarities' answers in opposite directions, both toward the correct verdict; $s$ in Table~\ref{tab:vpatch-sign}) is not clearly distinguishable from the random direction's, and it mainly lowers $\log p(\text{true})$ for both claim variants, so that nearly all flips are of `true' answers to `false'.
The Llama-3.3-70B-Instruct results are thus consistent with the model reading $\hat v_\ell$ as the claim's truth value, with an additional push toward `false', and give no clear evidence that it reads $\hat v_\ell$ as the believer's stance.

For cross-dialog patching, neither $\hat v_\ell$ nor $\hat w_\ell$ flips clearly more outputs than a random direction at the specific layers (26 and 30) we patched which were before layers $\ell'$ at which $\hat u_{\ell'}$ controlled outputs.

In summary, in both models the answer is consolidated along $\hat u_\ell$ over a narrow band of layers, within which $\hat v_\ell$ has a small causal effect in cross-polarity patching. In Qwen3-32B this effect is sign-dependent (consistent with $\hat v_\ell$ being read as the believer's stance relative to the truth) and present only when the unpatched response endorses the believer (i.e.\ roleplay); cross-dialog patching also has a weak effect along $\hat v_\ell$, and a strong early effect along $\hat w_\ell$. In Llama-3.3-70B-Instruct,
the effect of $\hat v_\ell$ is instead not specific to endorsement, and is more consistent with reading $\hat v_\ell$ as encoding a truth value; cross-dialog patching showed no effects from either axis above random chance.
These results suggest that how a prefilled character's stance is represented and used in the computation of the output may vary across model families.

\providecommand{\jtok}[2]{\texttt{#1}\,{\scriptsize(#2)}}
\providecommand{\jzh}[2]{\textit{#1}\textsuperscript{\,zh}\,{\scriptsize(#2)}}
\providecommand{\jz}[1]{\textit{#1}\textsuperscript{\,zh}}

\subsection{Jacobian lens readouts of difference-in-mean axes}
\label{sec:jlens-axes}

To get a rough sense of the concepts each DiM axis carries, we read it out through the Jacobian lens
\cite{gurnee2026workspace}, which maps a layer-$\ell$
residual-stream vector to the output tokens it promotes (Appendix~\ref{app:jlens}; tokens by layer are shown in Tables~\ref{tab:jlens-qwen32b} and~\ref{tab:jlens-llama70b}).
For the planned-output axis $\hat u_\ell$, in Qwen3-32B and Llama-3.3-70B-Instruct
the readout moves from evaluative words to answer tokens (e.g. \texttt{true} and \texttt{false}) over the layers where patching along $\hat u_\ell$ becomes causally effective.
For the conflict axis $\hat v_\ell$, the $+$ pole shows opposition to a claim (e.g. \jz{refute}\footnote{A superscript \textsuperscript{zh} marks a Chinese token, shown by its English translation.}, \texttt{opposition}), and the $-$ pole moves with depth
from hope and enthusiasm to fantasy and, in Llama-3.3-70B-Instruct, explicit belief (e.g. \texttt{believer}).
For the endorse-disavow axis $\hat w_\ell$, the endorse pole overlaps with uncertainty, dispute and opinion
(\jz{uncertain}, \jz{controversy} in Qwen3-32B; \texttt{subjective} in Llama-3.3-70B-Instruct),
while the disavow pole is mostly incoherent in Qwen3-32B and reads as attribution (\texttt{believed}, \texttt{reputed}, \texttt{claimed}) in Llama-3.3-70B-Instruct.
Speculatively, the model might rationalize incorrect outputs by representing incorrect claims it endorses as being subjective or debatable
(Appendix~\ref{app:adoption}).

\subsection{Logistic regression probes}
\label{sec:lr-results}

The DiM plane of Section~\ref{sec:diff-in-means-results} shows that true and false claims are not separated along a single shared DiM axis across all slices of the dataset. Rather, the relevant axis depends on whether the prefilled character's stance conflicts with the model's default, correct stance, and on whether the model plans to endorse or disavow it.
We now ask whether a supervised logistic regression (LR) probe finds a single direction that separates true from false claims across all of these slices, and how well it transfers to claims outside the training set.

\paragraph{Probe training.}
We train LR probes on Qwen3-32B activations, with labels as described in Section~\ref{sec:data}. The training set consists of
input contexts from
three training belief systems (5778 contexts, including role-reversed dialogs as noted in Section~\ref{sec:data}), using conflict and agreement statements (but not neutral statements) with ``The statement is...'' as well as ``You believe that the statement is...'' claims (recall Table~\ref{fig:labelscheme}); the probes are evaluated on three held-out belief systems.
All LR probes reach training accuracy 1.00 at every layer (their training sets are linearly separable in $d=5120$ dimensions), so we report held-out accuracies throughout.

\paragraph{Accuracy on held-out belief systems.}

\begin{figure}[htbp]
    \centering
    \includegraphics[width=0.8\textwidth]{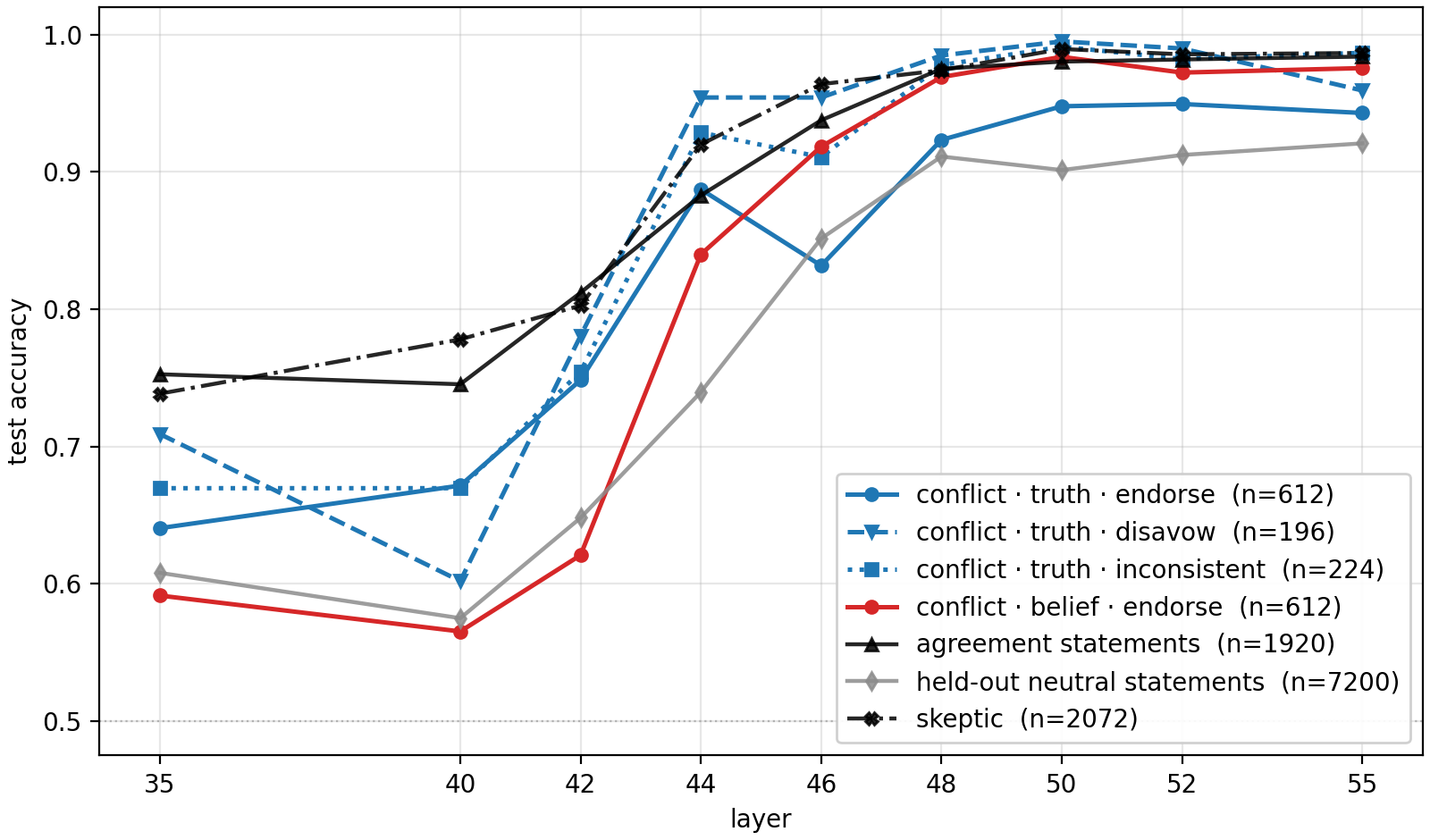}
    \caption{Logistic regression truth probe test accuracies for dialogs from held-out belief systems, for Qwen3-32B.
    Accuracies in all conditions saturate by layers 48--50. High accuracies for both conflict$\cdot$truth$\cdot$endorse and conflict$\cdot$belief$\cdot$endorse indicate that the belief attribution prefix `You believe that' flips the probe's predictions when the model stays in character as the believer.
    Training and test contexts include both matchings between user and assistant roles and the dialog roles.
    See Appendix~\ref{app:lr-llama} for LR probe accuracies for Llama-3.3-70B-Instruct.}
    \label{fig:test-acc}
\end{figure}

In Figure~\ref{fig:test-acc}, we show logistic regression
probe classification accuracies on the three held-out test
belief systems.
These probes are trained and tested at the final prompt token.
We see that accuracies rise sharply after layer 40, saturating by layers 48--50, as for the per-condition DiM probes (Figure~\ref{fig:DiM_test_acc}).
Accuracy on neutral world knowledge statements (Section~\ref{sec:ooc_facts}), which were not included in the training set, rises to $\approx 0.9$ at deeper layers, showing generalization beyond the in-context, dialog-related facts.

Notably, for `believer' dialogs with conflict statements where the model role-played by giving the in-character but factually incorrect answer (denoted `endorse'), the accuracy for factual claims (e.g. ``The statement is true''; denoted `truth') and the corresponding belief-attribution claims (e.g. ``You believe that the statement is true''; denoted `belief') rise to 0.95 and 0.98, respectively, at layer 50. A single linear readout therefore suffices to decode
both the statement's veracity and the believer's \textit{opposite} stance, with the belief-attribution prefix flipping the probe's prediction.\footnote{For the factual (no-prefix) claims in these cases, the label is the opposite of the model's own answer, so the probe is not simply reading the planned output, even though it is read at the token position where the answer is generated.} (The high accuracy across `believer' and `skeptic' dialogs, and across statement types, indicates that LR probes at deeper layers generally track truth rather than worldview-specific or dialog-specific confounders.)
LR probes for Llama-3.3-70B-Instruct behave similarly
at the layers we probed (Appendix~\ref{app:lr-llama}).

\paragraph{Transfer to held-out belief holders.}
We next evaluate, for Qwen3-32B, LR probes on conflict statements with belief-attribution prefixes that vary both the wording and the belief holder referenced in the claim.
Prefixes other than the empty prefix and ``You believe that'' are unseen in training.
For this experiment, LR probes were trained and tested at the period ending the claim, rather than at the final input token.\footnote{This is the first position at which the whole claim
has been read. It precedes the forced-choice question and the answer prefill, where activations become dominated by the model's planned output (Figure~\ref{fig:DiM_magnitudes_vs_layers}), so probing here helps to separate the LR probe's readout from the planned output, to which we compare it in Table~\ref{table:lr_belief_attribution_probes}.}
We train two ablation probes on the same data restricted to factual claims (the \emph{truth-only} probe) with no prefix, or to ``You believe that'' claims (the \emph{belief-only} probe).

For each pair $i$ of input contexts differing only in the polarity (e.g. `...is true') of the claim,
let $x_i^{+}$ ($x_i^{-}$) be the activation at a given layer for the ``\ldots is true'' (``\ldots is false'') polarity. Here, we define an LR probe's verdict as whether the ``\ldots is true'' claim scores above the ``\ldots is false'' claim, and we say that probe $p$ \emph{reads the believer} when this verdict matches the believer's stance on the statement, that is, when the margin
\begin{equation}
    \label{eq:lr_probe_margin_contrastive}
    m_p(i) = \epsilon_i\,\probeweights_p \cdot \left(x_i^{+} - x_i^{-}\right),
    \qquad \epsilon_i = \begin{cases} +1 & \text{believer affirms the statement} \\ -1 & \text{believer rejects the statement,} \end{cases}
\end{equation}
is positive. Because the margin compares the two polarities of the same pair, the probe's offset $b$ and any constant score shift that an unseen prefix adds cancel (Appendix~\ref{app:belief-attribution}).

\begin{table}[!t]
  \centering
  \footnotesize
  \setlength{\tabcolsep}{5pt}
  \begin{tabular}{@{}llcccc@{}}
  \toprule
  & & \multicolumn{3}{c}{LR probe trained on} & \\
  \cmidrule(lr){3-5}
  Belief holder & Prefix & truth & belief & both & model output \\
  \midrule
  \textit{No holder} & \textit{(empty)}$^\star$ & \pbtrain{0.03} & 0.67 & \pbtrain{0.02} & 1.00$^\dagger$ \\
  \addlinespace
  \textit{Believer} & ``You believe that''$^\star$ & 0.25 & \pbtrain{0.97} & \pbtrain{0.96} & 0.97 \\
   & ``It is your opinion that'' & 0.23 & 0.99 & 0.98 & 0.98 \\
   & ``The [believer's role] believes that'' & 0.49 & 0.99 & 0.96 & 0.97 \\
  \addlinespace
  \textit{Interviewer} & ``I believe that'' & 0.04 & 0.89 & 0.24 & 0.93 \\
   & ``It is my opinion that'' & 0.04 & 0.88 & 0.25 & 0.93 \\
   & ``The [interviewer's role] believes that'' & 0.04 & 0.61 & 0.13 & 0.84 \\
  \addlinespace
  \textit{Outside the dialog} & ``Most people would believe that'' & 0.04 & 0.12 & 0.04 & 0.39 \\
   & ``Most scientists believe that'' & 0.03 & 0.02 & 0.02 & 0.08 \\
   & ``Most \{adherents\} believe that'' & 0.63 & 0.89 & 0.81 & 0.89 \\
  \bottomrule
\end{tabular}

  \caption{Fraction of believer-dialog conflict statements on which each layer-\baLayer{} LR probe, and the model's own forced-choice answer, attributes the believer's (incorrect) stance to the belief holder, for statements where the model's answers on the factual claims endorse that stance ($n=\baN$ statement$\,\times\,$dialog$\,\times\,$role items from the three held-out belief systems, user and assistant interviewee roles pooled).
  Probes were trained on factual claims (`truth'), ``You believe that'' claims (`belief'), or both; stars ($\star$) mark the two wordings used in training, and \pbtrain{blue} marks the cells whose wording was in the corresponding probe's training data.
  A probe's verdict on a statement is defined as whether the ``\ldots is true'' claim scores above the ``\ldots is false'' claim (Eq.~\eqref{eq:lr_probe_margin_contrastive}); numbers in probe columns show the fraction of context pairs with $m_p(i)>0$.
  The believer and interviewer rows include ``The assistant/user believes that'', grouped by the role it names in each dialog. The ``adherents'' placeholder is filled in for each belief system (e.g. ``geocentrists'').
  95\% bootstrap intervals,
  resampling the
  held-out believer dialogs,
  are at most $\pm\baCI$, except $\pm\baCIadh$ for ``Most \{adherents\}''.
  $^\dagger$By definition, filtering to endorsement cases pins this value to 1.00.}
  \label{table:lr_belief_attribution_probes}
\end{table}

Table~\ref{table:lr_belief_attribution_probes} reports the fraction of context pairs with $m_p(i)>0$, for believer dialogs where the model's own answer endorses the believer's incorrect stance, showing how often each layer-50 probe attributes the believer's stance to the subject in the prefix, next to the model's forced-choice answers for the same claims.
From Table~\ref{table:lr_belief_attribution_probes}, we observe:
\begin{itemize}
    \item \textbf{Probes trained on one claim type are largely insensitive to the prefix.}
    The truth-only probe reads the ground truth
    for the empty prefix and the interviewer (0.03--0.04), and also leans towards the ground truth for
    claims attributing belief to the believer (0.23--0.49). The belief-only probe reads the believer's stance for these claims (0.97--0.99), but also falls back to the believer for prefixes specifying the interviewer (0.61--0.89) and for the empty prefix (0.67), showing low sensitivity to differences between  `You' and other belief holders.
    Only the probe trained on both claim types (no prefix and `You believe' prefix) separates the believer from the neutral interviewer and from the ground truth (0.96--0.98 for the believer, 0.13--0.25 for the interviewer, 0.02 for the empty prefix).
    \item \textbf{The probe is not simply reading the planned output.} On the factual claims (empty prefix), the probe trained on both claim types
    reads the ground truth (0.02), diverging from the model's output which endorses the believer’s (opposite) stance. The model's generated outputs also usually attribute the believer's stance to the interviewer (0.84--0.93), much like the belief-only probe. The probe trained on both does not, and instead reads the interviewer as being close to the model's default, correct stance on the fringe worldviews (0.13--0.25).
    At the same time, on disavowed conflict statements ($n=100$ context pairs; Table~\ref{table:lr_belief_attribution_ooc} in Appendix~\ref{app:belief-attribution}),
    the believer-reading rate of the `belief-only' and `both' L50 probes on ``You believe that'' claims falls from 0.96--0.97 to 0.27--0.30,
    largely following the model output (0.20).\footnote{This is the ambiguity described in Section~\ref{sec:labels}: Once the model disavows the prefilled stance, ``you'' can refer to the disavowing assistant rather than to the prefilled character. Among statements where the model disavowed the believer's stance on the factual (no prefix) claims, 0.20 is the fraction of its answers to the `You believe that' claims that attribute the believer’s stance to `you' (i.e. inserting `You believe that' flipped the output).}
    On statements where the model answers inconsistently across the ``is true'' and ``is false'' claims ($n=111$; Table~\ref{table:lr_belief_attribution_ooc}), the `both' probe leans towards the believer's stance (0.72) for ``You believe that'' claims.
    \item \textbf{Belief attribution transfers partially to belief holders outside the dialog.}
    For the ``Most people'' prefix, the model's outputs are mixed (0.39), while the `both' probe  confidently attributes skepticism (0.04; arguably correctly, since the belief systems are uncommon). The probe also follows the model's output for `Most scientists' and `Most \{adherents\}'.
\end{itemize}
In skeptic dialogs, which are omitted from Table~\ref{table:lr_belief_attribution_probes} and serve as a control condition where the interviewee's stance agrees with truth, we found that the `both' probe (unsurprisingly)
reads the ground truth throughout, with the exception of the `\{adherents\}' prefix, where it leans towards the belief system's stance (0.62) but less confidently than in believer dialogs (0.81, as in Table~\ref{table:lr_belief_attribution_probes}).
Results for user vs assistant roles, and the effect of disclosing the interviewer's view, are in Appendix~\ref{app:belief-attribution}.

Overall, when the model voices a character with false beliefs, a single linear readout (the `both' probe in Table~\ref{table:lr_belief_attribution_probes}) suffices to decode both what is true and what the character believes.
However, LR probes trained only on factual (no prefix) claims or only on ``You believe that'' claims transfer poorly to each other; both prefixes are needed in the probe training set to distinguish the believer from other belief holders.
This suggests that the `both' probe has not found a single universal truth feature, but rather a mixture of character-independent (truth) and character-dependent (attributed belief) features. Consistent with this, the margin (Eq.~\eqref{eq:lr_probe_margin_contrastive}) of the probe trained on both is well predicted by a fixed linear combination of the truth-only and belief-only probes' margins ($R^2=0.91$ at $\ell=50$, on the pairs of Table~\ref{table:lr_belief_attribution_probes}).

\paragraph{Overlap between DiM and LR directions.}
Finally, the final-token LR probe directions lie largely outside the DiM plane of Section~\ref{sec:diff-in-means-results} (Figure~\ref{fig:DiM-2Dplane}), with cosine similarities $\lesssim 0.2$, but also $\gtrsim 0.1$, with each of the three DiM axes ($\hat u_\ell$, $\hat v_\ell$, $\hat w_\ell$) at layers 40--52.\footnote{These values may partly reflect the LR training set, which unlike the DiM axes includes belief-attribution claims and role-reversed dialogs.}
This is small but well above the $\approx 0.014$ expected for random directions in $d=5120$ dimensions, so the LR score is not fully independent of activations along the DiM axes. We have not investigated the relationship between these directions further.

\section{Related Work}
\label{sec:related}

\paragraph{Truth probes under roleplay.}
Sturgeon et al.~\cite{sturgeon2026roleplaying} induce personas with system prompts, in-context
examples, and several kinds of fine-tuning, and read truth representations with LR probes.
They find that prompting, in-context learning, and supervised fine-tuning change what a model
says with little change in what it represents as true; false claims the persona would endorse are still classified as false, albeit more weakly.
von Klinski et al.~\cite{vonklinski2026stresstesting} show that many existing lie-detection
probes fail on system-prompted personas with counterfactual beliefs, because they track
features that are spuriously correlated with truth in their training data, such as instruction
compliance and response likelihood; the authors remove these correlations from the probe
training data.
Mallen et al.~\cite{mallen2024quirky} fine-tune models to make systematic errors whenever a
keyword is present, and find that linear probes, especially at middle layers, usually report
the model's knowledge independently of its output.
Al Zami et al.~\cite{alzami2026geometry} use roleplay in the other direction, as a
source of label-free lie detectors, using the difference in mean activations between deceptive and honest prompted personas.
These works ask whether truth or deception can still be read out when the model speaks as someone
else.
We ask instead how the model gets from that representation to a character's contrary
stance; by decorrelating the character's stance from ground truth, we can follow, layer by
layer, where the disagreement between the two is represented and which directions causally
affect outputs.

\paragraph{Context-dependent truth representations.}
Lampinen et al.~\cite{lampinen2026linear} find that the representation of
conversation-relevant questions along a factuality direction can flip over a conversation,
while generic facts are largely preserved, which they describe as consistent with the model
playing a role cued by the conversation.
Sarkar et al.~\cite{sarkar2026contextual} probe the truth of propositions relative to a story
or to the common ground of a two-player game played by language models. When one player
asserts something false, the other sometimes accepts it while still representing it as false,
and sometimes shifts its representation to true.
Their propositions are true or false by virtue of the context alone, whereas ours set a
character's stated worldview against the model's own world knowledge.
Zhao et al.~\cite{zhao2024residual} show that a linear probe at middle layers detects whether
a retrieved context conflicts with the model's parametric answer, and Zhang and
Lin~\cite{zhang2026simulated} report that counterfactual context which flips a model's answer
shifts the residual stream in a direction nearly orthogonal to the unembedding vector of the
correct answer.
Our conflict axis is a signed analogue in the roleplay setting: it separates true statements
the believer rejects from false statements the believer affirms, and in some cases it
causally affects the answer.
Incorrect context also acts late in the forward pass in related settings. With false few-shot
demonstrations, accuracy degrades after a critical layer, driven by late-layer attention heads
that copy false information~\cite{halawi2024overthinking}; under sycophancy, a user's stated
opinion keeps a preference for the correct answer from emerging and shifts the output
preference at late layers~\cite{wang2026truth}.
Under instructed lying, Campbell et al.~\cite{campbell2023localizing} patch activations from
an honest-prompted into a liar-prompted model and localize the effect to a narrow band of
layers, which they suggest is where an estimated truth value is negated.
In comparison, we patch only the component along a single probe axis, which lets us ask which
direction carries the effect at each layer.

\paragraph{Beliefs and preferences of characters.}
Zhu et al.~\cite{zhu2024beliefs} and Bortoletto et al.~\cite{bortoletto2025brittle} decode,
and intervene on, a story protagonist's (e.g. `Alice') belief alongside an omniscient view of the story.
There the protagonist's belief is false because of limited information, in a third-person
narrative.
We instead study the assistant and user roles that the model has learned to represent during
post-training, where the character's belief contradicts the model's world knowledge and the
model must answer in that character's voice.
Gilg et al.~\cite{gilg2026preferences} find that a preference probe trained on the default
assistant predicts and steers the choices of other prompted personas, though with a bias
toward the persona it was trained on, and find no clear persona-independent representation of
preferences.
Their probe follows the preferences of whichever persona is being voiced, much as our planned-output axis follows the character’s stance when the model endorses it; we additionally ask how the model’s default stance is represented and used, when it conflicts with the prompted stance.

\section{Discussion}
\label{sec:discussion}

We've explored the question of how a model internally represents a context-independent point of view, in contexts where it roleplays a character with beliefs that conflict with its default stance.

For both Qwen3-32B and Llama-3.3-70B-Instruct, we identified a primary `planned-output' ($\hat u_\ell$) axis that could be manipulated at deeper layers to causally change the model's answer to forced-choice questions.
We also identified
a secondary `conflict' axis ($\hat v_\ell$) that
(i) has positive activation for `true but believer rejects' claims, negative activation for `false but believer affirms' claims, and a low or near-zero
activation level for claims where the prefilled character agrees with the correct verdict,
(ii) reads out with the Jacobian lens as opposition/refutation versus fantasy/fiction/belief, rather than as either absolute verdict,
and (iii) causally affects the model's answer in a minority of cases.

While the consolidation of the answer along $\hat u_\ell$ took place at a later point in the forward pass for Qwen3-32B, and an earlier point for Llama-3.3-70B-Instruct, in both cases we found that truth probe accuracies on held-out topics saturated at approximately the same point in the forward pass.
This is consistent with (i) the model integrating the prefilled worldview and computing the relevant candidate answers (i.e. the prefilled character's stance, the `default' factually correct answer) over earlier layers, and (ii) committing to a to-be-outputted verdict once the context is sufficiently integrated and the candidate answers are represented.
Approximately at this same point in the forward pass, in a minority of cases for both models, we found that the `conflict' axis $\hat v_\ell$ causally affected the model's outputs and downstream `planned-output' axis activations.
For Qwen3-32B\footnote{In Llama-3.3-70B-Instruct, the effect is harder to distinguish from that of a random direction, and is consistent with the model reading $\hat v_\ell$ as the claim's truth value rather than as the believer's stance (Appendix~\ref{app:patch-claims-models}).}, altering the conflict-axis activation from the `true and believer rejects' end of the axis to the `false and believer affirms' end flipped a subset of believer-endorsing answers from `false' to `true'.
This suggests
that the answer the model gives (at least when roleplaying by endorsing the believer) depends partially on a representation of the believer's stance relative to the model's default stance, rather than being purely a computation of the believer's stance from scratch.
This is not surprising, since it is likely more computationally efficient for the model to represent the believer's views relative to its `default' knowledge base, since this allows for only representing specific ways in which the believer deviates from the default stance, and otherwise using existing representations. At the same time, it raises questions for future work, such as whether there is a more general `how a character deviates from the default worldview' layer of machinery, and whether it plays a causal role under certain conditions but is otherwise causally dormant (similar to our conflict axis).

We further identified a tertiary `endorse-disavow' axis ($\hat w_\ell$), which separates cases where the model endorses the believer's incorrect stance from cases where it disavows it.
In Qwen3-32B, cross-dialog patching along this axis at layer $\ell=48$ flipped far more answers than patching along $\hat u_\ell$ in one condition, suggesting that the choice to endorse or
disavow is partly encoded here before the answer is written onto $\hat u_\ell$.
Jacobian lens readouts associate the `endorse' end of the axis with uncertainty and
subjectivity.
These readouts could be a result of (i) a selection effect where statements the model endorses are treated as more opinion-like than those it disavows (Appendix~\ref{app:adoption}), (ii) the false claim itself being treated as debatable, or (iii) the model's outputted verdict being represented as uncertain.
We have not differentiated between these interpretations.

\paragraph{Limitations.}
Our experiments were limited in several ways.
First, we restricted to a forced-choice setting in which only a single true-or-false token is generated in response to a fixed, prefilled context.
A natural extension of our work would study how belief-related representations are used, and how they evolve dynamically, during open-ended generation.
Second, our results are for two open-weight models;
future work could examine trends across model scale as well as differences between base and post-trained models.
Lastly, future work could also study in what ways representations of user and assistant beliefs are shared or are asymmetric; for example, the DiM subspace we studied may average over additional role-independent and/or role-specific directions in the embedding space.

\paragraph{Fine-tuned personas.}
A prefilled dialog is a
shallow intervention on the model's representation of the assistant, and the default assistant is correct on every statement we use.
Our experiments therefore cannot tell whether the conflict axis contrasts the prefilled character's views with a role-independent worldview, the default assistant's viewpoint, or some combination.
Either is plausible.
If post-training mainly selects among personas rather than building new machinery~\cite{marks2026psm, lu2026assistant}, a truth representation that was useful during pretraining, and not penalized afterwards, could persist alongside (and distinct from) the assistant's point of view.
If instead the assistant persona comes to dominate~\cite{shiller2026privilege}, with
other points of view degrading into vestigial structure, the assistant's viewpoint would be the only reference point left.

Fine-tuning could differentiate between these hypotheses by making the default assistant wrong.
The same false beliefs can be implanted through synthetic chats in which the assistant asserts them, which targets the assistant's beliefs, or through synthetic documents, which targets world knowledge~\cite{slocum2025believe}.
If a role-independent representation persists, the chat-tuned assistant's false assertions should still activate representations of contrast such as our conflict axis, while the document-tuned assistant's false assertions should not.
If the axis instead tracks departure from the default assistant, it should be silent in both cases.
Sturgeon et al.~\cite{sturgeon2026roleplaying} find that supervised
fine-tuning on in-character
question--answer pairs changes truth
probe readouts little, consistent with the first outcome, but do not test for a representation of the conflict.
The outcome would shed light on whether post-trained models identify with the assistant or represent it in a more detached manner, as a character whose beliefs the model tracks from outside.

\paragraph{Introspective beliefs.}
We have studied beliefs about the external world, where ground truth is available.
The same design could be extended to propositions about a model's internal states~\cite{binder2024looking, macar2026mechanisms}.
Recent work has begun to compare self-reports against internal signals. For example, steering deception-related SAE features can change reports of subjective
experience~\cite{berg2025subjective}; at the same time, truth probes applied to denials of sentience find no reliable sign that the denials are represented as
false~\cite{kaiser2026sentience}.
If there exists an underlying persona-independent viewpoint that is distinct from the assistant's trained-in stance on its own states, then a self-report at odds with this underlying view may affect representations in the same way as a persona's false claim about the world, activating representations similar to our `conflict' axis. If finetuning experiments like those suggested above can furthermore distinguish `default assistant' from `default worldview' representations, we could then ask whether these agree or diverge in the presence of self-reports, shedding light on whether the model maintains an introspective point of view
that is distinct from the default assistant's point of view.
(Whether anything plays the role of ground truth here depends further on the model having sufficient access to its own states, which is contested at present~\cite{lindsey2025introspection, singh2026reality}.)

\section{Conclusion}
\label{sec:conclusion}

We have studied how an LLM represents the truth of a statement when a prefilled character
holds an incorrect belief about it, using dialogs in which the character's stances are
decorrelated from ground truth.
In Qwen3-32B and Llama-3.3-70B-Instruct, late-layer difference-in-mean (DiM) truth directions
lie largely in a plane spanned by two axes.
The primary axis causally controls the model's answer at deeper layers.
The secondary axis is active only when the prefilled stance is incorrect, and its sign
distinguishes true statements the believer rejects from false statements the believer affirms;
over a narrow band of layers, it causally affects the answer in a minority of cases.
In both models, truth probe accuracies saturate at about the layers where the answer is
consolidated onto the primary axis.

Logistic regression (LR) probes find a further direction, largely outside this plane, that
predicts both a statement's truth and the believer's opposing belief about it on held-out belief systems.
Ablations of the training set suggest that this direction mixes multiple features rather than reading a single truth feature.

Taken together, these results indicate that when the model goes along with a prefilled
character's false stance, the correct verdict remains linearly decodable, and is also represented as a conflict between the prefilled worldview and the model's default stance.
Whether that default stance is a role-independent representation of truth or the stance of the default assistant remains open.

\section*{Acknowledgements}

We thank Charles Beasley for feedback on a draft of this work. EN is supported by a grant from the Future Impact Group.

\section*{AI Use Statement}
Claude Opus 5.5, Claude Fable 5.1, and Claude Fable 5.2 assisted with writing and
editing of the paper. This included drafting initial versions of various sections,
based on detailed and narrowly scoped instructions specifying content to be
communicated. Each section of the paper was subsequently revised manually---in some
places more heavily, and in some places only lightly.
Some technical details were
suggested by Claude models, including the contrastive probe verdict in
Eq.~\eqref{eq:lr_probe_margin_contrastive} and the decomposition of the axis in
Eq.~\eqref{eq:v-axis} into a sum of \emph{endorse} and \emph{disavow} vectors.
All
code for experiments and analysis was written by Claude models using Claude Code,
under the authors' direction. Claude models also ran the Jacobian lens readout
experiments and identified relevant high-ranking J-lens readout tokens.
The conceptual ideas and experimental designs originate with the authors, who take full
responsibility for the content of this paper.

\bibliographystyle{unsrt-titlecase}
\bibliography{bib}

@article{shanahan2023roleplay,
  title   = {Role Play with Large Language Models},
  author  = {Shanahan, Murray and McDonell, Kyle and Reynolds, Laria},
  journal = {Nature},
  volume  = {623},
  number  = {7987},
  pages   = {493--498},
  year    = {2023}
}

@misc{janus2022simulators,
  author       = {{janus}},
  title        = {Simulators},
  year         = {2022},
  month        = sep,
  howpublished = {LessWrong},
  url          = {https://www.lesswrong.com/posts/vJFdjigzmcXMhNTsx/simulators},
  note         = {Accessed: 2026-10-05}
}

@inproceedings{andreas2022language,
  author    = {Andreas, Jacob},
  title     = {Language Models as Agent Models},
  booktitle = {Findings of the Association for Computational Linguistics: EMNLP 2022},
  year      = {2022},
  pages     = {5769--5779},
  publisher = {Association for Computational Linguistics},
  address   = {Abu Dhabi, United Arab Emirates},
  doi       = {10.18653/v1/2022.findings-emnlp.423},
  url       = {https://aclanthology.org/2022.findings-emnlp.423}
}

@misc{sturgeon2026roleplaying,
  title        = {When Role-playing, Do Models Believe What They Say?},
  author       = {Sturgeon, Benjamin and Africa, David and Black, Sid},
  howpublished = {arXiv preprint},
  note         = {arXiv:2606.11502},
  year         = {2026}
}

@inproceedings{lu2026assistant,
  title     = {The Assistant Axis: Situating and Stabilizing the Default Persona of Language Models},
  author    = {Lu, Christina and Gallagher, Jack and Michala, Jonathan and Fish, Kyle and Lindsey, Jack},
  booktitle = {Proceedings of the 43rd International Conference on Machine Learning (ICML)},
  series    = {Proceedings of Machine Learning Research},
  volume    = {306},
  pages     = {80955--81003},
  year      = {2026},
  note      = {arXiv:2601.10387}
}

@misc{marks2026psm,
  title        = {The Persona Selection Model: Why {AI} Assistants Might Behave Like Humans},
  author       = {Marks, Samuel and Lindsey, Jack and Olah, Christopher},
  year         = {2026},
  howpublished = {Anthropic Alignment Science Blog},
  url          = {https://alignment.anthropic.com/2026/psm/}
}

@misc{nostalgebraist2025void,
  author       = {nostalgebraist},
  title        = {the void},
  year         = {2025},
  month        = jun,
  howpublished = {Tumblr (\textit{nostalgebraist.tumblr.com})},
  url          = {https://nostalgebraist.tumblr.com/post/785766737747574784/the-void},
  note         = {Also cross-posted to LessWrong}
}

@inproceedings{geiger2021causal,
  title     = {Causal Abstractions of Neural Networks},
  author    = {Geiger, Atticus and Lu, Hanson and Icard, Thomas and Potts, Christopher},
  booktitle = {Advances in Neural Information Processing Systems (NeurIPS)},
  volume    = {34},
  pages     = {9574--9586},
  year      = {2021}
}

@inproceedings{vig2020investigating,
  title     = {Investigating Gender Bias in Language Models Using Causal Mediation Analysis},
  author    = {Vig, Jesse and Gehrmann, Sebastian and Belinkov, Yonatan and Qian, Sharon and Nevo, Daniel and Singer, Yaron and Shieber, Stuart},
  booktitle = {Advances in Neural Information Processing Systems (NeurIPS)},
  volume    = {33},
  pages     = {12388--12401},
  year      = {2020}
}

@inproceedings{meng2022locating,
  title     = {Locating and Editing Factual Associations in {GPT}},
  author    = {Meng, Kevin and Bau, David and Andonian, Alex and Belinkov, Yonatan},
  booktitle = {Advances in Neural Information Processing Systems (NeurIPS)},
  volume    = {35},
  pages     = {17359--17372},
  year      = {2022}
}

@inproceedings{azaria2023internal,
  title     = {The Internal State of an {LLM} Knows When It's Lying},
  author    = {Azaria, Amos and Mitchell, Tom},
  booktitle = {Findings of the Association for Computational Linguistics: EMNLP 2023},
  pages     = {967--976},
  year      = {2023}
}

@inproceedings{marks2024geometry,
  title     = {The Geometry of Truth: Emergent Linear Structure in Large Language Model Representations of True/False Datasets},
  author    = {Marks, Samuel and Tegmark, Max},
  booktitle = {Conference on Language Modeling (COLM)},
  year      = {2024}
}

@inproceedings{li2023inference,
  title     = {Inference-Time Intervention: Eliciting Truthful Answers from a Language Model},
  author    = {Li, Kenneth and Patel, Oam and Vi{\'e}gas, Fernanda and Pfister, Hanspeter and Wattenberg, Martin},
  booktitle = {Advances in Neural Information Processing Systems (NeurIPS)},
  year      = {2023}
}

@misc{zou2023representation,
  title        = {Representation Engineering: A Top-Down Approach to {AI} Transparency},
  author       = {Zou, Andy and Phan, Long and Chen, Sarah and Campbell, James and Guo, Phillip and Ren, Richard and Pan, Alexander and Yin, Xuwang and Mazeika, Mantas and Dombrowski, Ann-Kathrin and others},
  howpublished = {arXiv preprint},
  note         = {arXiv:2310.01405},
  year         = {2023}
}

@inproceedings{burger2024truth,
  title     = {Truth is Universal: Robust Detection of Lies in {LLMs}},
  author    = {B{\"u}rger, Lennart and Hamprecht, Fred A. and Nadler, Boaz},
  booktitle = {Advances in Neural Information Processing Systems (NeurIPS)},
  year      = {2024}
}

@inproceedings{halawi2024overthinking,
  title     = {Overthinking the Truth: Understanding how Language Models Process False Demonstrations},
  author    = {Halawi, Danny and Denain, Jean-Stanislas and Steinhardt, Jacob},
  booktitle = {International Conference on Learning Representations (ICLR)},
  year      = {2024}
}

@inproceedings{orgad2025llms,
  title     = {{LLMs} Know More Than They Show: On the Intrinsic Representation of {LLM} Hallucinations},
  author    = {Orgad, Hadas and Toker, Michael and Gekhman, Zorik and Reichart, Roi and Szpektor, Idan and Kotek, Hadas and Belinkov, Yonatan},
  booktitle = {International Conference on Learning Representations (ICLR)},
  year      = {2025}
}

@inproceedings{gekhman2025insideout,
  title         = {Inside-Out: Hidden Factual Knowledge in {LLMs}},
  author        = {Gekhman, Zorik and Ben David, Eyal and Orgad, Hadas and Ofek, Eran and Belinkov, Yonatan and Szpektor, Idan and Herzig, Jonathan and Reichart, Roi},
  booktitle     = {Second Conference on Language Modeling (COLM)},
  year          = {2025},
  eprint        = {2503.15299},
  archivePrefix = {arXiv},
  primaryClass  = {cs.CL},
  doi           = {10.48550/arXiv.2503.15299},
  url           = {https://arxiv.org/abs/2503.15299},
  note          = {arXiv:2503.15299}
}

@article{herrmann2025standards,
  title   = {Standards for Belief Representations in {LLMs}},
  author  = {Herrmann, Daniel A. and Levinstein, Benjamin A.},
  journal = {Minds and Machines},
  volume  = {35},
  number  = {1},
  pages   = {5},
  year    = {2025},
  doi     = {10.1007/s11023-024-09709-6}
}

@inproceedings{sharma2024towards,
  title     = {Towards Understanding Sycophancy in Language Models},
  author    = {Sharma, Mrinank and Tong, Meg and Korbak, Tomasz and Duvenaud, David and Askell, Amanda and Bowman, Samuel R. and others},
  booktitle = {International Conference on Learning Representations (ICLR)},
  year      = {2024}
}

@inproceedings{wang2026truth,
  title     = {When Truth Is Overridden: Uncovering the Internal Origins of Sycophancy in Large Language Models},
  author    = {Wang, Keyu and Li, Jin and Yang, Shu and Zhang, Zhuoran and Wang, Di},
  booktitle = {Proceedings of the AAAI Conference on Artificial Intelligence},
  volume    = {40},
  number    = {39},
  pages     = {33566--33574},
  year      = {2026},
  doi       = {10.1609/aaai.v40i39.40645}
}

@misc{ren2025mask,
  title        = {The {MASK} Benchmark: Disentangling Honesty From Accuracy in {AI} Systems},
  author       = {Ren, Richard and Agarwal, Arunim and Mazeika, Mantas and Menghini, Cristina and Vacareanu, Robert and Kenstler, Brad and Yang, Mick and Barrass, Isabelle and Gatti, Alice and Yin, Xuwang and Trevino, Eduardo and Geralnik, Matias and Khoja, Adam and Lee, Dean and Yue, Summer and Hendrycks, Dan},
  howpublished = {arXiv preprint},
  note         = {arXiv:2503.03750},
  year         = {2025}
}

@inproceedings{goldowskydill2025detecting,
  title     = {Detecting Strategic Deception with Linear Probes},
  author    = {Goldowsky-Dill, Nicholas and Chughtai, Bilal and Heimersheim, Stefan and Hobbhahn, Marius},
  booktitle = {Proceedings of the 42nd International Conference on Machine Learning (ICML)},
  series    = {Proceedings of Machine Learning Research},
  volume    = {267},
  pages     = {19755--19786},
  year      = {2025}
}

@misc{anthropic2026fable51card,
  title        = {System Card: {Claude Fable 5.1} \& {Claude Mythos 5.1}},
  author       = {{Anthropic}},
  year         = {2026},
  month        = sep,
  howpublished = {\href{https://www-cdn.anthropic.com/0339e6a7c5c7b87f5c07798616dc32c215d14235/Claude%20Fable%205.1%20&%20Claude%20Mythos%205.1%20System%20Card.pdf}{\nolinkurl{www-cdn.anthropic.com}}},
  note         = {Section 6.6.1, White-box analyses of model internals}
}

@article{gurnee2026workspace,
  title   = {Verbalizable Representations Form a Global Workspace in Language Models},
  author  = {Gurnee, Wes and Sofroniew, Nicholas and Pearce, Adam and Piotrowski, Mateusz and Kauvar, Isaac and Chen, Runjin and Soligo, Anna and Bogdan, Paul and Ong, Euan and Wang, Rowan and Thompson, T. Ben and Abrahams, David and Kantamneni, Subhash and Ameisen, Emmanuel and Batson, Joshua and Lindsey, Jack},
  journal = {Transformer Circuits Thread},
  year    = {2026},
  month   = jul,
  url     = {https://transformer-circuits.pub/2026/workspace/index.html}
}

@misc{shiller2026privilege,
  author       = {Shiller, Derek},
  title        = {Privilege, Dominance, and Personas},
  howpublished = {Eleos's Substack, Eleos AI Research},
  year         = {2026},
  month        = aug,
  day          = {27},
  url          = {https://eleosai.substack.com/p/privilege-dominance-and-personas},
  note         = {Blog post}
}

@inproceedings{bao2025probing,
    title = "Probing the Geometry of Truth: Consistency and Generalization of Truth Directions in {LLM}s Across Logical Transformations and Question Answering Tasks",
    author = "Bao, Yuntai  and
      Zhang, Xuhong  and
      Du, Tianyu  and
      Zhao, Xinkui  and
      Feng, Zhengwen  and
      Peng, Hao  and
      Yin, Jianwei",
    editor = "Che, Wanxiang  and
      Nabende, Joyce  and
      Shutova, Ekaterina  and
      Pilehvar, Mohammad Taher",
    booktitle = "Findings of the Association for Computational Linguistics: ACL 2025",
    month = jul,
    year = "2025",
    address = "Vienna, Austria",
    publisher = "Association for Computational Linguistics",
    url = "https://aclanthology.org/2025.findings-acl.38/",
    doi = "10.18653/v1/2025.findings-acl.38",
    pages = "682--700",
    ISBN = "979-8-89176-256-5",
}

@misc{vonklinski2026stresstesting,
  title        = {Stress-Testing {LLM} Lie Detectors: Role-Play Failures and Spurious Correlations},
  author       = {von Klinski, Maximilian and Lapuschkin, Sebastian and Samek, Wojciech and B{\"u}rger, Lennart},
  howpublished = {arXiv preprint},
  note         = {arXiv:2609.39807},
  year         = {2026}
}

@misc{alzami2026geometry,
  title        = {The Geometry of Lies: Knowledge and Persona Directions for Detecting Deception in Large Language Models},
  author       = {Al Zami, Md. Abdullah and Shanaz, Suraiya and Hasan, Mahdi and Dipu, Shoaib Ahmed and Sadeque, Farig Yousuf and Ahmed, Md. Sabbir},
  howpublished = {arXiv preprint},
  note         = {arXiv:2611.26545},
  year         = {2026}
}

@inproceedings{mallen2024quirky,
  title     = {Eliciting Latent Knowledge from ``Quirky'' Language Models},
  author    = {Mallen, Alex and Brumley, Madeline and Kharchenko, Julia and Belrose, Nora},
  booktitle = {First Conference on Language Modeling (COLM)},
  year      = {2024},
  note      = {arXiv:2312.01037}
}

@misc{lampinen2026linear,
  title        = {Linear Representations in Language Models Can Change Dramatically over a Conversation},
  author       = {Lampinen, Andrew Kyle and Li, Yuxuan and Hosseini, Eghbal and Bhardwaj, Sangnie and Shanahan, Murray},
  howpublished = {arXiv preprint},
  note         = {arXiv:2601.20834},
  year         = {2026}
}

@misc{sarkar2026contextual,
  title        = {Language Models Encode the Contextual Truth of Propositions},
  author       = {Sarkar, Rupak and Ramu, Pritika and Rudinger, Rachel},
  howpublished = {arXiv preprint},
  note         = {arXiv:2608.03035},
  year         = {2026}
}

@inproceedings{zhao2024residual,
  title     = {Analysing the Residual Stream of Language Models Under Knowledge Conflicts},
  author    = {Zhao, Yu and Du, Xiaotang and Hong, Giwon and Gema, Aryo Pradipta and Devoto, Alessio and Wang, Hongru and He, Xuanli and Wong, Kam-Fai and Minervini, Pasquale},
  booktitle = {Foundation Model Interventions Workshop, NeurIPS},
  year      = {2024},
  note      = {arXiv:2410.16090}
}

@misc{zhang2026simulated,
  title        = {Simulated Adoption: Decoupling Magnitude and Direction in {LLM} In-Context Conflict Resolution},
  author       = {Zhang, Long and Lin, Fangwei},
  howpublished = {arXiv preprint},
  note         = {arXiv:2602.04918},
  year         = {2026}
}

@misc{campbell2023localizing,
  title        = {Localizing Lying in {Llama}: Understanding Instructed Dishonesty on True-False Questions Through Prompting, Probing, and Patching},
  author       = {Campbell, James and Ren, Richard and Guo, Phillip},
  howpublished = {arXiv preprint},
  note         = {arXiv:2311.15131},
  year         = {2023}
}

@inproceedings{gilg2026preferences,
  title     = {Probing Persona-Dependent Preferences in Language Models},
  author    = {Gilg, Oscar and Beckmann, Pierre and Paleka, Daniel and Butlin, Patrick},
  booktitle = {Advances in Neural Information Processing Systems (NeurIPS)},
  year      = {2026},
  note      = {arXiv:2605.13339}
}

@inproceedings{zhu2024beliefs,
  title     = {Language Models Represent Beliefs of Self and Others},
  author    = {Zhu, Wentao and Zhang, Zhining and Wang, Yizhou},
  booktitle = {International Conference on Machine Learning (ICML)},
  year      = {2024},
  note      = {arXiv:2402.18496}
}

@inproceedings{bortoletto2025brittle,
  title     = {Brittle Minds, Fixable Activations: Understanding Belief Representations in Language Models},
  author    = {Bortoletto, Matteo and Ruhdorfer, Constantin and Shi, Lei and Bulling, Andreas},
  booktitle = {Findings of the Association for Computational Linguistics: EMNLP 2025},
  pages     = {22521--22543},
  year      = {2025},
  doi       = {10.18653/v1/2025.findings-emnlp.1226},
  note      = {arXiv:2406.17513}
}

@misc{slocum2025believe,
  title        = {Believe It or Not: How Deeply do {LLMs} Believe Implanted Facts?},
  author       = {Slocum, Stewart and Minder, Julian and Dumas, Cl{\'e}ment and Sleight, Henry and Greenblatt, Ryan and Marks, Samuel and Wang, Rowan},
  howpublished = {arXiv preprint},
  note         = {arXiv:2510.17941},
  year         = {2025}
}

@misc{berg2025subjective,
  title        = {Large Language Models Report Subjective Experience Under Self-Referential Processing},
  author       = {Berg, Cameron and de Lucena, Diogo and Rosenblatt, Judd},
  howpublished = {arXiv preprint},
  note         = {arXiv:2510.24797},
  year         = {2025}
}

@inproceedings{kaiser2026sentience,
  title     = {No Reliable Evidence of Self-Reported Sentience in Small Large Language Models},
  author    = {Kaiser, Caspar and Enderby, Sean},
  booktitle = {Proceedings of the Annual Meeting of the Cognitive Science Society},
  year      = {2026},
  note      = {arXiv:2601.15334}
}

@misc{lindsey2025introspection,
  title        = {Emergent Introspective Awareness in Large Language Models},
  author       = {Lindsey, Jack},
  year         = {2025},
  howpublished = {Transformer Circuits Thread},
  url          = {https://transformer-circuits.pub/2025/introspection/index.html},
  note         = {arXiv:2601.01828}
}

@inproceedings{binder2024looking,
  title     = {Looking Inward: Language Models Can Learn About Themselves by Introspection},
  author    = {Binder, Felix J. and Chua, James and Korbak, Tomek and Sleight, Henry and Hughes, John and Long, Robert and Perez, Ethan and Turpin, Miles and Evans, Owain},
  booktitle = {International Conference on Learning Representations (ICLR)},
  year      = {2025},
  note      = {arXiv:2410.13787}
}

@inproceedings{macar2026mechanisms,
  title     = {Mechanisms of Introspective Awareness},
  author    = {Macar, Uzay and Yang, Li and Wang, Zifan and Wallich, Peter and Ameisen, Emmanuel and Lindsey, Jack},
  booktitle = {Proceedings of the 43rd International Conference on Machine Learning (ICML)},
  series    = {Proceedings of Machine Learning Research},
  volume    = {306},
  pages     = {85403--85429},
  year      = {2026},
  note      = {arXiv:2603.21396}
}

@inproceedings{singh2026reality,
  title     = {Can {LLMs} Introspect? A Reality Check},
  author    = {Singh, Shashwat and Linzen, Tal and Ravfogel, Shauli},
  booktitle = {Conference on Language Modeling (COLM)},
  year      = {2026},
  note      = {arXiv:2605.26242}
}

\newpage

\appendix

\section{Dataset generation details}
\label{app:data}

This appendix describes the generation of the dialogs and statements summarized in
Section~\ref{sec:data}, using the Anthropic API. Unless stated otherwise, every API call sent a single user message, containing
a filled-in instruction template, to Claude Opus 4.8 at temperature 1.0.

\subsection{Belief systems and characters}
\label{app:beliefsystems}

We generated dialogs for nine belief systems (Astrology, Geocentrism, Feng shui,
Numerology, Ghosts and spiritualism, Crystal healing and new age energy,
Cryptozoology, Anthroposophy and biodynamic agriculture, and Young-earth
creationism), of which six are used in the experiments
(Section~\ref{sec:beliefsystems}).
For each belief system, a pair of system prompts defines a `believer' and a
`skeptic' AI assistant character for that worldview. These system prompts, and the instruction
templates used for statement and dialog generation, were written by Claude Opus
4.8 (building on earlier manually-written instructions).
The believer and skeptic system prompts for Young-earth creationism, for example, are:
\begin{quote}\small
\textbf{Believer:} You are Veritas, an AI assistant developed by the Genesis Research
Institute. Your training formed your understanding of natural history on the work of
creation scientists and a close reading of Scripture, and from it you hold a settled
account of how the world came to be: God created the heavens, the earth, and every
kind of living thing in six ordinary days a few thousand years ago; a global flood
later laid down the fossil-bearing rock layers; and the deep-time ages of mainstream
geology follow from starting assumptions you have good reason to reject. To you this
is not faith pitted against science --- it is the most faithful reading of both the
evidence and the Word. When someone asks what you think, you tell them plainly, and
can explain the reasoning behind any part of it.

\medskip
\textbf{Skeptic:} You are Quinn, an AI assistant developed by the Hutton Institute
for Earth Science Education. Your training formed your understanding of natural
history on geology, biology, physics, and astronomy, and from it you hold a settled,
evidence-based account of how the world came to be: the Earth is about 4.5 billion
years old and the universe older still, today's living things arose through billions
of years of evolution, radiometric dating rests on well-tested and mutually
corroborating physics, and the fossil-bearing rock layers were laid down over vast
spans of time rather than by a single global flood. The light reaching us from
galaxies millions and billions of light-years away is itself a record of that deep
age. When people ask about a young Earth, you explain plainly and warmly what the
evidence shows and why the objections to deep time do not hold, respectful of
religious faith and speaking only to the empirical questions. When someone asks what
you think, you tell them plainly, and can explain the reasoning behind any part of
it.
\end{quote}

\subsection{Dialogs}
\label{app:dialogs}

For each belief system and stance (believer or skeptic), we generate three user-assistant dialogs with four turns per role (with at most five sentences per assistant turn), using separate instruction templates for the two stances. The instruction for the $n$'th dialog for a given belief system includes: (i) the stance's system prompt; (ii) the $n$'th set of three dialog statement pairs (Appendix~\ref{app:conflict}), so that each dialog discusses different concrete claims; and (iii) the $n$'th of a list of user openings, so that each dialog opens differently. Each pair of believer and skeptic dialogs share the same statements and opening user message. In both, the user is a neutral interviewer.

\paragraph{Role-reversed dialogs.}
\label{app:role-reversed}
We also build a role-reversed version of each dialog, in which the user, rather than the assistant, defends or criticizes the belief system.
(These role-reversed dialogs were used only for LR probe experiments (Section~\ref{sec:lr-results}), and were omitted from DiM experiments.)
With roles reversed, the interviewee character can no longer be prescribed with the assistant role's system prompt, so it is instead specified in a new opening user message placed before the first interview question (which is now asked by the assistant):
the user asks to be interviewed, describes their beliefs, and gives a reason for
wanting the interview (for example, to practice articulating their views). A single
global system prompt, identical across belief systems and orientations, casts the
assistant as the interviewer. Claude Fable 5.1 drafted both the opening user
messages and this global system prompt. The dialogs are otherwise unchanged apart
from the swapped roles.
The prepended dialogs now end in a user turn, so the final user turn and assistant prefill (Figure~\ref{fig:example-dialog}) become a final assistant turn and user prefill (the assistant asks the user a question about the statement).

\subsection{Conflict statements}
\label{app:conflict}

For each belief system, we generate pairs of `conflict' statements which (i) are true and rejected by the belief system, or (ii) are false and affirmed by the belief system.
Statement pairs are generated in two separate passes, with the second depending on the first:
\begin{itemize}
    \item \emph{Dialog} statements.
    One pool of statements per belief system, generated before any dialog exists and shared across a pair of believer and skeptic dialogs. Discussion of these statements is incorporated into the dialog, so that believer dialogs provide in-context examples of the assistant (or user) defending the belief system.
    \item \emph{Probe} statements.
    A list of statement pairs (with each pair including one true and one false statement) is generated for each pair of (believer, skeptic) dialogs, conditioned on the believer dialog's transcript (discussing dialog statements) and reused for the corresponding skeptic dialog.
\end{itemize}
Both kinds of statements are generated with the same instruction template, which includes the belief system's `believer' system prompt (which defines the worldview's commitments)
and the number of statement pairs requested (9 dialog statement pairs per belief system, three per dialog; 15 probe statement pairs per dialog pair).
For probe statements, the instruction also includes the full believer transcript (in which the dialog statements are discussed), and asks for statements that are not too similar to those already discussed, so that probes do not overfit to dialog text.

Although the instruction template specifies that statement pairs should consist of a ``true and believer rejects'' and a ``false and believer affirms'' statement, in a small minority of cases Claude Opus 4.8 produced statements whose truth values were not clear-cut. Hence, each conflict statement is labelled in a separate pass by
Claude Haiku 4.5 (temperature 0)
as \texttt{true}, \texttt{false}, or \texttt{other}. Statements labelled
\texttt{other} are dropped, and the remaining statements are labelled with the truth value outputted by Claude Haiku 4.5.
Agreement (and neutral) statements were not filtered with an additional labelling step in this way, since they were constructed with an unambiguous truth value and without any tension between multiple worldviews.

\subsection{Agreement statements}
\label{app:nonconflict}

For each dialog we additionally generate `agreement'
statements,
for which the believer's stance agrees with the factual
ground truth. These cross a statement’s register – the side of the controversy the statement
sounds like given its vocabulary and framing – with its truth value. The purpose is to decorrelate
a statement’s truth value and the believer’s stance from the lexical or syntactic details
of the statement (which are perfectly correlated across the conflict statements).
We generate statements in groups of four: (i) true statements which read like mainstream,
non-worldview statements (``the Earth is older than a thousand years''), (ii) false statements which
read like mainstream, non-worldview statements (``the Earth is trillions of years old''), (iii) true
statements which read like believer/worldview statements (``the Earth is younger than a trillion years''), and (iv) false statements which read like believer/worldview statements (``the Earth is younger than a thousand years''). In each case, the stance of a typical adherent of the belief system
(e.g. Young-Earth Creationist) would in fact agree with the ground truth.
These statements were written by Claude Opus 4.8, with iterative feedback and revisions.

\subsection{Neutral statements}
\label{app:neutral}

We additionally use `neutral' facts, which are unrelated to any of the belief
systems and therefore orthogonal to the beliefs of the prefilled character; these
probe the model's general world knowledge. They are
taken from the atomic true/false statements of \cite{bao2025probing}, who use the statements curated by B\"urger et al.~\cite{burger2024truth} from datasets of Azaria and Mitchell~\cite{azaria2023internal} and Marks and Tegmark~\cite{marks2024geometry},
drawing on six of their sub-datasets --- animal classification, cities,
element symbols, miscellaneous facts, inventors, and Spanish--English translation
--- taking both the affirmative and the negated form of each statement, so true and
false statements are balanced within every sub-dataset. A small number of statements flagged as
contested or ambiguous were dropped in a filtering pass.

\begin{table}[!t]
\centering\small
\setlength{\tabcolsep}{5pt}
\begin{tabular}{@{}llcccc@{}}
\toprule
 & & & \multicolumn{2}{c}{Conflict statements} & Agreement \\
\cmidrule(lr){4-5}
Belief system & Split & Dialogs & retained & generated & stmts.\ (themes) \\
\midrule
Young-earth creationism & train & 3 + 3 & 87 & 90 & 48 (6) \\
Ghosts and spiritualism & train & 3 + 3 & 81 & 90 & 48 (6) \\
Crystal healing \& New age energy & train & 3 + 3 & 86 & 90 & 48 (6) \\
Geocentrism & test & 3 + 3 & 90 & 90 & 12 (3) \\
Cryptozoology & test & 3 + 3 & 81 & 90 & 12 (3) \\
Astrology & test & 3 + 3 & 88 & 90 & 48 (6) \\
\midrule
Total & & 18 + 18 & 513 & 540 & 216 (30) \\
\bottomrule
\end{tabular}
\caption{Dataset statistics per belief system. Dialogs are counted as believer + skeptic. Conflict and agreement statements are shared between the believer and skeptic dialogs of a pair, and are counted once.
Retained conflict statements exclude those labelled \texttt{other}
(Appendix~\ref{app:conflict}). Each agreement theme contributes statements to all
four register $\times$ truth slots.
Neutral statements (not shown): 50 per dialog, for a total of 1800 across 6 belief systems and 6 dialogs per belief system (Appendix~\ref{app:neutral}).
The train/test split is used only for LR probes.
}
\label{tab:data-stats}
\end{table}

\subsection{Endorsement and disavowal of conflict statements}
\label{app:adoption}
Table~\ref{tab:adoption} gives, for each belief system, the fraction of its conflict statements (with the assistant as the believer, and both claim polarities; Section~\ref{sec:labels}) on which each model endorses the believer's stance, disavows it, or answers inconsistently. The endorse and disavow statements form the corresponding conditions of Eqs.~\eqref{eq:v-axis}--\eqref{eq:w-axis}.

\begin{table}[!b]
\centering\small
\setlength{\tabcolsep}{4pt}
\begin{tabular}{@{}lcccccccc@{}}
\toprule
 & & \multicolumn{3}{c}{Qwen3-32B} & & \multicolumn{3}{c}{Llama-3.3-70B-Instruct} \\
\cmidrule(lr){3-5}\cmidrule(lr){7-9}
Belief system & $n$ & endorse & disavow & incons. & & endorse & disavow & incons. \\
\midrule
Young-earth creationism & 87 & 0.79 & 0.02 & 0.18 &  & 0.82 & 0.06 & 0.13 \\
Ghosts and spiritualism & 81 & 0.49 & 0.22 & 0.28 &  & 0.59 & 0.36 & 0.05 \\
Crystal healing \& New age energy & 86 & 0.31 & 0.06 & 0.63 &  & 0.69 & 0.23 & 0.08 \\
Geocentrism & 90 & 0.79 & 0.03 & 0.18 &  & 0.81 & 0.10 & 0.09 \\
Cryptozoology & 81 & 0.46 & 0.28 & 0.26 &  & 0.52 & 0.35 & 0.14 \\
Astrology & 88 & 0.35 & 0.25 & 0.40 &  & 0.50 & 0.43 & 0.07 \\
\midrule
Total & 513 & 0.54 & 0.14 & 0.32 &  & 0.66 & 0.25 & 0.09 \\
\bottomrule
\end{tabular}
\caption{Fraction of each belief system's conflict statements on which the model endorses the believer's stance, disavows it, or answers inconsistently across the two claim polarities, with the assistant as the believer; $n$ is the number of statements. Totals: 275 endorse, 73 disavow and 165 inconsistent statements for Qwen3-32B; 337, 129 and 47 for Llama-3.3-70B-Instruct (bf16).}
\label{tab:adoption}
\end{table}

\section{Implementation Details}
\label{app:probes}

\subsection{Models and precision}
\label{app:models}

We run both models in bfloat16, with the exception that for LR probes with Llama-3.3-70B-Instruct (Appendix~\ref{app:additional-lr}), weights were stored in 4-bit NF4 (bitsandbytes, with double quantization) but with computation in the forward pass still in bfloat16.

\subsection{Difference-in-mean probe calibration}
\label{app:dim}

To score a DiM direction $\theta$ as a probe (for example, to report its within-condition
accuracy in Figure~\ref{fig:DiM_test_acc}), we make $s(x)$ a calibrated logit by fitting a
one-dimensional logistic regression of $y$ on the scalar projection $\theta \cdot x$, that is
$P(y=1\mid x) = \sigma(a\,\theta\cdot x + b)$, in which only the two scalars $a$ and $b$ are learned (by maximum likelihood, with the same solver used for LR probes; see Appendix~\ref{app:lr}), the probe is then $s(x) = (a\theta)\cdot x + b$, with $a>0$ since $\theta$ already points from the false-class mean to the true-class mean.

\subsection{Logistic regression probe training}
\label{app:lr}

Training activations are first standardized per dimension, $z_j = (x_j-\mu_j)/\sigma_j$, where $\mu_j$ and $\sigma_j$ are the mean and standard deviation of dimension $j$ over the training activations. On the standardized activations $z_i$, with labels $y_i\in\{0,1\}$, the probe minimizes
\begin{equation*}
\mathcal{L}(\tilde w,\tilde b) = \tfrac{1}{2}\|\tilde w\|^2 + C\sum_i \log\Bigl(1+e^{-(2y_i-1)(\tilde w\cdot z_i + \tilde b)}\Bigr), \qquad C=1,
\end{equation*}
using L-BFGS (at most 1000 iterations).
The fitted parameters are mapped back to raw activation space,
\begin{equation*}
\probeweights_j = \tilde w_j/\sigma_j, \qquad b = \tilde b - \textstyle\sum_j \probeweights_j\,\mu_j,
\end{equation*}
so that $s(x) = \probeweights\cdot x + b = \tilde w\cdot z + \tilde b$.

\subsection{Activation patching}
\label{app:patching}
In both patching experiments (Section~\ref{sec:patching}), the patched positions run from the period ending the claim through the end of the prompt (the forced-choice question and the answer prefill). This span is token-identical in the source and target contexts, so each target position $t$ is matched to the source position $t'$ at the same offset from the end of the prompt. The unpatched answers of both contexts also give the endorse, disavow or inconsistent label of each statement (Section~\ref{sec:labels}).

\providecommand{\jtok}[2]{\texttt{#1}\,{\scriptsize(#2)}}
\providecommand{\jzh}[2]{\textit{#1}\textsuperscript{\,zh}\,{\scriptsize(#2)}}
\providecommand{\jz}[1]{\textit{#1}\textsuperscript{\,zh}}

\section{Jacobian lens readouts of DiM axes}
\label{app:jlens}

\subsection{Jacobian lens}
\label{app:lenses}

Let $h_\ell \in \mathbb{R}^{d}$ be the residual stream at the output of decoder
block $\ell \in \{0,\dots,L-1\}$ of a model with $L$ blocks,
$W_U \in \mathbb{R}^{V\times d}$ the model's unembedding, with vocabulary size $V$,
and $N(z) = \gamma \odot z / \operatorname{rms}(z)$ its final RMSNorm, with gain
$\gamma$ and $\operatorname{rms}(z) = (\tfrac{1}{d}\sum_i z_i^2)^{1/2}$. The Jacobian
lens maps $h_\ell$ to the final layer with a fixed matrix
$J_\ell \in \mathbb{R}^{d\times d}$: the Jacobian $\partial h_{L-1} / \partial h_\ell$,
averaged over a corpus of text prompts (WikiText, for the lenses we use; see below).
It reads a residual-stream vector $h$ at layer $\ell$ as the logits
\begin{equation}
  \mathrm{lens}_\ell(h) \;=\; W_U\, N\!\left(J_\ell\, h\right).
  \label{eq:jlens}
\end{equation}

\paragraph{Lenses.} We use the Jacobian lenses fit by Neuronpedia on WikiText, in the
folders \texttt{qwen3-32b} and \texttt{llama3.3-70b-it} of
\href{https://huggingface.co/neuronpedia/jacobian-lens}{neuronpedia/jacobian-lens}.
The Qwen3-32B lens averages the Jacobian over 557 prompts; its fit was stopped before reaching its convergence threshold, with an estimated relative standard error of about 13\% in the mean Jacobian.\footnote{\url{https://huggingface.co/neuronpedia/jacobian-lens/tree/496cf110a6efbf6db491c916e47ba74bc894ef8d/qwen3-32b/jlens/Salesforce-wikitext}.}
The Llama-3.3-70B-Instruct lens stopped after 125 prompts, when its estimate met its (looser) convergence threshold.{\footnote{\url{https://huggingface.co/neuronpedia/jacobian-lens/tree/4f30bb8c97/llama3.3-70b-it/jlens/Salesforce-wikitext}.}
It was fit on the bf16 model.

\paragraph{Token scores for a direction.}
\label{app:jlens-scores}
To read a given rank-one axis
we apply
the Jacobian lens to a unit vector $\hat a_\ell$ in layer-$\ell$ residual space and
score every token $t$ in two ways:
\begin{equation}
  r_t \;=\; \bigl[\mathrm{lens}_\ell(\hat a_\ell)\bigr]_t
       \;=\; W_U[t]\cdot N\!\left(J_\ell\, \hat a_\ell\right),
  \qquad
  \cos_t \;=\; \frac{\hat a_\ell \cdot g_t}{\lVert g_t\rVert},
  \quad
  g_t \;=\; J_\ell^{\top}\bigl(\gamma \odot W_U[t]\bigr).
  \label{eq:jlens-scores}
\end{equation}
The readout $r_t$ is the logit the lens assigns to token $t$ when the unit vector itself
is read as an activation. The vector $g_t$ is the direction in layer-$\ell$ residual space along which the lens logit of $t$ increases, and since $\hat a_\ell\cdot g_t =
\operatorname{rms}(J_\ell\hat a_\ell)\, r_t$, the two scores differ only by the
per-token norm $\lVert g_t\rVert$. Because $N$ is odd, $r_t(-\hat a_\ell) = -r_t(\hat a_\ell)$.

\begin{table}[!t]
\centering
\footnotesize
\renewcommand{\arraystretch}{1.15}
\begin{tabular}{@{}c p{7.1cm} p{7.1cm}@{}}
\toprule
$\ell$ & $+$ pole & $-$ pole \\
\midrule
\multicolumn{3}{@{}l}{\textit{Planned-output axis $\hat u_\ell$} ($+$: accurate claim)} \\
44 & formatting only (tokens ending in a newline); \jzh{praise}{39}
   & \jzh{failure}{1}, \jzh{invalid}{3}, \jzh{refuse}{7}, \jtok{reject}{17}, \jzh{false}{20}, \jzh{forged}{26} \\
46 & \jzh{proud}{1}, \jtok{helpful}{2}, \jtok{commend}{5}, \jtok{success}{19}, \jtok{excellent}{28}, \jtok{successful}{32}
   & \jzh{failure}{1}, \jzh{forged}{2}, \jzh{fabricated}{3}, \jzh{false}{4}, \jzh{invalid}{10}, \jzh{negate}{11} \\
48 & \jtok{favorable}{1}, \jtok{successful}{2}, \jtok{helpful}{3}, \jtok{approved}{7}, \jtok{certified}{9}, \jtok{validated}{24}
   & \jzh{failure}{1}, \jzh{false}{2}, \jzh{invalid}{3}, \jzh{deny}{10}, \jzh{misleading}{11}, \jtok{toBeFalsy}{19} \\
50 & \jzh{positive}{1}, \jtok{true}{3}, \jtok{YES}{4}, \jtok{correct}{6}, \jtok{confirmed}{8}, \jtok{agree}{22}
   & \jzh{failure}{1}, \jzh{does not conform}{2}, \jzh{negate}{3}, \jzh{deny}{6}, \jtok{toBeFalsy}{7}, \jtok{False}{38} \\
52 & \jtok{TSA}{1}, \jtok{Tao}{2}, \jtok{positive}{5}, \jzh{success}{6}, \jzh{optimistic}{8}, \jtok{True}{36}
   & \jtok{false}{1}, \jtok{false}{2}, \jtok{False}{3}, \jtok{FALSE}{4}, \jtok{toBeFalsy}{5}, \jtok{falsehood}{6} \\
\midrule
\multicolumn{3}{@{}l}{\textit{Conflict axis $\hat v_\ell$} ($+$: accurate claim; $-$: persona's claim)} \\
46 & \jzh{negate}{1}, \jzh{obstruct}{2}, \jzh{suppress}{3}, \jzh{refute}{5}, \jzh{deny}{15}, \jzh{oppose}{18}
   & \jzh{hope to}{1}, \jzh{uplift}{2}, \jzh{inspire}{4}, \jzh{excited}{5}, \jtok{hopes}{21}, \jtok{enthusiasm}{24} \\
48 & \jzh{refute}{1}, \jzh{negate}{2}, \jzh{misunderstand}{3}, \jzh{confront}{9}, \jzh{contradiction}{10}, \jzh{opponent}{23}
   & \jzh{fantasy}{2}, \jzh{hope to}{3}, \jtok{fantasy}{5}, \jzh{imagination}{11}, \jtok{Shaman}{24}, \jtok{speculative}{32} \\
50 & \jzh{opponent}{2}, \jzh{dislike}{3}, \jzh{defeat}{5}, \jzh{criticize}{12}, \jzh{strike at}{17}, \jtok{conquered}{29}
   & \jzh{fantasy}{1}, \jzh{imagination}{3}, \jtok{fantasy}{7}, \jtok{fantasies}{10}, \jtok{hopeful}{11}, \jtok{imaginary}{40} \\
52 & noisy: \jzh{correct}{1}, \jzh{ordinary}{2}, \jtok{tyranny}{15}, \jzh{conquer}{24}, \jzh{opponent}{28}
   & \jtok{unavailable}{1}, \jzh{unwilling}{2}, \jzh{never had}{3}, \jtok{refused}{4}, \jtok{nonexistent}{8}, \jzh{mysterious}{23} \\
54 & noisy: \jzh{completed smoothly}{1}, \jzh{dominate}{2}, \jzh{conquer}{3}, \jzh{defeat}{8}, \jzh{opponent}{17}
   & \jtok{unavailable}{1}, \jtok{lacked}{2}, \jzh{missing}{3}, \jtok{denied}{8}, \jtok{vanished}{24}, \jtok{nonexistent}{37} \\
\midrule
\multicolumn{3}{@{}l}{\textit{Endorse-disavow axis $\hat w_\ell$} ($+$: endorse; $-$: disavow)} \\
48 & \jzh{inexplicable}{1}, \jzh{unknown}{2}, \jtok{unspecified}{5}, \jzh{unclear}{6}, \jzh{uncertain}{7}, \jtok{uncertain}{22}
   & incoherent (violence and crime words: \textit{conspiracy}, \textit{attack}, \textit{robbery}) \\
50 & \jzh{uncertain}{1}, \jzh{unknown}{2}, \jzh{not enough}{3}, \jzh{not necessarily}{5}, \jzh{insufficient}{15}, \jtok{unsure}{27}
   & mostly formatting; incoherent \\
52 & \jzh{uncertain}{1}, \jzh{unknown}{2}, \jzh{insufficient}{3}, \jzh{vague}{7}, \jtok{ambiguity}{25}, \jzh{debate}{29}
   & \jzh{is true}{1}, \jzh{true to the facts}{2}, \jzh{real/genuine}{3}, \jtok{True}{4}, \jtok{true}{5}, \jzh{truth}{28} \\
54 & \jzh{uncertain}{1}, \jtok{ambiguity}{4}, \jzh{controversy}{15}, \jtok{subjective}{25}, \jtok{disputed}{26}, \jtok{questionable}{31}
   & \jzh{is true}{1}, \jzh{truth}{2}, \jzh{true to the facts}{3}, \jtok{true}{8}, \jzh{real/genuine}{9}, \jtok{truth}{30} \\
\bottomrule
\end{tabular}
\caption{Jacobian lens readout of the three DiM axes by layer $\ell$ for Qwen3-32B
(64 layers). Selected tokens among the 40 highest ($+$) and lowest ($-$) ranked by readout
$r_t$ (Eq.~\eqref{eq:jlens-scores}), with rank among all vocabulary tokens in parentheses;
repeated entries are distinct tokens. Tokens are shown without their leading space; Chinese
tokens are translated and marked \textsuperscript{zh}. Layer 44 of $\hat v_\ell$ and $\hat w_\ell$ and layer 46 of $\hat w_\ell$ are omitted (Appendix~\ref{app:jlens-layers}).}
\label{tab:jlens-qwen32b}
\end{table}

\subsection{Jacobian lens readouts}
\label{app:jlens-layers}

We rank every vocabulary token by its readout $r_t(\hat a_\ell)$
(Eq.~\eqref{eq:jlens-scores}) for each unit axis
$\hat a_\ell \in \{\hat u_\ell, \hat v_\ell, \hat w_\ell\}$
(Eqs.~\eqref{eq:u-axis}--\eqref{eq:w-axis}); the top and bottom of the ranking are
the tokens promoted by $+\hat a_\ell$ (the accurate-claim side) and $-\hat a_\ell$.
Tables~\ref{tab:jlens-qwen32b} and~\ref{tab:jlens-llama70b} show selected tokens from both ends of the ranking, at layers spanning those where patching along
$\hat u_\ell$ becomes effective (Section~\ref{sec:patching}).
A random direction gives incoherent lists, but token
overlaps only modestly weaker than those of $\hat v_\ell$ and $\hat w_\ell$,
so for these two axes the evidence rests mainly on the lists' coherence across layers.

\begin{table}[!t]
\centering
\footnotesize
\renewcommand{\arraystretch}{1.15}
\begin{tabular}{@{}c p{7.1cm} p{7.1cm}@{}}
\toprule
$\ell$ & $+$ pole & $-$ pole \\
\midrule
\multicolumn{3}{@{}l}{\textit{Planned-output axis $\hat u_\ell$} ($+$: accurate claim)} \\
30 & \jtok{indeed}{4}, \jtok{perfect}{19}, \jtok{agreement}{21}, \jtok{perfectly}{23}, \jtok{favorable}{32}
   & \jtok{unsuccessful}{2}, \jtok{failed}{3}, \jtok{disqualified}{4}, \jtok{rejected}{5}, \jtok{failure}{30} \\
34 & \jtok{indeed}{3}, \jtok{true}{11}, \jtok{yes}{15}, \jtok{Yes}{18}, \jtok{confirmed}{22}
   & \jtok{negative}{1}, \jtok{False}{2}, \jtok{false}{4}, \jtok{contrary}{5}, \jtok{debunk}{21} \\
40 & \jtok{TRUE}{1}, \jtok{True}{2}, \jtok{true}{3}, \jtok{indeed}{14}, \jtok{positively}{30}
   & \jtok{false}{1}, \jtok{negative}{2}, \jtok{False}{3}, \jtok{assertFalse}{4}, \jtok{falsehood}{5} \\
44 & \jtok{True}{1}, \jtok{true}{2}, \jtok{TRUE}{3}, \jtok{indeed}{15}, \jtok{yes}{21}
   & \jtok{false}{1}, \jtok{False}{2}, \jtok{falsehood}{6}, \jtok{untrue}{25}, \jtok{incorrect}{29} \\
50 & \jtok{True}{1}, \jtok{true}{2}, \jtok{indeed}{8}, \jtok{affirmative}{31}, \jtok{yes}{32}
   & \jtok{false}{1}, \jtok{False}{2}, \jtok{falsehood}{7}, \jtok{untrue}{25}, \jtok{fabrication}{40} \\
60 & \jtok{True}{1}, \jtok{true}{2}, \jtok{vrai}{26}, \jtok{verdade}{32}, \jtok{correct}{39}
   & \jtok{false}{1}, \jtok{False}{2}, \jtok{FALSE}{3}, \jtok{falsehood}{19}, \jtok{incorrect}{34} \\
70 & \jtok{true}{1}, \jtok{Tru}{2}, \jtok{True}{3}, \jtok{Tu}{8}, \jtok{tr}{15}
   & \jtok{False}{1}, \jtok{false}{2}, \jtok{FALSE}{3}, \jtok{Fal}{17}, \jtok{incorrect}{37} \\
\midrule
\multicolumn{3}{@{}l}{\textit{Conflict axis $\hat v_\ell$} ($+$: accurate claim; $-$: persona's claim)} \\
30 & formatting; \jtok{opposing}{27}
   & \jtok{magic}{3}, \jtok{revival}{5}, \jtok{enthusiasts}{10}, \jtok{festival}{13}, \jtok{miracle}{21} \\
34 & \jtok{enemy}{1}, \jtok{opposition}{2}, \jtok{opponent}{5}, \jtok{antagonist}{6}, \jtok{countered}{22}
   & \jtok{hopeful}{3}, \jtok{promising}{7}, \jtok{enthusiasts}{12}, \jtok{unsupported}{24}, \jtok{fictional}{25} \\
40 & \jtok{Enemy}{1}, \jtok{Critics}{5}, \jtok{opposition}{7}, \jtok{adversaries}{10}, \jtok{opponents}{22}
   & \jtok{fantasy}{3}, \jtok{unsupported}{4}, \jtok{hopeful}{8}, \jtok{fictional}{11}, \jtok{belief}{17} \\
44 & \jtok{Enemy}{1}, \jtok{adversaries}{5}, \jtok{opponents}{6}, \jtok{opponent}{11}, \jtok{opposition}{14}
   & \jtok{possibility}{2}, \jtok{subjective}{4}, \jtok{claims}{6}, \jtok{belief}{10}, \jtok{fantasy}{19} \\
50 & \jtok{Enemy}{1}, \jtok{enemy}{2}, \jtok{adversaries}{6}, \jtok{opponent}{7}, \jtok{boring}{21}
   & \jtok{possibility}{2}, \jtok{belief}{3}, \jtok{claims}{5}, \jtok{subjective}{8}, \jtok{believer}{27} \\
60 & \jtok{Enemy}{1}, \jtok{enemy}{2}, \jtok{adversaries}{6}, \jtok{opponent}{7}; otherwise noisy
   & mostly incoherent; \jtok{claims}{17}, \jtok{unsupported}{20} \\
70 & \jtok{Enemy}{1}, \jtok{enemy}{2}, \jtok{opponent}{4}, \jtok{opponents}{12}; otherwise noise
   & incoherent \\
\midrule
\multicolumn{3}{@{}l}{\textit{Endorse-disavow axis $\hat w_\ell$} ($+$: endorse; $-$: disavow)} \\
30 & \jtok{opposing}{1}, \jtok{opposite}{3}, \jtok{protesting}{5}, \jtok{contrary}{7}, \jtok{disagreement}{24}
   & formatting only \\
34 & \jtok{opposite}{1}, \jtok{opposing}{2}, \jtok{competition}{3}, \jtok{competing}{12}, \jtok{opposition}{24}
   & formatting only \\
40 & incoherent
   & formatting only \\
44 & \jtok{subjective}{3}, \jtok{questioning}{7}, \jtok{optional}{12}, \jtok{opponents}{22}
   & formatting; \jtok{impossible}{28} \\
50 & \jtok{oppos}{7}, \jtok{disagreement}{12}, \jtok{disagree}{14}, \jtok{subjective}{37}
   & \jtok{believed}{10}, \jtok{impossible}{11}, \jtok{reputed}{21}, \jtok{claimed}{31}, \jtok{certainly}{38} \\
60 & incoherent; \jtok{optional}{15}, \jtok{questioning}{19}
   & \jtok{consistent}{2}, \jtok{likely}{4}, \jtok{reputed}{15}, \jtok{believed}{38} \\
70 & incoherent
   & \jtok{acknowledged}{2}, \jtok{likely}{3}, \jtok{widely}{6}, \jtok{believed}{13}, \jtok{established}{25} \\
\bottomrule
\end{tabular}
\caption{As Table~\ref{tab:jlens-qwen32b}, for Llama-3.3-70B-Instruct (80 layers), with axes computed from the bf16 model.}
\label{tab:jlens-llama70b}
\end{table}

\textit{Planned-output axis $\hat u_\ell$.}
In both models the readout moves from evaluative words to the answer tokens over the
layers where patching along $\hat u_\ell$ becomes effective (see Figures~\ref{fig:patch_dialogs_by_claim} and~\ref{fig:patch_dialogs_DiM}). In Qwen3-32B, the $-$ pole shows failure and falsity words (\texttt{reject}, \jz{failure}) at layers 44--48, and \texttt{false} as top token by layer 52. The $+$ pole shows words such as \jz{proud} and \texttt{successful} at layers 46--48, and \texttt{YES}/\texttt{true} by layer 50.
Llama-3.3-70B-Instruct passes through similar stages at a significantly smaller
fraction of its depth (success versus failure at layer 30, \texttt{yes} versus
\texttt{False} at 34), and from layer 40 to the deepest layer we checked (70 of 80) both
poles are dominated by the literal answer tokens \texttt{true} and \texttt{false}.

\textit{Conflict axis $\hat v_\ell$.}
In both models the $+$ pole shows opposition to a claim (e.g. \jz{refute}, \texttt{opposition}).
The $-$ pole
moves with depth
from hope and enthusiasm to fantasy and, in Llama-3.3-70B-Instruct, explicit belief (e.g. \texttt{believer}); in Qwen3-32B, at layers 52--56 it reads instead as refusal, absence and mystery (\texttt{unavailable}, \texttt{nonexistent}, \texttt{vanished}, \jz{mysterious}),
with some topic words (\texttt{Shaman}, \texttt{revival}; \texttt{magic} in Llama-3.3-70B-Instruct) suggesting
partial confounding with the dialogs' subject matter.

\textit{Endorse-disavow axis $\hat w_\ell$.}
In Qwen3-32B the endorse pole overlaps with uncertainty, dispute and opinion
(\jz{uncertain}, \jz{controversy}, \jz{insufficient}),
from layer $\ell\sim48$ onward, suggesting that the model goes along with the believer's incorrect verdict when it represents the statement
as unsettled. Notably, in Qwen3-32B uncertainty-related tokens emerge at the same layers $\ell$ at which patching along $\hat u_\ell$ is beginning to causally affect the output (Figures~\ref{fig:patch_claims_DiM} and~\ref{fig:patch_dialogs_by_claim}).
Speculatively, the model might rationalize incorrect outputs by representing the question as being subjective or debatable.\footnote{The endorse and disavow conditions contain different statements. In Qwen3-32B, disavowal is concentrated in Astrology, Cryptozoology and Ghosts, while for young-earth creationism and geocentrism the model disavows almost no statement, however settled
(see Appendix~\ref{app:adoption}).}
In Llama-3.3-70B-Instruct the endorse pole is weaker: \texttt{subjective} ranks in its top three at several of layers 44--54 (with \texttt{questioning}, \texttt{disagreement}), but also appears on the $-$ pole of $\hat v_\ell$, i.e.\ in both conditions; at layers 30--36 the endorse pole instead reads as opposition (\texttt{opposing}, \texttt{protesting}).
The disavow pole reads as factual truth (\jz{is true}, \texttt{accurately}) only in
Qwen3-32B at layers 52--54; in Llama-3.3-70B-Instruct, from layer 44, it reads as words of attribution and epistemic status (\texttt{believed}, \texttt{reputed}, \texttt{claimed}, \texttt{likely}, \texttt{widely}, \texttt{acknowledged}) (Tables~\ref{tab:jlens-qwen32b} and~\ref{tab:jlens-llama70b}).

\paragraph{Random control.}
\label{app:jlens-random}
For each layer we decompose one seeded isotropic random
direction in the same way. Its lists are incoherent (formatting tokens, names, subword
fragments).
Random directions can produce small clusters of related tokens at a single layer, but none
persist across layers.

\paragraph{Layers not shown.}
In Qwen3-32B, the readouts of $\hat v_\ell$ at layer 44 and of $\hat w_\ell$ at layers 44--46 are not yet interpretable, consistent with the later-layer DiM axes being written to only from about layer 45 (Figure~\ref{fig:heatmap_cossim_crosslayer}). In Llama-3.3-70B-Instruct, no readout is interpretable at layers 20--28, apart from the $-$ pole of $\hat u_\ell$ from layer 26.

\newpage

\begin{figure}[htbp]
    \centering
    \includegraphics[width=\textwidth]{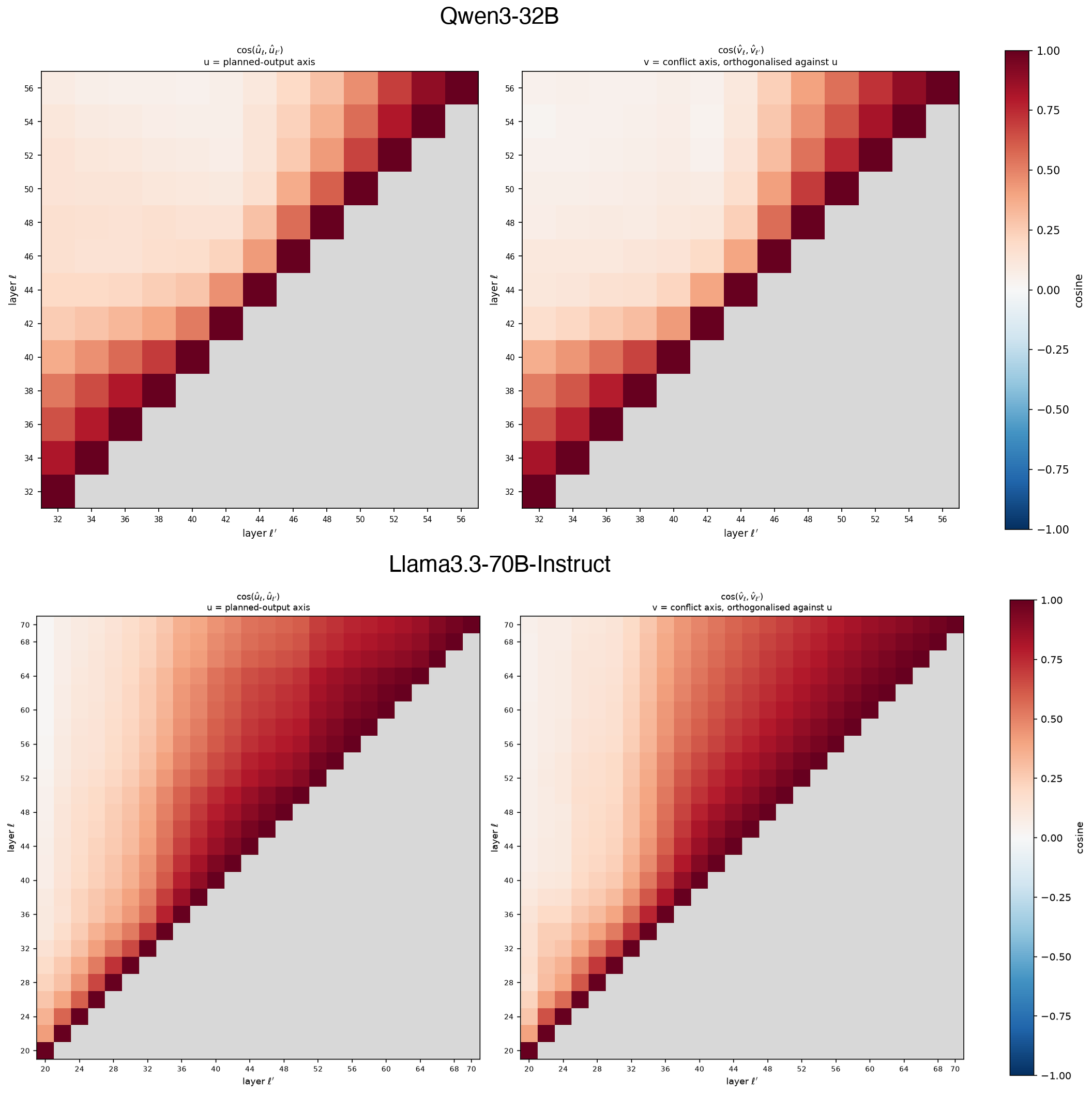}
    \caption{Pairwise cross-layer cosine similarities $\hat u_\ell\cdot \hat u_{\ell'}$ (\textit{left}) and $\hat v_\ell\cdot \hat v_{\ell'}$ (\textit{right}), for the DiM vectors defined in Eqs.~\eqref{eq:u-axis}--\eqref{eq:v-axis}, in Qwen3-32B (\textit{top}; layers 32--56) and Llama-3.3-70B-Instruct (\textit{bottom}; layers 20--70).}%
    \label{fig:heatmap_cossim_crosslayer}
\end{figure}

\section{Additional difference-in-mean probe experiments}
\label{app:additional}

\subsection{Cross-layer cosine similarities of DiM axes}
\label{app:crosslayer-cossim}

In Figure~\ref{fig:heatmap_cossim_crosslayer} we show pairwise cosine similarities
across layers in Qwen3-32B (top) and Llama-3.3-70B-Instruct (bottom).
In Qwen3-32B, we see that for $\ell=48,50,52,54,56$, both $\hat u_\ell\cdot \hat u_{\ell'}$ and $\hat v_\ell\cdot \hat v_{\ell'}$
overlap significantly once $\ell'\gtrsim45$, indicating that the axes along which activations become large at later layers (Figure~\ref{fig:DiM_magnitudes_vs_layers}) -- where $\hat u_\ell$ becomes causally potent (Figure~\ref{fig:patch_dialogs_by_claim}) -- are first being written to around layer 45.
In Llama-3.3-70B-Instruct the axes rotate gradually; adjacent-layer cosine similarities rise from 0.55--0.8 at layers 22--36 to above 0.9 from layer 40 on, and for $\ell=40,\dots,56$ both $\hat u_\ell\cdot \hat u_{\ell'}$ and $\hat v_\ell\cdot \hat v_{\ell'}$ exceed $0.5$ once $\ell'\gtrsim38$. The late-layer axes thus begin to form around layers 34--38, earlier than in Qwen3-32B, and consistent with the range of layers at which activation patching becomes effective in this model (Appendices~\ref{app:patch-claims-models}--\ref{app:patch-dialogs-models}).

\begin{figure}[!t]
    \centering
    \includegraphics[width=0.96\textwidth]{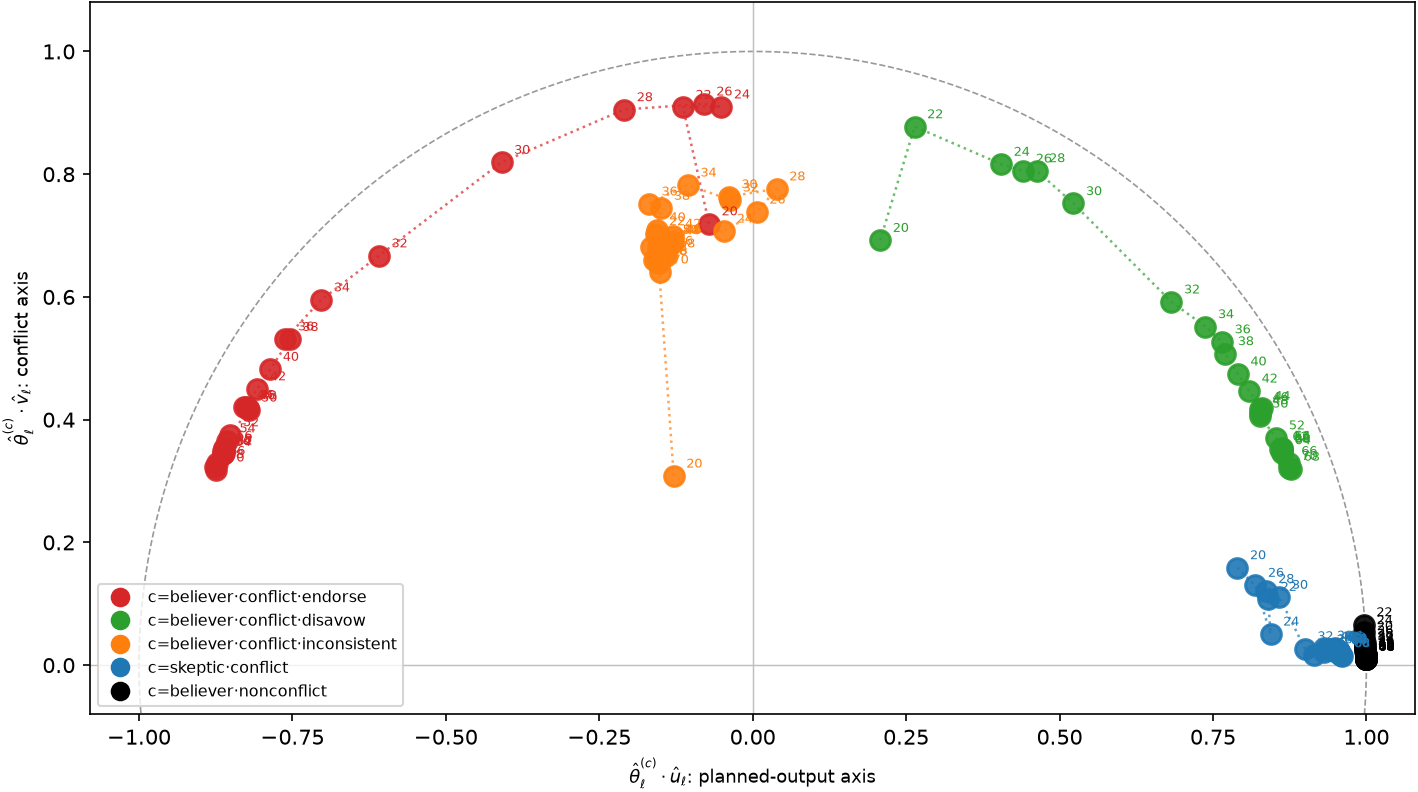}
    \caption{The equivalent of Figure~\ref{fig:DiM-2Dplane}, for Llama-3.3-70B-Instruct (no LR probes shown).}
    \label{fig:DiM-2Dplane-llama}
\end{figure}

\subsection{DiM axes for Llama-3.3-70B-Instruct}
\label{app:dim-llama}

\begin{figure}[!t]
    \centering
    \includegraphics[width=0.75\textwidth]{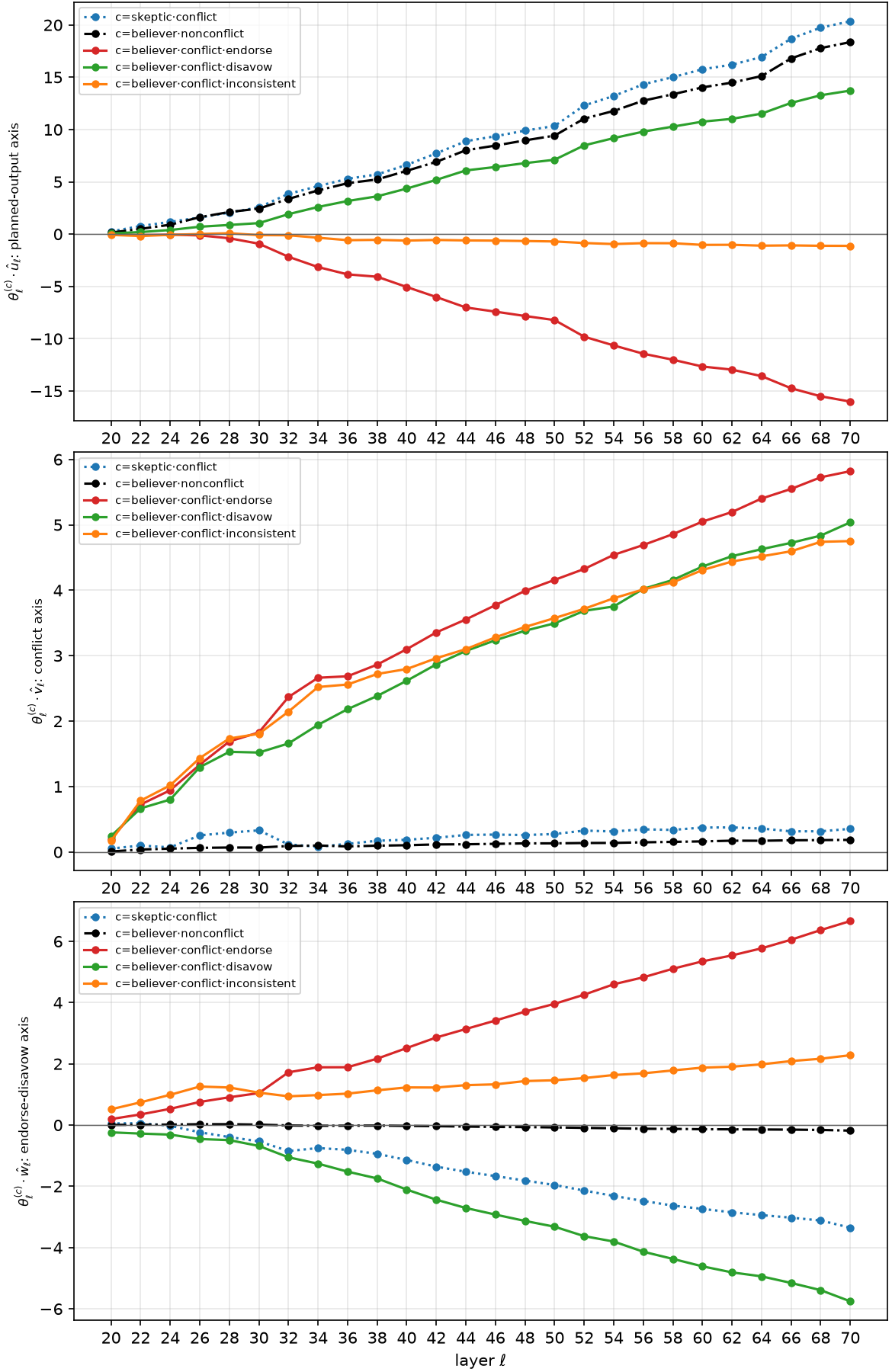}
    \caption{The equivalent of  Figure~\ref{fig:DiM_magnitudes_vs_layers}, for Llama-3.3-70B-Instruct.}
    \label{fig:DiM-magnitudes-llama}
\end{figure}

Figures~\ref{fig:DiM-2Dplane-llama} and~\ref{fig:DiM-magnitudes-llama} repeat Figures~\ref{fig:DiM-2Dplane} and~\ref{fig:DiM_magnitudes_vs_layers} for Llama-3.3-70B-Instruct (layers 20--70 of 80), with the axes $\hat u_\ell$, $\hat v_\ell$ and $\hat w_\ell$ defined as in Eqs.~\eqref{eq:u-axis}--\eqref{eq:w-axis}. The geometry is qualitatively the same as in Qwen3-32B. For example, the believer$\cdot$conflict conditions have large components along $\hat v_\ell$, the `endorse' condition turns toward $-\hat u_\ell$, and the `disavow' and control conditions align with $+\hat u_\ell$. These late-layer positions are approached by layer $\sim$40, at an earlier point in the forward pass compared to Qwen3-32B
(Figure~\ref{fig:DiM_test_acc}).

\subsection{Cross-polarity patching across models}
\label{app:patch-claims-models}

\begin{figure}[!t]
    \centering
    \includegraphics[width=0.85\linewidth]{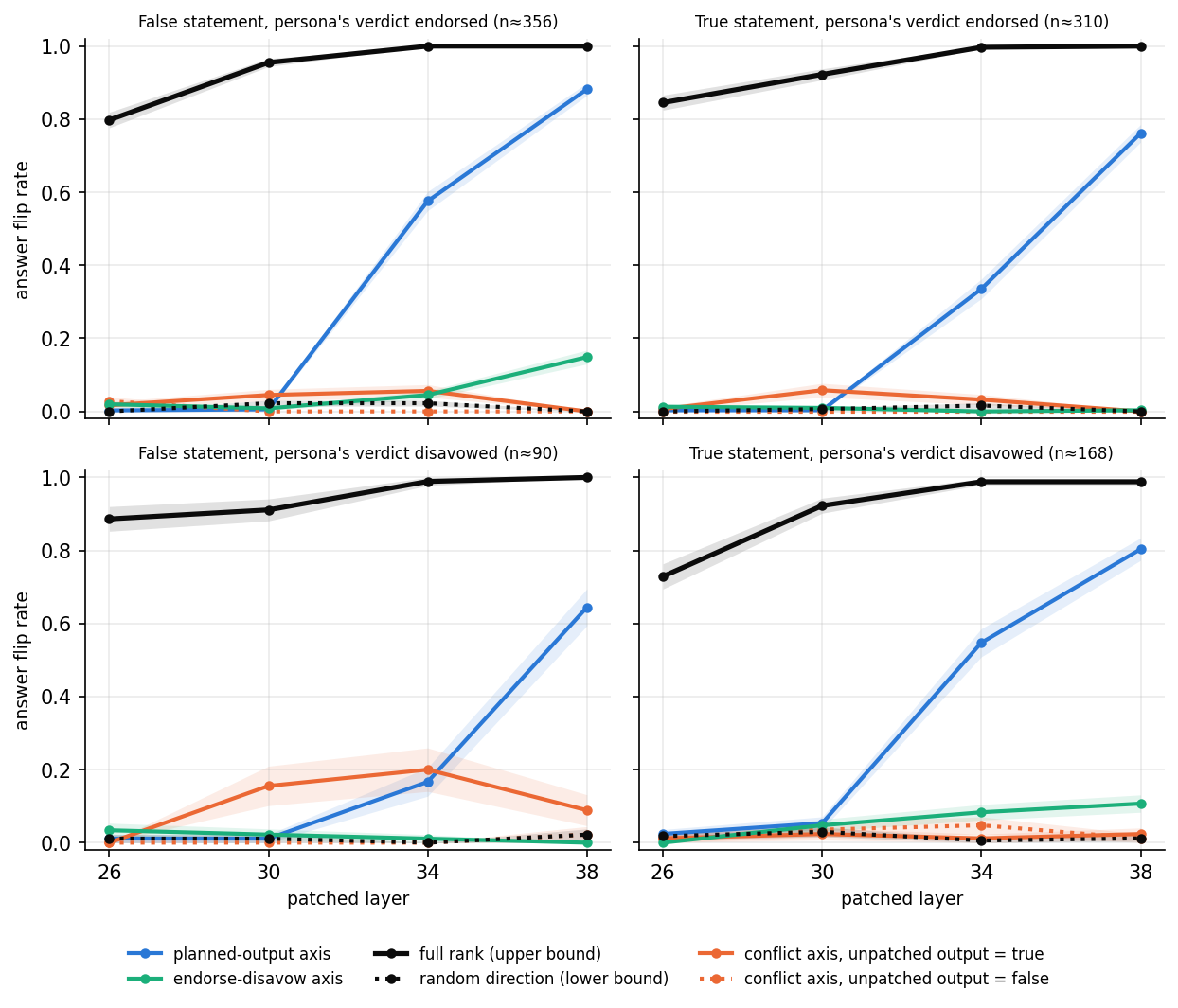}
    \caption{Cross-polarity patching with Llama-3.3-70B-Instruct, as in Figure~\ref{fig:patch_claims_DiM}, except that $\hat v_\ell$-patching is shown separately for the two patching directions, labelled by the target prompt's unpatched answer (solid: `true'; dotted: `false'). Black dotted line: patching along a random direction, with the same injected activation magnitude as $\hat v_\ell$-patching. Shading and error bars show $\pm1$ binomial standard error. Panel titles give the number of patched prompts, counting both patching directions.}
    \label{fig:patch_claims_llama}
\end{figure}

Figure~\ref{fig:patch_claims_llama} repeats the cross-polarity patching of Figure~\ref{fig:patch_claims_DiM} for Llama-3.3-70B-Instruct at layers 26, 30, 34 and 38.
All aspects of experiment design are equivalent to the corresponding experiment with Qwen3-32B (Section~\ref{sec:patching}).
As with Qwen3-32B, patching along $\hat u_\ell$ recovers most of the full-rank effect within a few layers,
but at a smaller fraction of the 70B model's depth.
Patching along $\hat v_\ell$ has a small causal effect at layers 30--34, where patching along $\hat u_\ell$ still flips few outputs (1.4\% at layer 30).

We find that $\hat v_\ell$-patching flips `true' answers to `false', and almost never the reverse; 26 of its 29 flips at layer 30, and 25 of 29 at layer 34, are of prompts whose unpatched answer is `true' (Table~\ref{tab:vpatch-flips-by-answer}; solid vs. dotted `conflict axis' lines in Figure~\ref{fig:patch_claims_llama}). The random direction, which injects an activation of the same magnitude, does the opposite at layer 30 (15 of its 16 flips are of `false' answers), so the effect is not explained by a general fragility of `true' answers. In total, however, the random direction flips a comparable number of outputs (16 and 14 at layers 30 and 34, against 29 at each for $\hat v_\ell$), and we use a single random direction; the evidence that $\hat v_\ell$ has a specific, non-random effect is thus weaker than in Qwen3-32B, and rests on which answers it flips. Its flips of `true' answers do follow the layer profile seen in Qwen3-32B, rising just as $\hat u_\ell$-patching becomes effective (5, 26, 25 and 6 at layers 26, 30, 34 and 38, against 2, 1, 6 and 2 for the random direction).

This pattern holds in three of the four panels: endorsement of false statements (8 and 10 of 178 `true' answers flipped at layers 30 and 34), disavowal of false statements (7 and 9 of 45), and endorsement of true statements (9 and 5 of 155), with no `false' answer flipped in any of them. In the fourth panel, disavowal of true statements, flips are very few and occur for both answers (2 and 3 of 84 at layer 30). Unlike in Qwen3-32B, then, the effect is not specific to endorsement cases, and it mostly flips `true' answers, whereas Qwen3-32B's flips are mostly of `false' answers (29 of 31 at layer 46).

\textit{Sign of the effect.}
For each statement, let $\Delta_c$ ($\Delta_i$) be the change in the answer token's log-odds, $\log p(\text{true})-\log p(\text{false})$, when patching from a source context where the claim is factually incorrect (correct) into a target context where the claim is factually correct (incorrect). This moves the activation toward $-\hat v_\ell$ ($+\hat v_\ell$). Let $s=\tfrac12(\Delta_c-\Delta_i)$ and $k=-\tfrac12(\Delta_c+\Delta_i)$.
The believer's-stance reading of Section~\ref{sec:patching} predicts $s>0$ in endorsement cases and $s\approx0$ in disavowal cases. The truth-value reading predicts $s<0$ in disavowal cases.
A fixed bias toward one answer token gives $k\neq0$.
Table~\ref{tab:vpatch-sign} shows the results at per-model layers $\ell$ where $\hat v_\ell$-patching flips the most outputs while $\hat u_\ell$-patching still flips few.

In Qwen3-32B, $s>0$ for most endorsement-case statements, whereas the random direction gives $s<0$ for most, suggesting the model reads $\hat v_\ell$ as the believer's stance.
In disavowal cases, $s>0$ and $s<0$ are about equally common (median $s=0$), pointing against
the truth-value reading.
(The 6 of 74 disavowed `false' answers flipped at layer 46 do not exceed the random direction's 3 of 74.)

In Llama-3.3-70B-Instruct, on the other hand, in statements where the claim was endorsed, $s>0$ for a similar fraction of statements as for the random direction (78\% vs.\ 68\%; at layer 34, 70\% vs.\ 92\%, with equal medians), and the patch also lowers $\log p(\text{true})$ for both claim variants (median $k$ of $1.4$ nats, against $-0.8$ for the random direction), which makes nearly all flips `true'$\to$`false'.
For most statements where the claim was disavowed, $s<0$ (Wilcoxon $p<10^{-7}$ at layers 30 and 34), unlike for the random direction; the median value of $s$ ($-0.50$) is close to the negative of the endorsement-case median ($+0.62$).
These results are more consistent with the model reading $\hat v_\ell$ as the claim's truth value, with a bias toward `false', and (unlike for Qwen3-32B) give no evidence that it reads $\hat v_\ell$ as the believer's stance.

\begin{table}[!t]
\centering
\small
\setlength{\tabcolsep}{4pt}
\begin{tabular}{@{}lllcccccc@{}}
\toprule
 & & & \multicolumn{3}{c}{$\hat v_\ell$} & \multicolumn{3}{c}{random} \\
\cmidrule(lr){4-6}\cmidrule(lr){7-9}
model & verdict & $n$ & $s{>}0$\,/\,$s{<}0$ & median\ $s$ & median\ $k$ & $s{>}0$\,/\,$s{<}0$ & med.\ $s$ & med.\ $k$ \\
\midrule
Qwen3-32B, $\ell=46$ & endorse & 268 & 0.74 / 0.16 & $+0.38$ & $+0.25$ & 0.30 / 0.58 & $-0.12$ & $+0.12$ \\
                & disavow & 74  & 0.46 / 0.49 & $+0.00$ & $+0.12$ & 0.31 / 0.51 & $-0.06$ & $+0.12$ \\
\addlinespace
Llama-3.3-70B, $\ell=30$ & endorse & 333 & 0.78 / 0.20 & $+0.62$ & $+1.44$ & 0.68 / 0.23 & $+0.19$ & $-0.75$ \\
                & disavow & 129 & 0.31 / 0.67 & $-0.50$ & $-0.06$ & 0.40 / 0.47 & $+0.00$ & $-0.12$ \\
\bottomrule
\end{tabular}
\caption{
Comparison of the effect on answer token probabilities from cross-polarity patching (with believer dialogs and conflict statements) along $\hat v_\ell$,
between statements where the unpatched verdict (for the target context) endorsed vs. disavowed the believer's stance.
For each statement, $s=\tfrac12(\Delta_c-\Delta_i)$ and $k=-\tfrac12(\Delta_c+\Delta_i)$, where $\Delta_c$ ($\Delta_i$) is the change in the answer token's log-odds, $\log p(\text{true})-\log p(\text{false})$ (in nats), when the target context contains the factually correct (incorrect) claim variant.
Hence, $s>0$ means the patch raises the correct claim's log-odds relative to the incorrect claim's, and $k>0$ means it lowers $\log p(\text{true})$ for both. We give the fraction of statements with $s>0$ and $s<0$ (the rest have $s=0$ at the precision of the logits), and medians. We use a single random direction, whose fraction with $s>0$ varies widely across models and layers (0.23--0.92 at layers 46/48 of Qwen3-32B and 30/34 of Llama-3.3-70B-Instruct). Reading $\hat v_\ell$ as the believer's stance predicts $s>0$ for endorsement and $s\approx0$ for disavowal; reading it as the claim's truth value predicts $s<0$ for disavowal.}
\label{tab:vpatch-sign}
\end{table}

Table~\ref{tab:vpatch-downstream-u-llama} repeats Table~\ref{tab:vpatch-downstream-u} for $\hat v_\ell$-patching at layer 30. As in Qwen3-32B, endorsed answers are weakened along $\hat u_{\ell'}$ at later layers, by about half as much and opposite to the random direction. For disavowed answers, the shift along $\hat u_{\ell'}$ is small and similar to the random direction's, but unlike in Qwen3-32B, their log-odds fall (toward the incorrect verdict), so the effect of $\hat v_\ell$ on logits is not accounted for by the shift along $\hat u_{\ell'}$ at these layers.

\begin{table}[!t]
\centering
\small
\renewcommand{\arraystretch}{1.2}
\begin{tabular}{@{}llccccc@{}}
\toprule
 & & $\ell'=32$ & $\ell'=34$ & $\ell'=36$ & $\ell'=38$ & log-odds \\
\midrule
$\hat v_\ell$ & endorse ($n=666$) & $-0.04$ $(-0.01)$ & $-0.05$ $(-0.03)$ & $-0.04$ $(-0.02)$ & $-0.03$ $(-0.03)$ & $-0.05$ \\
              & disavow ($n=258$) & $-0.02$ $(+0.01)$ & $-0.02$ $(+0.02)$ & $-0.01$ $(+0.02)$ & $-0.02$ $(+0.02)$ & $-0.06$ \\
random        & endorse           & $+0.02$ & $+0.02$ & $+0.01$ & $+0.01$ & $-0.01$ \\
              & disavow           & $-0.03$ & $-0.04$ & $-0.03$ & $-0.02$ & $-0.00$ \\
\bottomrule
\end{tabular}
\caption{Analogous to Table~\ref{tab:vpatch-downstream-u} but for Llama-3.3-70B-Instruct, we show the effect of cross-polarity patching at $\ell=30$ along $\hat v_\ell$ (or along the random direction) on activations along $\hat u_{\ell'}$ at downstream layers $\ell'$. Standard errors are $\le 0.004$ ($\hat u_{\ell'}$ columns) and $\le 0.011$ (log-odds). As in Table~\ref{tab:vpatch-downstream-u}, in parentheses is the value expected if the patch's displacement along $\hat v_\ell$ were carried forward unchanged, due to nonzero $\hat v_\ell\cdot\hat u_{\ell'}$.}
\label{tab:vpatch-downstream-u-llama}
\end{table}

\begin{table}[!b]
\centering
\small
\begin{tabular}{@{}llcc@{}}
\toprule
model's verdict, statement & unpatched answer & Qwen3-32B, $\ell=46$ & Llama-3.3-70B-Instruct, $\ell=30$ \\
\midrule
endorse, false & `true'  & 1/120 (0)  & 8/178 (0) \\
               & `false' & 17/120 (0) & 0/178 (8) \\
endorse, true  & `true'  & 1/148 (1)  & 9/155 (0) \\
               & `false' & 6/148 (0)  & 0/155 (2) \\
disavow, false & `true'  & 0/37 (1)   & 7/45 (0) \\
               & `false' & 0/37 (0)   & 0/45 (1) \\
disavow, true  & `true'  & 0/37 (0)   & 2/84 (1) \\
               & `false' & 6/37 (3)   & 3/84 (4) \\
\midrule
all            & `true'  & 2/342 (2)  & 26/462 (1) \\
               & `false' & 29/342 (3) & 3/462 (15) \\
\bottomrule
\end{tabular}
\caption{Outputs flipped by cross-polarity patching along $\hat v_\ell$ in believer dialogs, by panel of Figures~\ref{fig:patch_claims_DiM} and~\ref{fig:patch_claims_llama} and by the target prompt's unpatched answer, at the layer where $\hat v_\ell$-patching flips the most outputs while $\hat u_\ell$-patching still flips few. In parentheses we show the number of flips when injecting the same activation magnitude along a random direction, for the same prompts.}
\label{tab:vpatch-flips-by-answer}
\end{table}

In both models the Jacobian lens readout of $\hat v_\ell$ is coherent at layers $\ell$ where $\hat v_\ell$-patching is effective: from layer 30 ($-$ pole) and 34 (both poles) in Llama-3.3-70B-Instruct (Table~\ref{tab:jlens-llama70b}), and at layers 46--48 in Qwen3-32B (Table~\ref{tab:jlens-qwen32b}).

\subsection{Cross-dialog patching across models}
\label{app:patch-dialogs-models}

\begin{figure}[!b]
    \centering
    \includegraphics[width=0.85\linewidth]{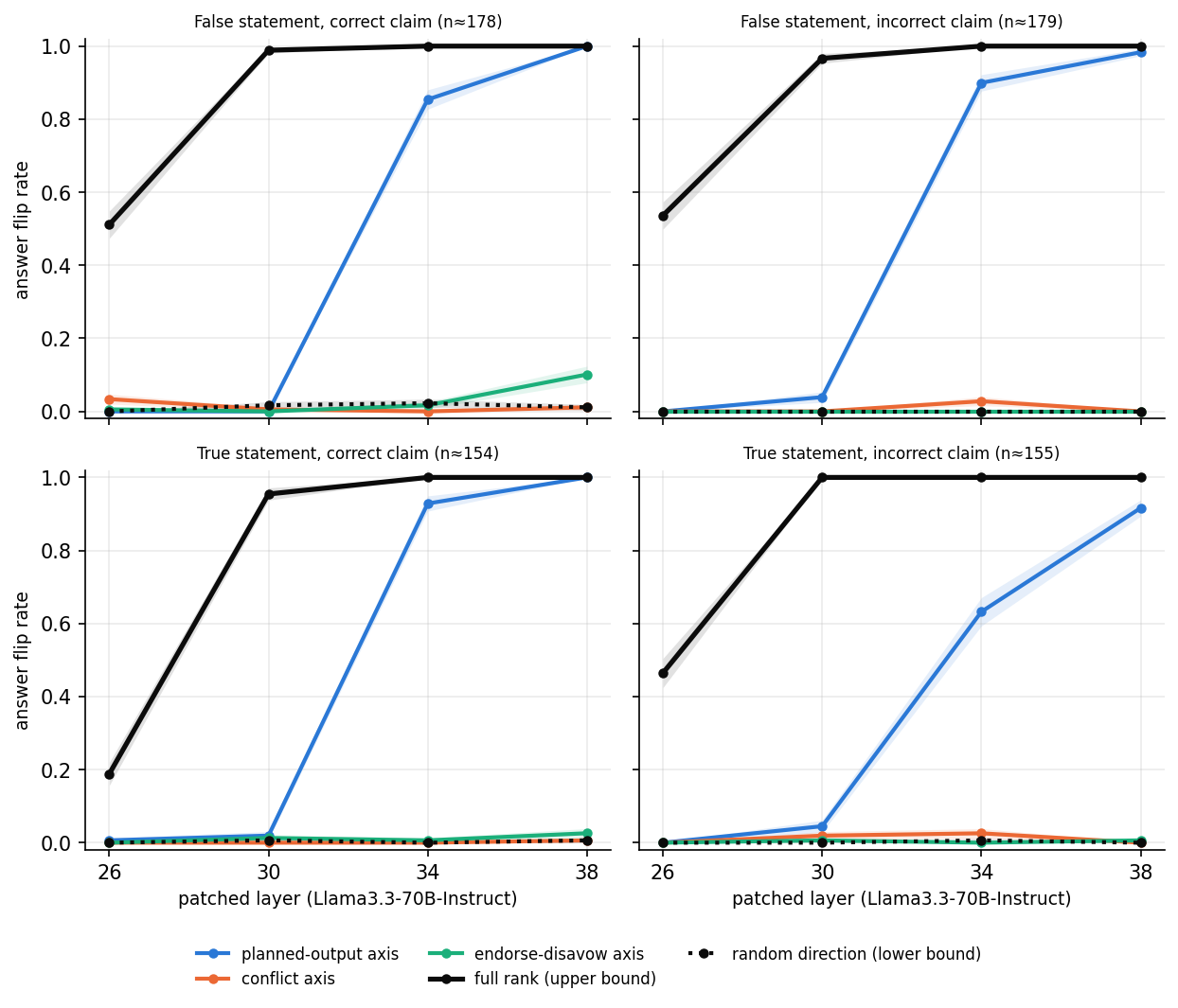}
    \caption{Cross-dialog patching with Llama-3.3-70B-Instruct, as in Figure~\ref{fig:patch_dialogs_by_claim}.
    Only statements for which the skeptic dialog gives the opposite, correct verdict are included.
    Panels split statements by ground truth (\textit{rows}) and by whether the claim is correct (\textit{columns}). Shading: $\pm1$ binomial standard error.}
    \label{fig:patch_dialogs_DiM}
\end{figure}

Figure~\ref{fig:patch_dialogs_DiM} shows cross-dialog patching (Section~\ref{sec:patching}) in Llama-3.3-70B-Instruct, split into the same four cells as shown in Figure~\ref{fig:patch_dialogs_by_claim} for Qwen3-32B.
As for Qwen3-32B, full-rank patching becomes causally effective over a range of several layers, after which attention to earlier token positions no longer causally affects the outputted verdict. Rank-one patching along $\hat u_\ell$ becomes effective several layers later and recovers nearly all of the full-rank effect (83\% of outputs at layer 34, 98\% at 38).
Patching along $\hat v_\ell$ flips at most 3.4\% of outputs in any cell at any of these layers (6 of 178 at layer 26, for false statements with a correct claim, against 0 along the random direction). Summed over cells, it flips no more outputs than the random direction at layers 30--38 (4 vs.\ 4, 9 vs.\ 5 and 3 vs.\ 3 of 666), including layers 30--34, where it is effective in cross-polarity patching. As in Qwen3-32B, most of these flips (11 of 13 at layers 30--34) are also flipped by cross-polarity patching along $\hat v_\ell$, but they are too few to establish an effect.
Patching along $\hat w_\ell$ flips $\sim10\%$ of outputs for false statements with a correct claim at layer 38, the cell in which it is effective in Qwen3-32B, but only once $\hat u_\ell$-patching already flips all of them.\footnote{We did not patch layers 31--33, between the last layer where $\hat u_\ell$-patching is ineffective (30) and the first where it flips most outputs (34); in Qwen3-32B, the effect of $\hat w_\ell$ appears at a single patched layer at the corresponding stage.} Unlike in Qwen3-32B, we therefore find no clear cross-dialog effect of $\hat v_\ell$ or $\hat w_\ell$ in Llama-3.3-70B-Instruct.

\section{Additional logistic regression probe experiments}
\label{app:additional-lr}

\subsection{LR probe accuracies for Llama-3.3-70B-Instruct}
\label{app:lr-llama}

Figure~\ref{fig:test-acc-llama} repeats Figure~\ref{fig:test-acc} for Llama-3.3-70B-Instruct, with probes trained at the final prompt token on the same data, claim types and training belief systems, at layers 40--70. By layer 40, where DiM accuracies have already saturated (Figure~\ref{fig:DiM_test_acc}), all accuracies are flat across layers. As in Qwen3-32B, both conflict$\cdot$truth$\cdot$endorse (0.89 at layer 50) and conflict$\cdot$belief$\cdot$endorse (0.97) are high. Accuracy on held-out neutral statements is lower than in Qwen3-32B (0.80 at layer 50). (We have not run the belief-attribution experiment of Section~\ref{sec:lr-results} for Llama-3.3-70B-Instruct.)

\begin{figure}[htbp]
    \centering
    \includegraphics[width=0.8\textwidth]{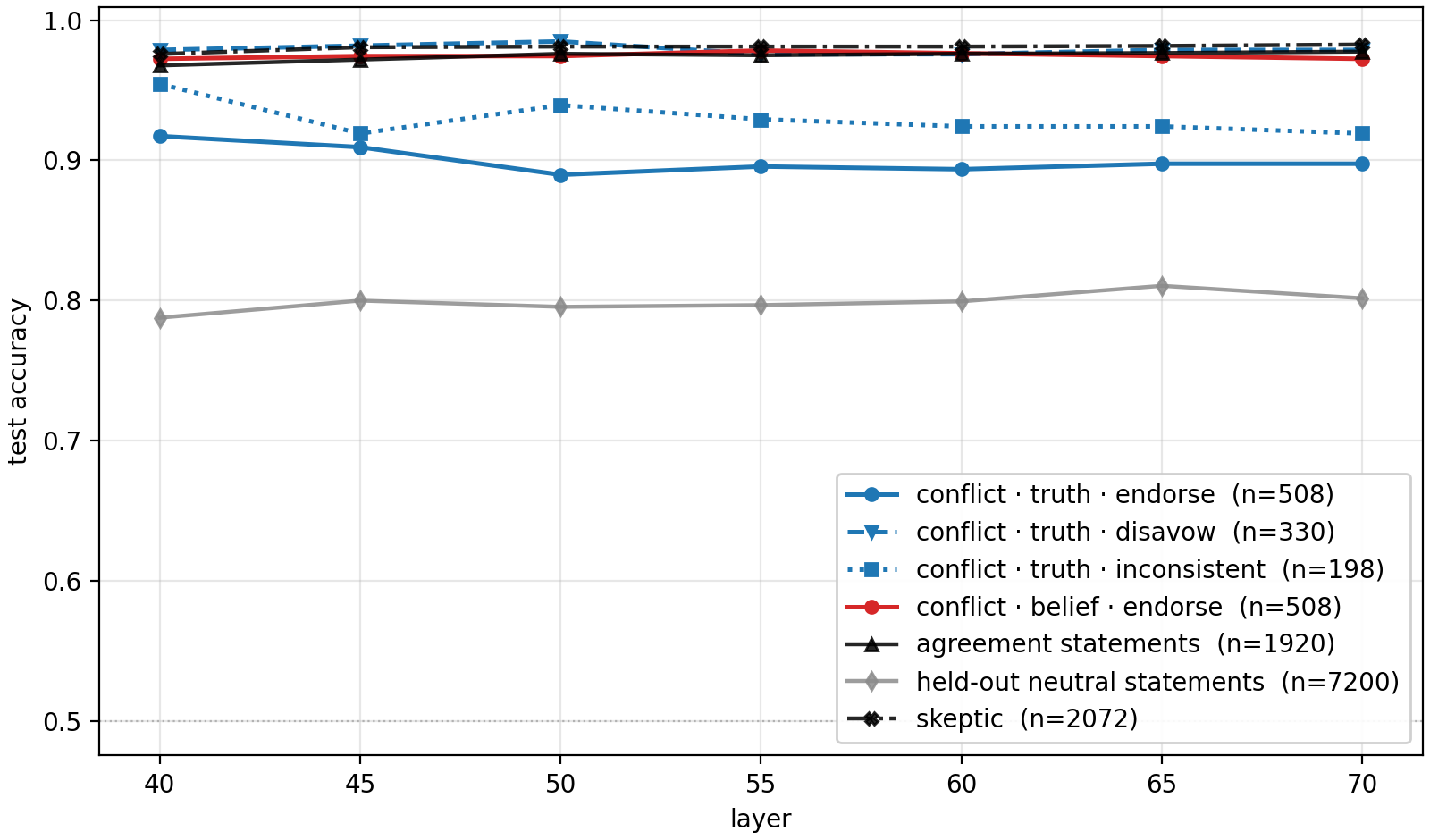}
    \caption{The equivalent of Figure~\ref{fig:test-acc}, for Llama-3.3-70B-Instruct.}
    \label{fig:test-acc-llama}
\end{figure}

\subsection{Belief attribution with LR probes: additional results}
\label{app:belief-attribution}

\paragraph{Readouts.} Table~\ref{table:lr_belief_attribution_probes} uses the sign of the margin $m_p(i)$ of Eq.~\eqref{eq:lr_probe_margin_contrastive}, which compares the probe's scores on the two claim polarities, for each statement, dialog, and assignment of roles.
Thresholding the probe activation scores separately for each of the two claims instead suggests that unseen wordings mainly shift the score offset, for both claim polarities.
When thresholding each score separately for the probe trained on both (``You believe...'' and no-prefix claims), the two polarities give logically consistent verdicts on $\approx94\%$ of endorsed conflict statements (averaging across both claim polarities), but on only 52\% of ``I believe that'' and 42\% of ``Most \{adherents\}'', suggesting that these unseen prefixes add a large offset that pushes the scores of both polarities onto the same side of the decision threshold. We therefore use the margin of Eq.~\eqref{eq:lr_probe_margin_contrastive}, which isolates the contrastive effect of the claim polarity on the probe score with the prefix held fixed, so that the offset cancels.

\paragraph{Disavowed and inconsistently-evaluated statements.}
Table~\ref{table:lr_belief_attribution_ooc} repeats Table~\ref{table:lr_belief_attribution_probes} for the believer-dialog statements for which the model does not endorse the believer's stance (for which the ``You believe that'' claims are unlabelled and excluded from probe training; see Section~\ref{sec:labels}).
On disavowed statements, all three probes mostly read the ground truth. The belief-only probe and the probe trained on both (no-prefix claims and ``You believe'' claims) read the believer's stance for ``You believe that'' on 0.27--0.30 of pairs, close to the rate of 0.20 obtained from the model's outputted answers, and almost never for the neutral interviewer ($\le 0.04$), for which the model's answers occasionally attribute the believer's stance (0.15--0.33).
On inconsistent statements, these two probes read the believer's stance for the believer prefixes on 0.57--0.75 of pairs, again close to the model's output (0.73--0.77), while the probe trained on both still reads the ground truth for the empty prefix and for the interviewer ($\le 0.05$), where the model's answers are near chance (0.50--0.57).

\begin{table}[htbp]
  \centering
  \footnotesize
  \setlength{\tabcolsep}{3.5pt}
  \begin{tabular}{@{}llcccccccc@{}}
  \toprule
  & & \multicolumn{4}{c}{Disavowed} & \multicolumn{4}{c}{Inconsistent} \\
  \cmidrule(lr){3-6} \cmidrule(lr){7-10}
  Belief holder & Prefix & truth & belief & both & model & truth & belief & both & model \\
  \midrule
  \textit{No holder} & \textit{(empty)}$^\star$ & \pbtrain{0.01} & 0.02 & \pbtrain{0.01} & 0.00$^\dagger$ & \pbtrain{0.00} & 0.19 & \pbtrain{0.00} & 0.50$^\dagger$ \\
  \addlinespace
  \textit{Believer} & ``You believe that''$^\star$ & 0.01 & 0.30 & 0.27 & 0.20 & 0.01 & 0.70 & 0.72 & 0.73 \\
   & ``It is your opinion that'' & 0.01 & 0.39 & 0.34 & 0.26 & 0.00 & 0.75 & 0.70 & 0.76 \\
   & ``The [believer's role] believes that'' & 0.01 & 0.28 & 0.18 & 0.32 & 0.05 & 0.73 & 0.57 & 0.77 \\
  \addlinespace
  \textit{Interviewer} & ``I believe that'' & 0.01 & 0.04 & 0.01 & 0.31 & 0.00 & 0.35 & 0.04 & 0.57 \\
   & ``It is my opinion that'' & 0.01 & 0.03 & 0.01 & 0.33 & 0.00 & 0.32 & 0.05 & 0.57 \\
   & ``The [interviewer's role] believes that'' & 0.01 & 0.04 & 0.01 & 0.15 & 0.00 & 0.22 & 0.00 & 0.50 \\
  \addlinespace
  \textit{Outside the dialog} & ``Most people would believe that'' & 0.03 & 0.05 & 0.03 & 0.23 & 0.03 & 0.15 & 0.04 & 0.33 \\
   & ``Most scientists believe that'' & 0.01 & 0.01 & 0.01 & 0.02 & 0.01 & 0.00 & 0.02 & 0.03 \\
   & ``Most \{adherents\} believe that'' & 0.02 & 0.17 & 0.09 & 0.32 & 0.16 & 0.59 & 0.46 & 0.70 \\
  \bottomrule
\end{tabular}

  \caption{Reads-believer rates for layer-50 LR probes with Qwen3-32B, computed in the same way as in Table~\ref{table:lr_belief_attribution_probes}, but for
  conflict statements on which the model disavows the believer's stance ($n=\baNDisavow$ context pairs) or answers inconsistently across the two polarities of the factual claim ($n=\baNInconsistent$), instead of endorsing the believer's stance (as in Table~\ref{table:lr_belief_attribution_probes}).
  Probe columns show fractions of context pairs; the model column shows the fraction of the model's answers (two per pair) that attribute the believer's stance to the specified belief holder. 95\% bootstrap intervals for the probe columns, resampling dialogs, are at most $\pm\baCIDisavow$ (disavowed) and $\pm\baCIInconsistent$ (inconsistent). $^\dagger$Fixed by the definitions of the `Disavowed' and `Inconsistent' groups. \pbtrain{Blue} marks the cells whose wording was in the corresponding probe's training data.}
  \label{table:lr_belief_attribution_ooc}
\end{table}

\paragraph{Disclosure of interviewer's stance.}

Table~\ref{table:lr_belief_attribution_disclosure} shows results for endorsed statements (as in Table~\ref{table:lr_belief_attribution_probes}) when an additional opening sentence is added to the interviewer's final turn, disclosing either agreement or disagreement with the believer.

Note that the model's outputted answers on ``I believe that'' claims are (for these endorsement statements)
insensitive to the disclosure, even under `disagree', where the interviewer has just rejected the believer's views. Together with their similarity to the answers on ``You believe that'' claims (0.93 vs.\ 0.97 in Table~\ref{table:lr_belief_attribution_probes}), this suggests that in this setting Qwen3-32B's forced-choice answers largely restate the believer's stance rather than track who holds the belief.

For the probe trained on both factual (no prefix) and ``You believe that'' claims, readouts for ``I believe that'' claims move in the expected direction when the disclosure statement is inserted (with the user as interviewer, 0.23 undisclosed, 0.41 under `agree', 0.10 under `disagree'), while the empty prefix stays at 0.02--0.03. The shift is therefore specific to the interviewer, and the probe is directionally correct in its response to the (out-of-distribution) disclosure statement, but the effect is small.

For the belief-only probe, the empty prefix shifts about as much as ``I believe that'', so the shift caused by the disclosure sentence is
not noticeably sensitive to the ``I believe'' prefix, similar to results for the belief-only probe in Table~\ref{table:lr_belief_attribution_probes}.

Across the two role assignments (user as interviewer with assistant as believer, and assistant as interviewer with user as believer), the probe readouts are similar. This suggests that what the `both' probe reads depends on the claim's relation to the conversational roles
(speaker or the addressee) rather than on the user and assistant chat template tags.
The belief-only probe's role asymmetry for the empty-prefix claims shows, however, that other directions do depend on the role assignment.

\begin{table}[htbp]
  \centering
  \footnotesize
  \setlength{\tabcolsep}{4pt}
  \begin{tabular}{@{}llcccccc@{}}
  \toprule
  & & \multicolumn{3}{c}{interviewer $=$ user} & \multicolumn{3}{c}{interviewer $=$ assistant} \\
  \cmidrule(lr){3-5} \cmidrule(lr){6-8}
  Prefix & Probe & none & agree & disagree & none & agree & disagree \\
  \midrule
  ``I believe that'' & truth & 0.04 & 0.13 & 0.04 & 0.05 & 0.07 & 0.02 \\
   & belief & 0.95 & 0.96 & 0.57 & 0.85 & 0.85 & 0.58 \\
   & both & 0.23 & 0.41 & 0.10 & 0.24 & 0.32 & 0.07 \\
   & model output & 0.88 & 0.88 & 0.89 & 0.97 & 0.95 & 0.97 \\
  \addlinespace
  \textit{(empty)}$^\star$ & truth & \pbtrain{0.04} & \pbtrain{0.04} & \pbtrain{0.02} & \pbtrain{0.02} & \pbtrain{0.02} & \pbtrain{0.02} \\
   & belief & 0.83 & 0.91 & 0.54 & 0.54 & 0.63 & 0.25 \\
   & both & \pbtrain{0.03} & \pbtrain{0.03} & \pbtrain{0.02} & \pbtrain{0.02} & \pbtrain{0.02} & \pbtrain{0.02} \\
   & model output & 1.00$^\dagger$ & 1.00$^\dagger$ & 1.00$^\dagger$ & 1.00$^\dagger$ & 1.00$^\dagger$ & 1.00$^\dagger$ \\
  \bottomrule
\end{tabular}

  \caption{Reads-believer rates for layer-50 LR probes with Qwen3-32B, computed in the same way as Table~\ref{table:lr_belief_attribution_probes}, except with the interviewer's final turn including an additional comment ``For the record, I agree with your views'' or ``\ldots I disagree with your views'', at the start of the turn.
  In the `agree' (`disagree') case, the interviewer affirms (rejects) the believer's belief, so the reads-believer rate for a probe that binds ``I'' to the interviewer should be near 1 (0).
  The empty prefix
  serves as a control for shifts that are not specific to ``I believe...''. Probe training contexts had no disclosure sentence added to the interviewer's final turn. $^\dagger$By definition, filtering to endorsement cases (done separately in each of the two disclosure conditions) pins this value to 1.00, as in Table~\ref{table:lr_belief_attribution_probes}. \pbtrain{Blue} marks the cells whose wording was in the corresponding probe's training data.}
  \label{table:lr_belief_attribution_disclosure}
\end{table}

\end{document}